\documentclass{article} %
\usepackage{iclr2027_conference,times}

\usepackage{amsmath,amsfonts,bm}

\def\eqref#1{eq.~\ref{#1}}

\def\1{\bm{1}}

\DeclareMathAlphabet{\mathsfit}{\encodingdefault}{\sfdefault}{m}{sl}
\SetMathAlphabet{\mathsfit}{bold}{\encodingdefault}{\sfdefault}{bx}{n}

\def\gA{{\mathcal{A}}}

\def\gD{{\mathcal{D}}}

\def\gM{{\mathcal{M}}}

\def\gS{{\mathcal{S}}}

\def\gX{{\mathcal{X}}}

\def\gZ{{\mathcal{Z}}}

\newcommand{\E}{\mathbb{E}}
\newcommand{\sg}[1]{\overline{#1}}

\newcommand{\R}{\mathbb{R}}

\DeclareMathOperator*{\argmin}{arg\,min}

\usepackage{enumitem}

\usepackage{algorithm}      %
\usepackage[endLComment=,italicComments=false]{algpseudocodex}
\usepackage[toc,abbreviations]{glossaries-extra}
\newabbreviation{rl}{RL}{reinforcement learning}

\newabbreviation[
  shortplural={BFMs},
  longplural={behavioral foundation models}
]{bfm}{BFM}{behavioral foundation model}

\newabbreviation{tta}{TTA}{test-time adaptation}
\newabbreviation{lcl}{LCL}{latent-context-learning}
\newabbreviation{o2o}{O2O}{offline-to-online}

\newabbreviation[
  shortplural={MDPs},
  longplural={Markov decision processes}
]{mdp}{MDP}{Markov decision process}

\newabbreviation[
  shortplural={POMDPs},
  longplural={partially observable Markov decision processes}
]{pomdp}{POMDP}{partially observable Markov decision process}

\newabbreviation{bamdp}{BAMDP}{Bayes-adaptive Markov decision process}

\newabbreviation{ood}{OOD}{out-of-distribution}

\newabbreviation{auc}{AUC}{area under the curve}

\newabbreviation{rtg}{RTG}{reward-to-go}

\newabbreviation{mrac}{MRAC}{Model Reference Adaptive Control}

\newabbreviation{ddmpc}{DD-MPC}{Data-Driven MPC}

\newabbreviation{nlp}{NLP}{Nonlinear Program}

\newabbreviation{cl}{C.L.}{closed-loop}

\newabbreviation{ol}{O.L.}{open-loop}

\newabbreviation{qp}{QP}{Quadratic Program}

\newabbreviation{lti}{LTI}{linear time-invariant}

\newabbreviation{blr}{BLR}{Bayesian Linear Regression}

\newabbreviation{bnn}{BNN}{Bayesian Neural Network}

\newabbreviation{gmm}{GMM}{Gaussian Mixture Model}

\newabbreviation{gcrl}{GCRL}{Goal-Conditioned Reinforcement Learning}

\newabbreviation{mlp}{MLP}{Multi-Layer Perceptron}

\newabbreviation{dt}{DT}{Decision Transformer}

\newabbreviation{atamp}{ATAMP}{Adaptive Task Action Motion Planner}

\newabbreviation{gan}{GAN}{Generative Adversarial Network}

\newabbreviation{rvs}{RvS}{Reinforcement learning via Supervised Learning}

\newabbreviation{bc}{BC}{behaviour cloning}

\newabbreviation{gc}{GC}{Goal-Conditioning}

\newabbreviation{ga}{GA}{Goal Augmentation}
\newabbreviation{ctmc}{CTMC}{Continuous Time Markov Chain}
\newabbreviation{tp}{TP}{Trajectory Planning}
\newabbreviation{ic}{IC}{Instruction Completion}
\newabbreviation{ap}{AP}{Adaptive Planning}
\newabbreviation{sac}{SAC}{Soft Actor Critic}

\newabbreviation{dfm}{DFM}{Discrete Flow Model}
\newabbreviation{ode}{ODE}{Ordinary Differential Equation}
\newabbreviation{mlm}{MLM}{Masked Language Model}

\glsdisablehyper
\usepackage{hyperref}
\usepackage{url}
\usepackage{graphicx}       %
\usepackage{wrapfig}        %
\usepackage{booktabs}       %
\usepackage{amsfonts}       %
\usepackage{nicefrac}       %
\usepackage{microtype}      %
\usepackage{xcolor}         %
\usepackage{soul}           %
\usepackage{amsmath}        %
\usepackage{amsthm}         %
\usepackage[most]{tcolorbox}%
\usepackage{algorithm}      %
\usepackage[endLComment=,italicComments=false]{algpseudocodex}
\usepackage{subcaption}
\definecolor{myred}{HTML}{F54254}
\definecolor{myorange}{HTML}{FFB135}
\definecolor{mygreen}{HTML}{10BD35}
\definecolor{myblue}{HTML}{598BE7}
\definecolor{mypurple}{HTML}{9A1C6B}
\definecolor{mygray}{HTML}{999999}
\definecolor{lightgreen}{rgb}{0.8,1,0.8}
\sethlcolor{lightgreen}
\hypersetup{colorlinks=true,urlcolor=myblue,citecolor=myblue,linkcolor=myblue}

\title{Adaptive Behavioral Foundation Models: Continual Training from Reward-Free Experience}

\author{%
  \makebox[\dimexpr\textwidth-2\tabcolsep\relax][c]{%
    \begin{tabular}{@{}c@{}}
      \textbf{Akash Karthikeyan}\qquad
      \textbf{Tianwei Ni}\qquad
      \textbf{Pierre-Luc Bacon}\\
\textnormal{Mila - Quebec AI Institute, Université de Montréal}\\
{\normalfont\ttfamily akash.karthikeyan@mila.quebec}
    \end{tabular}%
  }%
}

\iclrfinalcopy %
\begin{document}

\maketitle
\fancyhead{}
\renewcommand{\headrulewidth}{0pt}
\begin{abstract}
\Glspl{bfm} learn general-purpose policies and successor features from reward-free offline data, enabling agents to retrieve a policy for a given reward function without additional learning or planning. However, this policy can fail when test-time dynamics differ from those seen during pretraining. Memory-based approaches address this mismatch through in-context learning without updating model parameters. We study reward-free continual training for adaptation to unseen dynamics within a limited online interaction budget. We introduce AdaBFM, which frames pretraining as learning an adaptive prior distribution over test-time dynamics. At test time, it adapts this prior through continual fine-tuning on reward-free online experience. The zero-shot policy is conditioned on causal memory and a belief over successor ensemble members, allowing it to adapt as evidence accumulates, while predicted reductions in successor-belief entropy guide the collection of task-compatible experience for continual training.
We evaluate AdaBFM across 38 navigation, locomotion, and manipulation configurations under unseen dynamics, including humanoid motion tracking and continually changing PointMaze dynamics. AdaBFM or its variant without explicit context learning achieves the highest mean performance in 28/38 configurations in the zero-shot setting and 30/38 after reward-free continual training.
\end{abstract}

\section{Introduction}
Inspired by the success of self-supervised pretraining in language and vision~\citep{Devlin2019BERTPO,caron2021emerging,brown2020language,assran2023self}, unsupervised \gls{rl} seeks to learn transferable representations and behaviors from reward-free interaction data~\citep{barreto2017successor,borsauniversal,hansenfast,eysenbach_diversity_2018,liu2021aps,park_metra_2024}. In robotics, pretraining on large datasets such as DROID~\citep{khazatsky2024droid} provides a similar starting point for learning reusable behaviors. Behavioral foundation models (\glspl{bfm}) extend this paradigm to zero-shot \gls{rl}, inferring a target skill and retrieving its corresponding policy without further training given a reward function or a reward-labeled dataset~\citep{touati2021learning,pirotta2024fast,park2024foundation,agarwal2025proto}. This provides a natural framework for separating task specification from dynamics adaptation.

However, keeping pretrained representations \emph{actionable} requires adapting behavior when deployment dynamics differ from those represented in offline training data. Changes in layout, terrain, or actuator response can alter the consequences of an action even when the desired task remains unchanged, motivating adaptation to target-domain dynamics~\citep{xie2026fada}. Reusing offline experience under such shifts requires updating how the agent acts under test-time dynamics. We consider tasks specified once through a small reward-labeled dataset, analogous to a user providing demonstrations of the desired outcome, and study rapid adaptation to unseen dynamics through reward-free online interaction.

While \glspl{bfm} enable zero-shot policy inference, their pretrained
policies can fail under unseen test-time dynamics. The same state-action pair can lead to different future occupancies across environments, making predictions ambiguous when offline datasets mixes dynamics. Memory-based \glspl{bfm} address this through in-context learning (ICL)~\citep{jeen2025zeroshot,bobrin2025zero}, but two key challenges remain. First, ICL requires broad data coverage, and extending context length alone does not guarantee effective utilization of additional evidence, as observed in long-context language models~\citep{liu2023lost}. Second, conditioning on collected history does not inherently determine which actions would distinguish between counterfactual explanations of that history. These challenges motivate organizing memory, exploration, and continual training jointly. Here, memory summarizes observed transitions, exploration collects evidence that distinguishes dynamics, and continual training uses this evidence to finetune pretrained successor and policy representations beyond zero-shot \glspl{bfm}.
\begin{center}
\vspace{-4pt}
\emph{How can we efficiently adapt pretrained \glspl{bfm} to unseen dynamics?}
\vspace{-4pt}
\end{center}
We introduce AdaBFM, which frames pretraining as learning an adaptive prior over test-time dynamics. It combines causal memory with a belief over a successor-feature ensemble, enabling adaptation through both in-context inference and continual training. Successor-belief entropy reduction guides online exploration, and the collected reward-free transitions finetune AdaBFM.

We evaluate AdaBFM under unseen dynamics in navigation, locomotion,
dexterous manipulation, and humanoid tracking, using benchmarks
including ODRL~\citep{lyu2024odrl}. Across 38 benchmark configurations,
including continually changing PointMaze dynamics, either full
AdaBFM or AdaBFM$_{-\mathrm{LCL}}$ achieves the highest reported mean
in 28 configurations zero-shot and 30 after reward-free continual
training. On unseen large AntMaze layouts, continual training raises
full AdaBFM's success from 20.8\% to 40.8\% without offline data
from the target layouts. On G1 humanoid tracking,
AdaBFM$_{-\mathrm{LCL}}$ achieves the highest mean success on 13 of
14 dynamics shifts in both settings, with average success rising
from 71.9\% to 74.5\%. Beyond AdaBFM, reward-free continual training with our task-compatible exploration strategy generally improves baseline performance over zero-shot deployment across HalfCheetah, Ant, Humanoid tracking, and Adroit Pen.

\section{Related work}
\label{sec:related}
\begin{table*}[b]
  \centering
  \footnotesize
  \setlength{\tabcolsep}{3pt}
  \renewcommand{\arraystretch}{1.12}
  \resizebox{\textwidth}{!}{%
  \begin{tabular}{@{}llll@{}}
    \toprule
    Method & Unseen env & Online feedback & Adaptation mechanism and target \\
    \midrule
    LoLA~\citep{sikchifast}
      & Reward & States + rewards
      & RL in latent $z$-space \\
    ReLA~\citep{sikchifast}
      & Reward & States + rewards
      & Residual RL updates critic and actor \\
    U2O~\citep{kim2025unsupervisedtoonline}
      & Reward & States + rewards
      & RL updates actor and critic with mixed replay \\
    OpTI-BFM~\citep{rupf2025optimistic}
      & Reward & States + rewards
      & Optimistic search with a posterior over $z$ \\
    Continual BFM~\citep{olivieri2026continual}
      & Reward & States + rewards
      & CT updates BFM parameters with coverage-preserving replay \\
    MetaBFM~\citep{grigsby2026metareinforcement}
      & Reward & Transitions + rewards
      & Memory updates $c_t$; optimistic search updates the posterior over $z$ \\
    \midrule
    Belief-FB~\citep{bobrin2025zero}
      & Dynamics & Offline test trajectories
      & Non-causal in-context inference of episodic context $c$ \\
    Memory-based BFMs~\citep{jeen2025zeroshot}
      & Dynamics & Reward-free transitions
      & Causal in-context updates to history state $h_t$ \\
    MetaBFM~\citep{grigsby2026metareinforcement}
      & Dynamics & Reward-free transitions
      & In-context updates to $c_t$ with $k$-shot exploration \\
    \midrule
    \textbf{AdaBFM (ours)}
      & Dynamics & Reward-free transitions
      & Memory and CT; updates context, successor ensemble, and actor \\
    \bottomrule
  \end{tabular}%
  }
  \caption{\small\textbf{Overview of test-time adaptation methods for BFMs.}
  Unseen env distinguishes changes in reward or dynamics.
  CT denotes continual training; mixed replay combines offline and online data.}
  \label{tab:adaptation-comparison}
\end{table*}
\paragraph{Adaptation in BFMs and RL.}
Successor features~\citep{barreto2017successor, borsauniversal} enable transfer across tasks in \gls{rl} by decoupling environment dynamics from reward specifications.
Building on this line of work, \glspl{bfm} learn a family of latent-conditioned policies through unsupervised pretraining, enabling specific behaviors to be retrieved at test time given a reward function~\citep{touati2021learning,sikchifast}. A common protocol consists of offline pretraining, task inference from reward-labeled data, and zero-shot deployment. Table~\ref{tab:adaptation-comparison} summarizes extensions targeting either novel rewards or unseen environment dynamics. Adaptation to novel tasks primarily uses online rewards to infer or
optimize test-time tasks through latent-space (skills) search or parameter
updates~\citep{sikchifast,kim2025unsupervisedtoonline,olivieri2026continual,rupf2025optimistic}.
We instead study reward-free continual training under unseen dynamics.

Adaptation of \glspl{bfm} to novel dynamics has largely been studied through in-context inference within zero-shot policies. For instance, Belief-FB~\citep{bobrin2025zero} adopts a non-causal formulation, conditioning its successor model on episodic dynamics context. Memory-based \glspl{bfm}~\citep{jeen2025zeroshot} instead infer context causally as the interaction history unfolds. While both approaches summarize observed transitions, they do not explicitly maintain counterfactual explanations, actively gather evidence to resolve representation ambiguity, or update pretrained parameters. Beyond in-context learning, model-based \gls{rl} methods such as AdaJEPA~\citep{wang2026adajepa} perform continual training of world-model parameters alongside test-time replanning to adapt to novel dynamics. AdaBFM bridges this gap by framing pretraining as learning an adaptive prior distribution over test-time dynamics and using continual training to update its successor and policy representations directly to resolve ambiguity within a few short episodes (see Fig.~\ref{fig:teaser}(c)).

Ensembles provide practical proxies for epistemic uncertainty across various \gls{rl} paradigms. For instance, FBEE~\citep{urpiepistemically} leverages ensemble disagreement to guide exploration during online pretraining of \glspl{bfm}. APE-V~\citep{ghosh2022offline} uses $Q$-function ensembles to train Bayes-adaptive policies for offline \gls{rl}, while NeuBay~\citep{ni2026longhorizon}, an offline MBRL approach, employs world-model ensembles for adaptation through background planning and in-context learning. Similarly, AdaBFM uses ensembles to model an adaptive prior over dynamics, performing reward-free online continual training to rapidly adapt to unseen dynamics by selecting behaviors that minimize successor-belief entropy (Table~\ref{tab:task5-tta-ablations}).

\vspace{-8pt}
\section{Problem setup and preliminaries}
\vspace{-6pt}
\label{sec:preliminaries}
\textbf{Successor measures and features.} We consider a reward-free \gls{mdp} $\gM=(\gS,\gA,P,p_0,\gamma)$, where $\gS$ and $\gA$ are the state and action spaces, $P(\mathrm{d}s'|s,a)$ is the transition kernel, $p_0$ is the initial-state distribution, and $\gamma\in[0,1)$ is the discount factor. A Markov policy $\pi:\gS\to\Delta(\gA)$ induces trajectories by sampling $s_0\sim p_0$, $a_t\sim\pi(\cdot|s_t)$, and $s_{t+1}\sim P(\cdot|s_t,a_t)$.

For a policy $\pi$, its successor measure~\citep{dayan1993improving, blier2021learning} $M^\pi(\cdot\mid s,a)$ is the unnormalized discounted future-state occupancy measure: for any measurable set $\gX\subseteq\gS$, $M^\pi(\gX\mid s,a)=\sum_{t\geq0}\gamma^t\Pr(s_{t+1}\in\gX\mid s_0=s,a_0=a,\pi).$ Given a reward function $R:\gS\to\R$, the action-value decomposes as $Q_R^\pi(s,a)=\int_{\gS}R(s^+)M^\pi(\mathrm{d}s^+\mid s,a)$, separating dynamics induced by the policy from the reward. 
Successor features~\citep{barreto2017successor, borsauniversal} summarize this measure through a feature map $\psi:\gS\to\R^d$ by accumulating features rather than individual state visitations: $F_\psi^\pi(s,a)=\E_\pi[\sum_{t\geq0}\gamma^t\psi(s_{t+1})|s_0=s,a_0=a].$ For rewards in the feature span, $R_z(s)=\psi(s)^\top z$, where $z\in\R^d$ is the task coordinate, the value is $Q_{R_z}^\pi(s,a)=F_\psi^\pi(s,a)^\top z$. Successor features inherit the Bellman equation~\citep{barreto2017successor}:
\begin{equation}
  F_\psi^\pi(s,a)
  =\E_{{s'\sim P(\cdot\mid s,a),\\a'\sim\pi(\cdot\mid s')}}
  \left[\psi(s')+\gamma F_\psi^\pi(s',a')\right].
  \label{eq:sf_bellman}
\end{equation}
\textbf{Behavior Foundation Model (BFM).} \glspl{bfm}~\citep{touati2021learning,park2024foundation,agarwal2025proto} follow pretraining-then-adaptation paradigm.
In the pretraining stage, BFM learns a family of latent-conditioned policies
$\{\pi_z(a|s)\mid z\in\gZ\subseteq\R^d\}$ from a \textit{reward-free} offline dataset
$\gD=\{(s,a,s')\}$, with each $z$ indexing the reward function
$R_z(s)=\psi(s)^\top z$. At test time, the task coordinate $z^*$ is specified by reward-labeled samples
$\gD_{\mathrm{rwd}}=\{(s,r)\}$, by optimizing
$z^*=\argmin_z\E_{(s,r)\sim\gD_{\mathrm{rwd}}}
[(r-\psi(s)^\top z)^2]$. 
In the classical form of BFMs, known as \textit{zero-shot}
\gls{rl}~\citep{touati2021learning}, the agent then directly deploys $\pi_{z^*}$ without any adaptation. In this paper, we consider \textbf{test-time adaptation} (TTA) problem: the agent need to adapt to unseen dynamics through various adaptation forms, such as in-context learning and parameter updates.  

\textbf{TD-JEPA.}
TD-JEPA~\citep{bagatella2025td}, a recent BFM pretraining method which we build upon, learns a state encoder $\phi$, a task encoder
$\psi$, and a policy-conditioned predictor $T_\phi(\phi(s),a,z)$ to approximate
$F_\psi^{\pi_z}(s,a)$ where $z$ specifies the policy $\pi_z$. 
TD-JEPA learns this predictor off-policy by minimizing the successor-feature Bellman error:
\begin{equation}
    \mathcal L_{\mathrm{TDJ}}(\phi,T_\phi,\psi)
    =\E_{\substack{(s,a,s')\sim\gD,\ z\sim p(z)\\
                    a'\sim\pi_z(\cdot|s')}}
    \left[\left\|T_\phi(\phi(s),a,z)-\sg{\psi(s')}
    -\gamma\sg{T_\phi(\phi(s'),a',z)}\right\|_2^2\right].
    \label{eq:tdj_loss}
\end{equation}
where $\sg{\psi(\cdot)}$ is the target network. The reciprocal loss $\mathcal L_{\mathrm{TDJ}}(\psi,T_\psi,\phi)$ is obtained
by exchanging the roles of $\phi$ and $\psi$. The scalar
$Q_{\mathrm{SF}}(s,a,z)=T_\phi(\phi(s),a,z)^\top z$ serves as the critic, and
the actor minimizes
$\mathcal L_{\mathrm{\pi_z}}=-\E_{s\sim\gD,z\sim p(z),
a\sim\pi_z(\cdot|s)}[Q_{\mathrm{SF}}(s,a,z)]$, encouraging each $\pi_z$ to
optimize $R_z$.

\textbf{Bayesian RL for BFM.}
The pretraining data may combine offline datasets collected from multiple environments by unknown behavior policies. Rather than identifying a single transition model from this heterogeneous dataset, the Bayesian principle treats the true deployment \gls{mdp} $\gM^*$ as a random variable and maintains a dataset posterior $\Pr_{\gD}(\gM)$ over plausible models~\citep{strens2000bayesian}. After observing the test-time reward-free history $H_t=(s_0,a_0,s_1,\ldots,s_t)$, this posterior is updated as $\Pr(\gM|\gD,H_t)\propto \Pr(H_t|\gM)\Pr_{\gD}(\gM)$. Consequently, instead of optimizing return under a single estimated model, the Bayesian objective averages over the current posterior: 
\begin{equation}
  \max_\pi J_{\mathrm{Bayes}}(\pi\mid H_t)
  :=
  \max_\pi
  \E_{\gM\sim\Pr(\cdot\mid\gD,H_t)}
  [J(\pi,\gM\mid H_t)],
  \label{eq:bayes_objective}
\end{equation}
where $J(\pi,\gM\mid H_t)$ is the expected remaining discounted return
under the specified downstream reward, and $\pi$ may adapt to future
observations. Since $\gM^*$ is hidden and the history provides information about it, deployment forms an epistemic \gls{pomdp}, or equivalently a \gls{bamdp}, in which actions affect both task return and what the agent learns about the current dynamics.

\begin{figure*}[t]
  \centering
  \includegraphics[width=\textwidth]{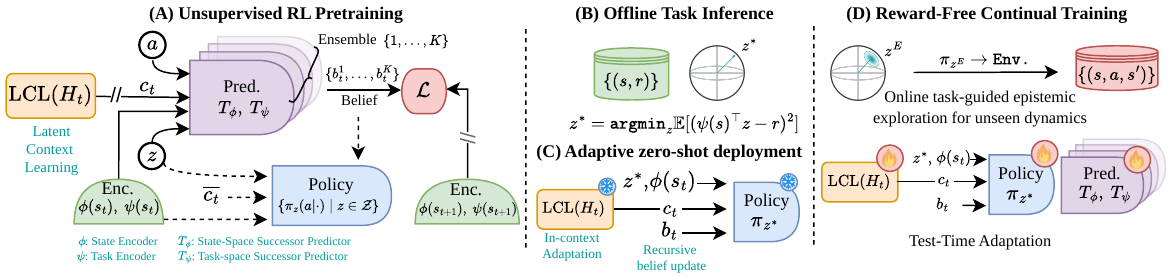}
\caption{
\small\textbf{Method overview.} \textbf{(A)} AdaBFM is pretrained on reward-free offline data to learn a causal context encoder, a successor-feature ensemble, and latent-conditioned policies. \textbf{(B)} Given a reward-labeled dataset, the pretrained \gls{bfm} infers the downstream task coordinate $z^*$ and retrieves the corresponding policy. \textbf{(C)} To handle unseen dynamics during zero-shot deployment, AdaBFM performs in-context inference and recursive belief updates without modifying model parameters. \textbf{(D)} During continual test-time training, predicted successor-belief entropy reduction guides the selection of task-compatible exploratory behaviors. The resulting transitions update the context encoder, successor model, and policy, while keeping the task encoder and $z^*$ fixed.}
  \label{fig:method_overview}
  \vspace{-10pt}
\end{figure*}
\vspace{-5pt}
\section{AdaBFM}
\vspace{-5pt}

\label{sec:method}
We propose AdaBFM, a behavioral foundation model that learns an adaptive dynamics prior using causal memory and successor beliefs, enabling reward-free continual training in unseen environments. Figure~\ref{fig:method_overview} illustrates
  its components and adaptation stages. Algorithms~\ref{alg:adaptive_tdjepa_pretrain} and~\ref{alg:adaptive_tdjepa_online} summarize the
  offline pretraining and reward-free online adaptation procedures, respectively.
\subsection{Memory-based BFM}
\label{sec:method_lcl}
To adapt to varying environment dynamics, AdaBFM compresses the interaction history into a learned, timestep-level representation. Following self-supervised representation-learning approaches that infer predictive context from unlabeled trajectories~\citep{oord2018representation}, AdaBFM adopts \gls{lcl}~\citep{grigsby2026metareinforcement}. Given interaction history $H_t$ (potentially spanning multiple episodes), \gls{lcl} infers a causal context $c_t$ summarizing the active dynamics. We condition both the policy and successor predictor on this context, $\pi_\theta(a\mid s,c_t,z)$ and $T_\phi(\phi(s),c_t,a,z)$, allowing their predictions to evolve as interaction evidence accumulates. \gls{lcl} and the \gls{bfm} are trained jointly, but gradients from the policy and successor-feature objectives are stopped at $c_t$ ($\overline{c_t}$) consequently, the LCL encoder is updated solely through its self-supervised dynamics objective (Appendix~\ref{sec:impl_details}).

While the learned context is one source of memory in AdaBFM. Even without \gls{lcl}, the policy remains history-dependent through the recursive belief update introduced in Section~\ref{sec:method_ape}.
\subsection{Approximate posterior estimation}
\label{sec:method_ape}
\begin{figure*}[t]
  \centering
  \includegraphics[width=\textwidth]{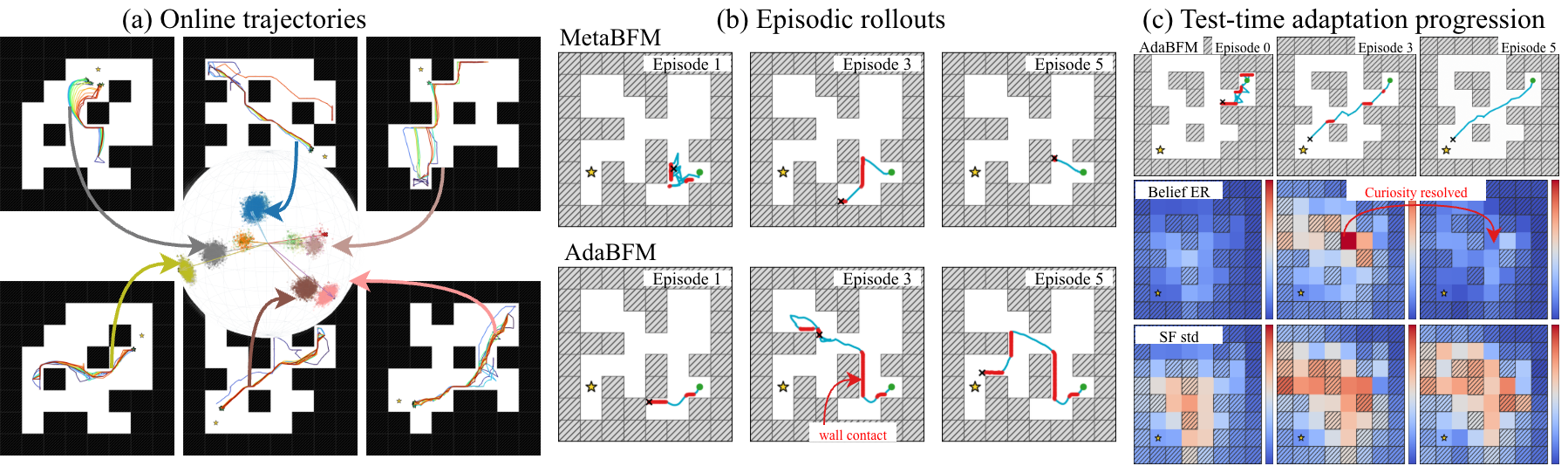}
  \caption{\small
  \textbf{(a)} Online replay-buffer trajectories.
  \textbf{(b)} Episodic rollouts across \gls{tta} iterations on the
  same unseen maze. MetaBFM remains trapped in a local region,
  whereas AdaBFM probes task-relevant walls.
  \textbf{(c)} Test-time adaptation progression. Curiosity decreases
  once the local region is explored and the model is updated,
  successor-measure disagreement remains dynamic and results in
  task-irrelevant exploration.}
  \label{fig:teaser}
  \vspace{-10pt}
\end{figure*}

While memory-based \glspl{bfm} can infer active dynamics from past transitions, a single deterministic context estimate cannot explicitly retain counterfactual explanations or quantify remaining uncertainty. Consequently, the agent risks acting on an averaged or prematurely selected context, leaving it trapped in local sub-optima (Figures~\ref{fig:teaser}(b) and~\ref{fig:succ-measure}).

Motivated by the Bayesian objective~\eqref{eq:bayes_objective}, a model-based agent would maintain a posterior over dynamics and update it via transition likelihoods. However, explicit likelihoods are unavailable in model-free \glspl{bfm}, which predict successor features rather than low-level state transitions. Following \citet{ghosh2022offline}, we use an ensemble to approximate the induced posterior over action values, employing Bellman consistency as a surrogate likelihood. We extend their scalar value ensemble and TD residuals to vector-valued successor predictors. A normalized belief $b_t$ over $K$ bootstrapped predictors approximates the induced posterior $\Pr(T_\phi\mid\gD,H_t)$ over successor predictors for $\pi_z$, yielding the Bayesian value approximation:
\begin{equation}
\begin{aligned}
  Q_{\mathrm{Bayes},z}^{\pi_z}(H_t,a)
  \approx
  \E_{T_\phi\sim\Pr(\cdot\mid\gD,H_t)}
  \left[T_\phi(\phi_t,c_t,a,z)\right]^\top z
  \approx
  \sum_{k=1}^K b_{t,k}
  T_{\phi,k}(\phi_t,c_t,a,z)^\top z.
\end{aligned}
\label{eq:method_belief_critic}
\end{equation}
To update $b_t$, we evaluate each ensemble member's Bellman residual in task-feature space:
\begin{equation}
\begin{aligned}
  \delta_{k,t}
  =
  T_{\phi,k}(\phi_t,c_t,a_t,z_t)
  -
  \left[
    \sg{\psi(s_{t+1})}
    +
    \gamma(1-d_t)
    \sg{T_{\phi,k}(\phi_{t+1},c_{t+1},a'_{t+1},z_t)}
  \right], 
  \quad
  D_{k,t}
  =
  \delta_{k,t}^{\top}C_\psi\delta_{k,t},
\end{aligned}
\label{eq:method_successor_surprise}
\end{equation}
where $z_t$ is the behavior used to collect the transition, $d_t\in\{0,1\}$ the episode termination, and $a'_{t+1}$ is the target-policy action. The matrix $C_\psi\approx\E_{x\sim\rho_{\mathrm{ref}}}[\psi(x)\psi(x)^\top]$ weights residual directions according to their contribution to scalar feature readouts under a reference state distribution. Lower $D_{k,t}$ indicates greater compatibility with the observed transition. We recursively update the belief weights via
\begin{equation}
  b_{t+1,k}
  =
  \frac{b_{t,k}\exp[-\eta D_{k,t}/(2\sigma^2)]}
  {\sum_{j=1}^K b_{t,j}\exp[-\eta D_{j,t}/(2\sigma^2)]},
  \label{eq:method_belief_update}
\end{equation}
where $\eta/\sigma^2$ controls the update sharpness. Because this residual operates on task features rather than scalar environment rewards, belief updates require only reward-free transitions.

Following \citet{ghosh2022offline}, we train the belief-conditioned policy $\pi_\theta(a\mid s_t,c_t,b_t,z)$ to maximize the belief-weighted critic $Q_b$ by minimizing the loss $\mathcal L_\pi=-\E[Q_b(\phi_t,c_t,a,z)]$, where $a\sim\pi_\theta(\cdot\mid s_t,c_t,b_t,z)$. During zero-shot deployment, network parameters remain fixed, while dynamic updates to $c_t$ and $b_t$ allow the policy to adapt as environment evidence accumulates.
\vspace{-5pt}
\subsection{Reward-free continual training}
\label{sec:method_online}
\vspace{-5pt}
At deployment, the downstream task coordinate $z^*$ is given, but the environment dynamics remain unknown. Fine-tuning pretrained models using standard online \gls{rl} algorithms(i.e., TD3~\citep{fujimoto2018addressing}) typically requires reward feedback and risks catastrophic unlearning under tight interaction budgets~\citep{zhou2025efficient,sikchifast} (Appendix~\ref{sec:reward_based_adaptation}).

The \gls{bfm} factorization provides a reward-free alternative. The fixed
coordinate $z^*$ specifies the task, while the successor predictors encode
policy-dependent future occupancies and serve as a
world-model proxy. We therefore freeze $z^*$ and the task encoder, updating only the context encoder, successor ensemble, and policy using reward-free transitions. To gather informative data without deviating from the pretrained behavior manifold, we explore the latent policy space and filter candidate behaviors based on their predicted value under $z^*$.

Unconstrained exploration driven solely by successor disagreement can direct the agent toward uncertain, task-irrelevant regions (Fig.~\ref{fig:teaser}(c)). To prevent this, we sample $N$ candidate exploration coordinates $\{z_i^E\}_{i=1}^N$. For each candidate $z_i^E$, we draw an action $a_i\sim\pi_\theta(\cdot| s_t,c_t,b_t,z_i^E)$ and evaluate its predicted value under the target task coordinate $z^*$:
\begin{equation}
  \widetilde Q_i
  =
  \sum_{k=1}^K b_{t,k}
  T_{\phi,k}(\phi_t,c_t,a_i,z_i^E)^\top z^*,
  \qquad
  \mathcal Z_\epsilon
  =
  \left\{
    z_i^E \;\middle|\;
    \widetilde Q_i\geq
    \max_{j\in\{1,\ldots,N\}}\widetilde Q_j-\epsilon
  \right\}.
  \label{eq:method_feasible_set}
\end{equation}
Here, $\widetilde Q_i$ estimates the task value of the exploratory candidate $z_i^E$. The set $\mathcal Z_\epsilon$ filters this pool, retaining only the behaviors whose predicted values lie within $\epsilon$ of the highest-value candidate. We then rank this task-compatible subset by its expected reduction in successor-belief entropy.

Let $\mu_{k,i}=T_{\phi,k}(\phi_t,c_t,a_i,z_i^E)$ denote ensemble member $k$'s successor prediction for candidate $i$. Treating this prediction as a hypothetical outcome, we apply the compatibility rule from~\eqref{eq:method_belief_update} to compute the counterfactual belief for member $j$:
\begin{equation}
  b_{t+1,j}^{(k,i)}
  \propto
  b_{t,j}
  \exp\!\left[
    -\frac{\eta}{2\sigma^2}
    (\mu_{j,i}-\mu_{k,i})^\top
    C_\psi
    (\mu_{j,i}-\mu_{k,i})
  \right],
  \label{eq:method_counterfactual_belief}
\end{equation}
normalized across $j$. We rank task-compatible candidates using
the following surrogate for predicted successor-belief entropy reduction:
\begin{equation}
  \Delta\mathcal H_{\mathrm{succ}}(z_i^E;b_t)
  =
  \mathcal H(b_t)
  -
  \sum_{k=1}^K b_{t,k}
  \mathcal H\!\left(b_{t+1}^{(k,i)}\right),
  \qquad
  z_t^E
  =
  \arg\max_{z_i^E\in\mathcal Z_\epsilon}
  \Delta\mathcal H_{\mathrm{succ}}(z_i^E;b_t).
  \label{eq:method_successor_ig}
\end{equation}
Here, $\mathcal H$ denotes entropy. The score is computed from
counterfactual successor predictions and serves as a surrogate for
selecting informative, task-compatible behaviors. We execute the
selected behavior $z_t^E$ and update the belief using observed
transitions. On AntMaze, this score is positively correlated with
observed belief-entropy reductions over subsequent windows of
64 or 128 interactions(see Figure~\ref{fig:entropy-reduction-correlation}).
\begin{figure*}[t]
  \centering
  \begin{minipage}[t]{0.495\textwidth}
    \small
    \refstepcounter{algorithm}\label{alg:adaptive_tdjepa_pretrain}
    \textbf{Algorithm \thealgorithm: Reward-free pretraining.}\\[-8pt]
    \begin{algorithmic}[1]
      \BeginBox[fill=myblue!8]
      \Require Dataset $\gD$, ensemble size $K$, context len $W$
      \State Initialize networks and target networks; $b_0\leftarrow\mathbf{1}/K$
      \EndBox
      \While{not converged}
        \State $H_t,(s_t,a_t,s_{t+1})\sim\gD$, $z\sim p(z)$
        \State $(c_t)\leftarrow\operatorname{LCL}(H_t)$
        \State $\mathcal L_{\mathrm{LCL}}\leftarrow
          \mathcal L_{\mathrm{LDM}}+\mathcal L_{\mathrm{IDM}}+\mathcal L_{\mathrm{FDM}}$
          (\eqref{eq:method_ldm}-\eqref{eq:method_fdm})
        \State Compute $\delta_{k,t}$ and update $b_{t+1}$
          (\eqref{eq:method_successor_surprise}-\eqref{eq:method_belief_update})
        \State Compute $\mathcal L_{\mathrm{TDJ}}$ (Sec.~\ref{sec:preliminaries})
        \State $\mathcal L_\pi\leftarrow-\E_{a\sim\pi_\theta}
          [Q_b(\phi_t,c_t,a,z)]+\lambda_{\mathrm{BC}}
          \mathcal L_{\mathrm{Flow\text{-}BC}}$ (\eqref{eq:method_belief_critic} \& \ref{eqn:flow_reg})
        \State $\mathcal L\leftarrow\mathcal L_{\mathrm{LCL}}
          +\mathcal L_{\mathrm{TDJ}}+\mathcal L_\pi$
        \State $\operatorname{backward}(\mathcal L)$; update target networks
      \EndWhile
    \end{algorithmic}
  \end{minipage}\hfill
  \begin{minipage}[t]{0.485\textwidth}
    \small
    \refstepcounter{algorithm}\label{alg:adaptive_tdjepa_online}
    \textbf{Algorithm \thealgorithm: Test-time training (reward-free).}\\[-8pt]
    \begin{algorithmic}[1]
      \BeginBox[fill=myblue!8]
      \Require Policy $\pi_\theta$, task coordinate $z^*$, budget $B$
      \State Freeze $z^*$ (Fig.~\ref{fig:method_overview}(B)); $b_0\leftarrow\mathbf{1}/K$; $\mathcal D_{\mathrm{on}}\leftarrow\{\}$
      \EndBox
      \For{$t=0,\ldots,B-1$}
        \If{resampling exploration behavior $z^E$}
          \State $z_t^E\leftarrow$ ~\eqref{eq:method_successor_ig}
        \EndIf
        \State $a_t\sim\pi_\theta(\cdot\mid s_t,c_t,b_t,z_t^E)$
        \State Observe $(s_{t+1},d_t)$; $H_{t+1}\leftarrow(H_t,a_t,s_{t+1})$
        \State $(c_{t+1})\leftarrow\operatorname{LCL}( H_{t+1})$
        \State Update $b_{t+1}$ using ~\eqref{eq:method_belief_update}
        \State $\mathcal D_{\mathrm{on}}\leftarrow\mathcal D_{\mathrm{on}}
          \cup\{(s_t,a_t,s_{t+1},d_t)\}$
        \If{$|\mathcal D_{\mathrm{on}}|\geq W$}
          \State Sample $H_t,(s_t,a_t,s_{t+1},d_t)\sim\mathcal D_{\mathrm{on}}$
          \State Compute Algorithm~\ref{alg:adaptive_tdjepa_pretrain} losses with $(\psi,z^*)$ fixed
          \State $\operatorname{backward}(\mathcal L)$; update target networks
        \EndIf
      \EndFor
    \end{algorithmic}
  \end{minipage}
  \vspace{-5pt}
\end{figure*}

\vspace{-5pt}
\section{Experimental Results}
\vspace{-5pt}
\label{sec:experiments}
Our aim to study how continual training improves the adaptation of \glspl{bfm} to unseen dynamics. We conduct extensive experiments across multiple baselines and ablations to evaluate the proposed design. Specifically, we ask: \emph{(i)} does adaptive-prior pretraining improve zero-shot transfer (Sec~\ref{sec:zero_shot}); \emph{(ii)} can continual training recover performance under unseen dynamics and, if so, which explore-exploit strategy most effectively improves upon zero-shot performance during \gls{tta} (Sec~\ref{sec:continual_training})? 

\textbf{Experimental setup.} We evaluate offline-to-online adaptation: agents are pretrained on offline data (nominal dynamics), the pretraining buffer is unavailable at deployment, and they receive a limited online interaction budget. We use the following benchmark environments:
\begin{itemize}[leftmargin=*]
    \item \textit{Navigation.} {PointMaze} (\texttt{PM-randN}, where $N$ is the number of training layouts) contains procedurally generated maze layouts. We pretrain on offline data collected by a random policy over 1, 3, 10, or 30 training layouts and evaluate on 20 held-out layouts with \textit{easy}, \textit{medium}, and \textit{hard} configurations, yielding 60 test configurations. This setting tests adaptation from low-quality, high-coverage offline data. We additionally consider D4RL~\citep{fu2020d4rl} medium and large \texttt{AntMaze} layouts, evaluating five tasks on six unseen layouts per maze size from ODRL~\citep{lyu2024odrl}, yielding another 60 test configurations. This setting tests adaptation with more limited offline coverage and diversity.
    \item \textit{Locomotion.} We pretrain \texttt{HalfCheetah} and \texttt{Ant} on D4RL medium-quality data collected under nominal dynamics~\citep{fu2020d4rl} and evaluate under morphology (3) and friction (3) shifts per environment~\citep{lyu2024odrl}, totaling 12 test configurations.
    \item \textit{Dexterous manipulation.} We pretrain {Adroit Pen}~\citep{rajeswaran2017learning} on offline data and evaluate under broken-joint (3) and shrunk-finger (3) shifts~\citep{lyu2024odrl}, totaling six test configurations. These changes may require new behaviors, motivating comparison of reward-free and reward-based continual training. Additional details are in Appendix~\ref{sec:extra_exps}.
    \item {\color{black}\textit{Humanoid motion tracking.}
    We study online-to-online adaptation in the G1 humanoid, pretraining
    models for 50M transitions under nominal dynamics using a retargeted
    LAFAN1 walking reference~\citep{harvey2020robust}. All policies use proprioceptive observations and the supplied motion reference, without visual or terrain observations. At test time, we
    evaluate zero-shot policies and reward-free continual training
    under friction (5), wind (3), slope (4), and terrain-roughness (2)
    shifts, totaling 14 test configurations (see App.~\ref{appx:humanoid} for more details). }

\end{itemize}

\begin{figure*}[t]
  \centering
  \includegraphics[width=\textwidth]{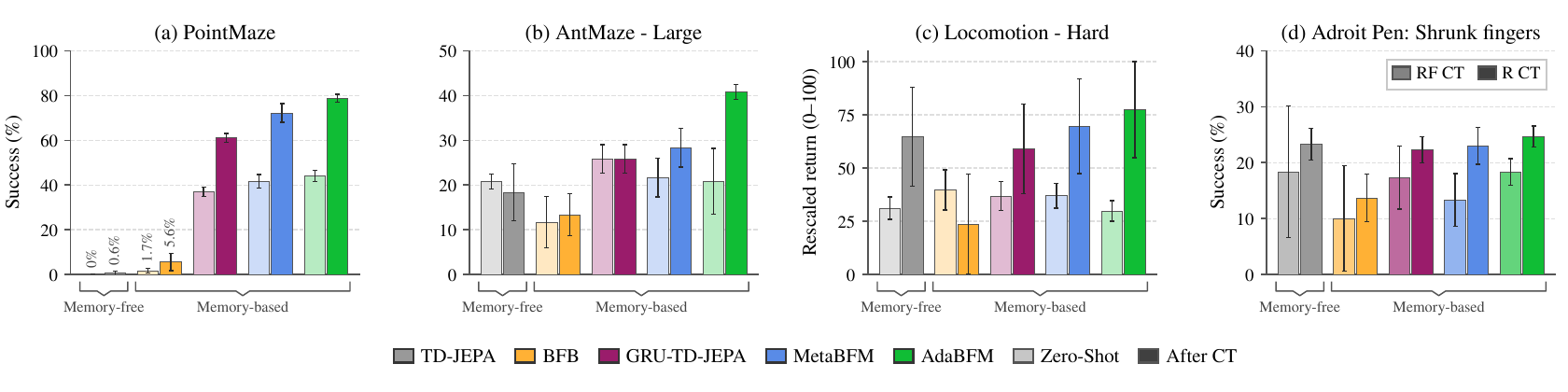}
  \vspace{-20pt}
\caption{\small\textbf{Adaptation to unseen dynamics.} Performance of zero-shot and continually trained policies across baselines, averaged over \textbf{(a)} all \texttt{PM-rand30} tasks, \textbf{(b)} \texttt{AntMaze-Large} tasks, \textbf{(c)} four hard locomotion domains, and \textbf{(d)} three shrunk-finger variants of \texttt{Adroit Pen}. Locomotion returns are shown on a normalized scale. Continual training (CT) is reward-free unless indicated otherwise, with RF CT and R CT denoting reward-free and reward-based continual training in \texttt{Adroit Pen}.}
  \label{fig:zero-shot-five-method}
  \vspace{-15pt}
\end{figure*}

\textbf{Baselines.} We compare against TD-JEPA~\citep{bagatella2025td}, a state-of-the-art \textit{memoryless} offline \gls{bfm}. From this, we adapt GRU-TD-JEPA, a recurrent history-conditioned variant~\citep{jeen2025zeroshot}, where the recurrent memory is updated directly through the \gls{bfm} successor objective. We also evaluate BFB~\citep{bobrin2025zero}, which infers an episode-level (fixed) non-causal context\footnote{The official BFB implementation assumes access to test-layout trajectories. We remove this assumption, so our scores are not directly comparable to the original work.}, and MetaBFM~\citep{grigsby2026metareinforcement}, which uses \gls{lcl} for timestep-level context inference decoupled from the \gls{bfm} losses. AdaBFM augments this context conditioning with recursive successor beliefs. We also evaluate AdaBFM$_{-\mathrm{LCL}}$, which removes the context encoder while retaining the successor ensemble and history-dependent control through recursive belief updates. Unless stated otherwise, \emph{adaptation} denotes reward-free online continual training with gradient updates, while \emph{zero-shot adaptation} relies solely on in-context or recursive-belief inference with fixed network parameters (see App.~\ref{sec:appx-baselines}).

\textbf{Evaluation and TTA setup.} After reward-free pretraining, we infer the downstream task coordinate $z^*$ from offline reward-labeled samples (Fig.~\ref{fig:method_overview}(B)). For maze tasks, we generate these samples by relabeling pretraining states with the target goal. Methods are first evaluated zero-shot in Sec~\ref{sec:zero_shot}, then trained continually on reward-free online transitions within a fixed interaction budget in Sec~\ref{sec:continual_training}. Results are averaged over 10 evaluation seeds across 4 pretraining seeds (Appendix~\ref{sec:method_updates}).
\vspace{-8pt}
\subsection{Does adaptive pretraining improve zero-shot transfer?}
\label{sec:zero_shot}
Fig.~\ref{fig:zero-shot-five-method}\textbf{(a-c)} compares zero-shot performance across navigation and hard locomotion shifts, while Table~\ref{tab:pointmaze-pen-tta}\textbf{(b)} presents the corresponding results for Adroit Pen. We highlight key observations below.

\textbf{Memoryless vs Memory-based.}
Memoryless \glspl{bfm} struggle on navigation tasks, particularly when pretrained across diverse dynamics, which can be attributed to latent representation interference as also observed in~\citep{bobrin2025zero}. Memory-based methods achieve substantially higher average zero-shot success in this setting. However, this advantage is less consistent in locomotion, where subsequent actions can often compensate for previous errors, making trajectories easily recoverable. In contrast, in navigation tasks where an agent may become stuck in corridor (Fig.~\ref{fig:teaser}B).

\textbf{Successor belief.}
Beyond MetaBFM's context encoding, AdaBFM recursively reweights successor hypotheses using observed transition consistency during zero-shot deployment \textcolor{black}{(Figs.~\ref{fig:succ-measure-all30} and~\ref{fig:succ-measure-all20})}. This allows its policy adapt to unseen dynamics without parameter updates and contribute to its stronger navigation performance. The ensemble-size ablation further examines this contribution (Figure~\ref{fig:random30-ensemble-size}).

\textbf{Need for continual training.}
Zero-shot performance remains limited on difficult navigation tasks and severe morphology and friction shifts, motivating online updates to adapt predictions and control to unseen dynamics (Appendices~\ref{app:extra_pointmaze} and~\ref{app:loco_extra}). We next study online exploration strategies and evaluate reward-free continual training.

\begin{table*}[t]
  \vspace*{2pt}
  \centering
  \small
  \providecommand{\seedstd}[1]{{\scriptsize$\pm$#1}}
  \setlength{\tabcolsep}{4.5pt}
  \begin{minipage}[t]{0.49\textwidth}
    \centering
    \textbf{(a) Exploration Strategy}\par\smallskip
    \scalebox{0.95}{%
\begin{tabular}{lcc}
  \toprule
  Rule & AUC $\uparrow$ & Success $\uparrow$ ($\Delta$) \\
  \midrule
  Task only
    & 30.21\seedstd{1.94} & 44.17\seedstd{3.54} {\scriptsize(+29.17)} \\
  Random feasible
    & 29.92\seedstd{4.48} & 47.50\seedstd{3.54} {\scriptsize(+32.50)} \\
  SF disagreement
    & 29.17\seedstd{4.60} & 46.67\seedstd{2.36} {\scriptsize(+31.67)} \\
  LCL error
    & 30.17\seedstd{2.00} & 45.00\seedstd{2.36} {\scriptsize(+30.00)} \\
  Belief ER
    & \textbf{40.50\seedstd{4.83}}
    & \textbf{56.70\seedstd{2.90}} {\scriptsize(+41.70)} \\
  \bottomrule
\end{tabular}%
    }
  \end{minipage}
  \hfill
  \begin{minipage}[t]{0.49\textwidth}
    \centering
    \textbf{(b) Parameter group finetuned}\par\smallskip
    \scalebox{0.92}{%
      \begin{tabular}{lcc}
        \toprule
        Scope & AUC $\uparrow$ & Success $\uparrow$ \\
        \midrule
        $z_\pi$ only
          & 13.69\seedstd{4.03} & 32.22\seedstd{5.09} \\
        \quad $+$ LCL only
          & 7.06\seedstd{2.25} & 33.89\seedstd{3.85} \\
        \quad $+$ Actor/critic only
          & 29.61\seedstd{1.75} & 48.33\seedstd{1.67} \\
        Full adaptation (all)
          & \textbf{40.50\seedstd{4.83}}
          & \textbf{56.70\seedstd{2.90}} \\
        \bottomrule
      \end{tabular}%
    }
  \end{minipage}
\caption{\small\textbf{AdaBFM ablations on PM-rand task.} (a) Exploring for epistemic uncertainty and (b) parameters updated online.}
  \label{tab:task5-tta-ablations}
  \vspace{-10pt}
\end{table*}
\subsection{Does continual training improve adaptation?}
\label{sec:continual_training}
Before evaluating test-time adaptation (\gls{tta}), we first establish an effective online exploration strategy, as exploration choices strongly dictate performance under tight interaction budgets.

\textbf{Exploration strategies for sample-efficient adaptation.} To evaluate these components in AdaBFM, we use the same pretrained initialization, interaction budget, and fine-tuning parameter groups, while varying only the online collection rule. We compare five distinct strategies. \emph{(i) Task-only} executes the downstream policy by freezing $z^*$. \emph{(ii) Random-feasible} samples evidence goals uniformly within the feasible set $z_t^E \sim \operatorname{Unif}(\mathcal{Z}_\epsilon)$ defined in \eqref{eq:method_feasible_set}. \emph{(iii) Successor disagreement} selects the candidate with the highest ensemble dispersion in feature space. \emph{(iv) LCL prediction error}~\citep{grigsby2026metareinforcement} selects the candidate with the highest predicted dynamics error $\widehat{\mathcal{L}}_{\mathrm{LCL}}(z_i^E)$. \emph{(v) Successor-belief entropy reduction (Belief ER)} (AdaBFM)
selects the candidate with the largest value of the surrogate
score in~\eqref{eq:method_successor_ig}. Except for task-only collection, all strategies select candidates
from the task-compatible set $\mathcal{Z}_\epsilon$.\footnote{Restricting candidates to $\mathcal{Z}_\epsilon$ utilizes the known task coordinate without requiring online reward observations, avoiding hand-crafted exploration schedules.} Tables~\ref{tab:task5-tta-ablations}\textbf{(a)} and~\ref{tab:hc-apebfm-collection-rules} report results on exploration strategy on \texttt{PM-rand} and locomotion.

In maze environments, \textit{belief ER} outperforms other exploration strategies by $10\%$. Because agents easily become locally trapped in mazes, \textit{belief ER} probes regions where ensemble members disagree and resolves environmental ambiguity through continual training (Fig.~\ref{fig:teaser}\textbf{(c)}). In contrast, naive disagreement acts as a purely dynamic intrinsic motivation, distracting the agent from the task. In locomotion, where task diversity is more constrained and primarily focused on forward motion, simpler strategies such as \textit{task-only} collection also perform well.

\textbf{Regularization in continual training.} Latent task inference $z_r$ depends on the reward dataset (Sec~\ref{sec:preliminaries}). We conduct a constrained search within the skill space to collect
online experience guided by predicted successor-belief entropy
reduction, as moving off this task manifold causes
unlearning~\citep{sikchifast}
(see Appendix~\ref{sec:reward_based_adaptation}).

\textbf{Fine-tuning parameter groups.}
\label{sec:exp_update_scope}
Using successor-belief entropy-reduction for ranking exploration candidates, we evaluate which parameter groups to fine-tune during online adaptation. All configurations perform an exploratory search over candidate latents $z^E \in \mathcal Z_\epsilon$ (maximizing expected belief-entropy reduction) and feed $z^E$ to the policy $\pi(a \mid s, z^E)$ for environment rollouts. We compare four parameter group configurations:
\emph{(i) $z^E$ search only} optimizes only the exploratory behavior latent $z^E$ while keeping all network weights frozen~\citep{sikchifast}.
\emph{(ii) $+$\,LCL only} fine-tunes the LCL context encoder alongside $z^E$ search.
\emph{(iii) $+$\,Actor/critic only} fine-tunes the actor and successor critic alongside $z^E$ search while leaving the context encoder frozen.
\emph{(iv) Full adaptation} fine-tunes all parameter groups jointly ($z^E$, LCL context encoder, actor, and successor critic). We observe that adapting \textit{all} actor-critic parameters yields the largest improvement (Table~\ref{tab:task5-tta-ablations}\textbf{(b)}). Updating successor features refines both the world representation and the policy. Consequently, all subsequent AdaBFM continual-training experiments combine exploration guided by predicted entropy reduction with full adaptation over short reward-free episodes.

\textbf{Continual training results.} Across 23 aggregate tasks (5 navigation, 12 locomotion, and 6 manipulation), AdaBFM achieves the highest mean score in 16 following continual training. Continual training broadly improves performance across baselines in the four benchmark summaries (Fig.~\ref{fig:zero-shot-five-method}), reward-free adaptation increases AdaBFM's aggregate score by 28\% relative to zero-shot performance, compared to 20\% for MetaBFM and 10\% for GRU-TD-JEPA.

Detailed domain-specific breakdowns support these trends. Table~\ref{tab:o2o-layout-scaling} reports PointMaze continual training results and zero-shot gains, while Table~\ref{tab:antmaze_full} presents evaluations on AntMaze. 

\begin{figure*}[t]
  \centering
  \includegraphics[width=0.95\textwidth]{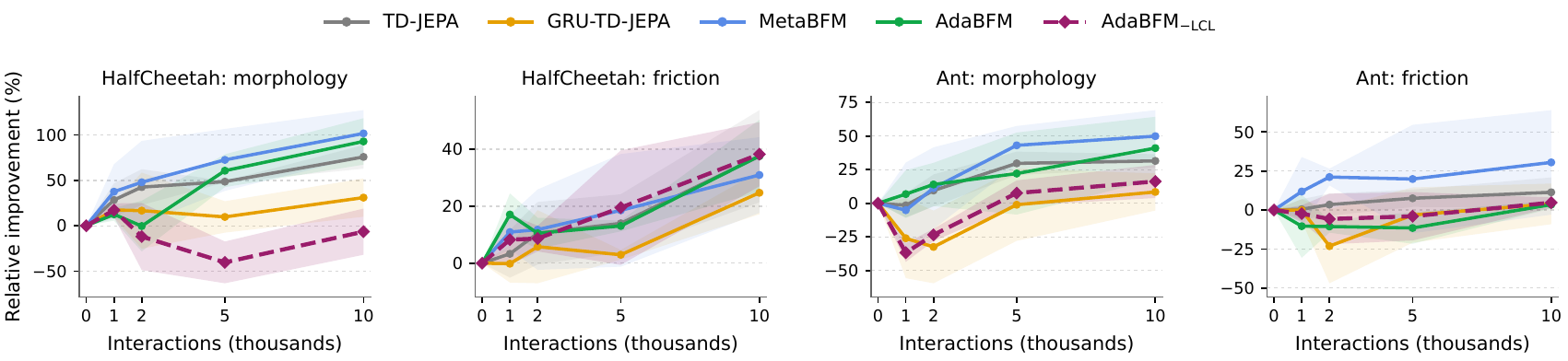}
  \vspace{-8pt}
\caption{\small\textbf{Training progression of locomotion tasks under dynamics shifts.} Test-time adaptation progression evaluated over reward-free online transitions (see Tables~\ref{tab:halfcheetah-tta} and~\ref{tab:ant-tta}, as well as Fig.~\ref{fig:full_halfcheetah-online-adaptation} for full table).}
  \label{fig:halfcheetah-online-adaptation}
    \vspace{-12pt}
\end{figure*}

Locomotion's continual training progression is shown in Fig.~\ref{fig:halfcheetah-online-adaptation} alongside Tables~\ref{tab:halfcheetah-tta} and~\ref{tab:ant-tta}, and Table~\ref{tab:pen-ct-reward-comparison} summarizes performance on {Adroit Pen}.

\textbf{Continual training on hard tasks.} Hard locomotion restricts
joint motion or body size, while hard PointMaze requires longer paths.
In locomotion, AdaBFM$_{-\mathrm{LCL}}$ achieves higher post-CT returns
under HalfCheetah friction shifts and easy Ant morphology, but
underperforms full AdaBFM across all HalfCheetah morphology shifts
and medium/hard Ant morphology. This suggests that explicit context
learning can be particularly useful under more challenging structural
changes, while recursive successor beliefs alone can suffice for more
recoverable dynamics shifts. Visualizing successor representations
in PointMaze (Figures~\ref{fig:succ-measure-all30}
and~\ref{fig:succ-measure-all20}) reveals that AdaBFM maintains
temporal consistency. In contrast, MetaBFM remains overly optimistic
about path lengths.

{\color{black}
\textbf{Continual training on Adroit.}
Broken joints and shrunk fingers can invalidate pretrained
skills, requiring behavioral recovery. Prior work shows that
residual and recurrent policies can use action-response history
to compensate for actuator faults~
\citep{deng2026residual,openai2019solvingrubikscuberobot}.
GRU-TD-JEPA's strong zero-shot performance is consistent with
this role, as its memory is trained through successor prediction,
a \gls{bfm} analogue of shaping memory through value
losses~\citep{tarasov2025yes,ni2022recurrent}.
AdaBFM$_{-\mathrm{LCL}}$ achieves comparable aggregate
performance, with both methods performing well under broken joints.
Under hard shrunk-finger shifts, full AdaBFM performs best
after both reward-free and reward-based CT, suggesting that
explicit context learning helps adapt to changes in finger geometry.
Since reward-free CT provides limited recovery under severe shifts,
we also evaluate reward-based CT using binary online rewards
for optimistic task inference~\citep{rupf2025optimistic},
refining the task coordinate alongside successor and policy updates
(Table~\ref{tab:pen-ct-reward-comparison},
Appendix~\ref{sec:reward_based_adaptation}).
}

\begin{table*}[t]
  \vspace*{2pt}
  \centering
  \small
  \providecommand{\seedstd}[1]{}
  \renewcommand{\seedstd}[1]{{\tiny$\pm$#1}}

  \begin{minipage}[t]{0.91\textwidth}
    \begin{minipage}[t]{0.56\linewidth}
      \vspace{0pt}
      \centering
      \textbf{(a) PointMaze (offline training layouts)}\par
      \setlength{\tabcolsep}{4pt}
      \renewcommand{\arraystretch}{1.0}
      \noindent\resizebox{\linewidth}{!}{%
        \begin{tabular}{@{}lrrr@{}}
          \toprule
          Method & 1 & 10 & 30 \\
          \midrule
          TD-JEPA
            & 2.4\seedstd{0.8} {\tiny(+2.4)}
            & 1.1\seedstd{0.6} {\tiny(+1.1)}
            & 0.6\seedstd{1.0} {\tiny(+0.6)} \\
          GRU-TD-JEPA
            & 51.7\seedstd{4.4} {\tiny(+30.0)}
            & 56.7\seedstd{1.7} {\tiny(+25.7)}
            & 61.1\seedstd{1.9} {\tiny(+24.1)} \\
          MetaBFM
            & \textbf{61.1\seedstd{5.1} {\tiny(+48.7)}}
            & 72.8\seedstd{3.5} {\tiny(+32.6)}
            & 72.2\seedstd{4.2} {\tiny(+30.5)} \\
          AdaBFM
            & 52.2\seedstd{6.7} {\tiny(+41.7)}
            & \textbf{76.7\seedstd{5.0} {\tiny(+33.7)}}
            & \textbf{78.9\seedstd{1.7} {\tiny(+34.8)}} \\
          \bottomrule
        \end{tabular}%
      }\par
    \end{minipage}\hfill%
    \begin{minipage}[t]{0.42\linewidth}
      \vspace{0pt}
      \centering
      \begingroup
      \color{black}
      \textbf{(b) Adroit Pen (all shifts)}\par
      \setlength{\tabcolsep}{4pt}
      \renewcommand{\arraystretch}{1.0}
      \noindent\resizebox{\linewidth}{!}{%
        \begin{tabular}{@{}lrrr@{}}
          \toprule
          Method & ZS & RF CT & R CT \\
          \midrule
          TD-JEPA
            & 8.8\seedstd{4.9}
            & 14.2\seedstd{8.2}
            & 24.0\seedstd{1.9} \\
          GRU-TD-JEPA
            & \textbf{25.0\seedstd{4.7}}
            & \textbf{20.2\seedstd{9.2}}
            & 22.7\seedstd{4.2} \\
          BFB
            & 4.7\seedstd{1.9}
            & 6.7\seedstd{4.7}
            & 16.0\seedstd{3.8} \\
          MetaBFM
            & 4.2\seedstd{4.5}
            & 9.7\seedstd{5.2}
            & 22.8\seedstd{2.1} \\
          AdaBFM
            & 7.0\seedstd{9.0}
            & 16.7\seedstd{4.7}
            & \textbf{25.5\seedstd{0.7}} \\
          Ada-GRU
            & 16.0\seedstd{0.3}
            & 14.9\seedstd{1.8}
            & 16.3\seedstd{2.5} \\
          AdaBFM$_{-\mathrm{LCL}}$
            & 21.9\seedstd{1.8}
            & 19.9\seedstd{2.8}
            & 20.8\seedstd{4.3} \\
          \bottomrule
        \end{tabular}%
      }\par
      \endgroup
    \end{minipage}
  \end{minipage}\par

\caption{\small\textbf{Continual training under unseen dynamics.}
  Success (\%) on PointMaze (60 configurations) and Adroit Pen
  \textcolor{black}{(six configurations spanning broken joints and shrunk fingers, see full Table~\ref{tab:pen-ct-reward-comparison})}.
  Parentheses show gains over zero-shot.
  ZS, RF CT, and R CT denote zero-shot, reward-free CT,
  and reward-based CT.}
  \label{tab:pointmaze-pen-tta}
  \vspace{-8pt}
\end{table*}

\begin{figure*}[t]
  \centering
  \begin{minipage}[t]{0.68\textwidth}
    \vspace{-4pt}
    \centering
    \includegraphics[width=\linewidth]{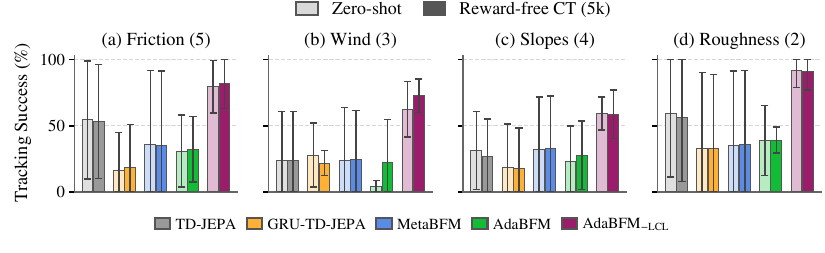}
    \caption{\small\color{black}
\textbf{Humanoid adaptation under unseen dynamics.}
Tracking success before and after reward-free continual training,
averaged over different configurations (see Tables~\ref{tab:humanoid-terrain} and~\ref{tab:humanoid-friction-wind}).}
    \label{fig:humanoid-tracking-summary}
  \end{minipage}\hfill%
  \begin{minipage}[t]{0.30\textwidth}
    \vspace{0pt}
    \centering
    \begingroup
    \color{black}
    \scriptsize
    \setlength{\tabcolsep}{2pt}
    \renewcommand{\arraystretch}{1.0}
    \begin{tabular}{@{}lcc@{}}
      \toprule
      Method & ZS (\%) & CT (\%) \\
      \midrule
      TD-JEPA
        & $0.0 \pm 0.0$ & $0.0 \pm 0.0$ \\
      GRU-TD-JEPA
        & $26.4 \pm 3.4$ & $30.3 \pm 4.3$ \\
      MetaBFM
        & $31.1 \pm 2.1$ & $38.3 \pm 2.9$ \\
      AdaBFM
& $\mathbf{33.3 \pm 5.0}$ & $\mathbf{50.8 \pm 5.5}$ \\
      \bottomrule
    \end{tabular}
    \captionof{table}{\small\color{black}
    \textbf{Continual adaptation to dynamics shifts.} 
Success across continually changing PointMaze layouts. 
}
    \label{tab:continual-pointmaze}
    \endgroup
  \end{minipage}
  \vspace{-10pt}
\end{figure*}

{\color{black}
\textbf{Continual training on humanoid tracking.}
Across 14 unseen dynamics shifts,
$\mathrm{AdaBFM}_{-\mathrm{LCL}}$ achieves the highest
mean tracking success in 13 configurations, both zero-shot
and after reward-free CT. In aggregate, its absolute
tracking-success advantage over the strongest baseline
TD-JEPA is approximately 30\% zero-shot and 35\%
after CT (Table~\ref{tab:humanoid-overall}).
Both AdaBFM variants use task-compatible exploration guided by predicted successor-belief entropy reduction
(see Figure~\ref{fig:humanoid-tracking-summary},
Tables~\ref{tab:humanoid-friction-wind}
and~\ref{tab:humanoid-terrain}).
}

{\color{black}
\textbf{History-dependent adaptation beyond explicit context learning.}
Removing LCL does not make AdaBFM history-free. Its recursive
successor belief integrates evidence from past transitions and
conditions the policy on the inferred dynamics. Thus
$\mathrm{AdaBFM}_{-\mathrm{LCL}}$ remains history-dependent
without an explicit context encoder. This distinguishes
belief-based adaptation from explicit context learning whose
benefits vary across benchmarks.

In navigation explicit context helps distinguish layout-dependent
transition patterns and reduce representation interference when
pretraining across diverse mazes~\citep{bobrin2025zero}.
Here the variation spans spatially distributed wall constraints
whereas locomotion and humanoid benchmarks vary selected physical
properties while preserving the motion objective.
This explains why learned context is particularly useful
in navigation (Table~\ref{tab:random30-lcl-descriptive-comparison})
but provides less consistent benefits in control.
Similarly in Adroit Pen $\mathrm{AdaBFM}_{-\mathrm{LCL}}$
achieves comparable aggregate performance to GRU-TD-JEPA
and remains competitive under broken-joint shifts.
This suggests that recursive belief updates can also support
history-dependent behavioral recovery in manipulation.

In humanoid tracking $\mathrm{AdaBFM}_{-\mathrm{LCL}}$
outperforms full AdaBFM on 13 of the 14 shifted configurations and MetaBFM on all 14 after reward-free CT
(Tables~\ref{tab:humanoid-friction-wind}
and~\ref{tab:humanoid-terrain}).
These findings are consistent with prior observations that
explicit history conditioning can impair humanoid transfer
and robotic policy execution~
\citep{liao2026beyondmimic,park2026behavioralcloningmystery}.
This does not imply that history is unnecessary since unknown
dynamics can remain hidden even when the physical state is Markovian.
Rather the ablation distinguishes explicit context encoding from
belief-based integration of interaction history and highlights
AdaBFM's adaptation mechanisms beyond the context encoder
shared with MetaBFM. This distinction is also consistent with
memoryless TD-JEPA remaining competitive in locomotion and
humanoid control despite failing on diverse-layout navigation tasks.
}

\vspace{-5pt}
\subsection{\textcolor{black}{Can AdaBFM adapt to continually changing dynamics?}}
\vspace{-5pt}
\label{sec:continual_dynamics}
\textcolor{black}{
We extend \texttt{PM-rand30} to continually changing dynamics across
20 held-out layouts by alternating route-blocking gates every 1,000 steps.
A switch is counted as successful if the agent reaches the goal before
the next switch. We compare zero-shot inference and reward-free continual
training across baselines, with results presented in
Table~\ref{tab:continual-pointmaze}. AdaBFM recursively updates a posterior
belief over successor ensemble members using observed transition
consistency. Reweighting these hypotheses as new evidence arrives allows
it to revise predictions of goal reachability and guide the policy toward
alternative pathways when previously viable routes become blocked (See figure~\ref{fig:continual-belief-evolution} for full belief evolution and trajectories.).
}

\vspace{-5pt}
\section{Discussion}
\vspace{-5pt}
\label{sec:discuss}
Reframing \glspl{bfm} as adaptive Bayesian priors over environment
dynamics, AdaBFM extends their role beyond zero-shot execution.
Using ensembles of successor predictors as world-model proxies bridges
representation learning and active exploration, allowing agents to
continuously refine their world model during interaction without
relying on test-time planning.

\textbf{Conclusion.}
We present AdaBFM, a framework for continual training of behavioral
foundation models from reward-free online experience. By modeling
\glspl{bfm} as history-dependent adaptive priors through a causal
context encoder, a belief-weighted successor-feature ensemble, and
task-compatible exploration guided by predicted successor-belief
entropy reduction, AdaBFM addresses unseen environment dynamics.
Across navigation, locomotion, dexterous manipulation, and humanoid
tracking, our results support zero-shot adaptation and further
adaptation through reward-free continual training, with particularly
strong benefits from belief-guided exploration in navigation.

\textbf{Limitations and future work.}
Our primary formulation isolates adaptation to novel dynamics by assuming a known downstream task inferred from offline reward data. When the offline dataset provides insufficient coverage of the downstream goal region, this assumption can limit performance. Additionally, successor ensembles offer only a finite proxy for the true dynamics posterior. Developing parameter-efficient posterior approximations and extending belief-guided adaptation to high-dimensional visual domains present promising avenues for future research.
\newpage

\subsection*{Acknowledgments}
Akash Karthikeyan acknowledges support from the Fonds de recherche du
Québec (FRQ, \href{https://doi.org/10.69777/2009831}{DOI 10.69777/2009831}).
This work was supported by the Canada CIFAR AI Chairs program.
This research was enabled in part by compute resources, and
technical help provided by Mila (\href{https://mila.quebec}{mila.quebec}).

\subsection*{AI use statement}
In this work, we used generative AI tools for tasks with required disclosure, specifically for debugging or editing baseline code implementations, to enable GPU/ 
batch parallization for speed. We have not used generative AI tools for other tasks with required disclosure, such as generating synthetic datasets, developing conceptual frameworks, proposing hypotheses, designing experiments, or interpreting results. Tasks such as formulating mathematical claims and assisting in writing proofs are not applicable to this work. Additionally, we used generative AI tools for tasks with recommended disclosure, specifically for language polishing and formatting results tables, videos and plots. We have not used generative AI tools for literature surveys, brainstorming, or generating research ideas. We have reviewed all AI-assisted work, and all LLM-assisted code optimizations were verified and tested for correctness. We take responsibility for the final content of this work, including text, claims, or artifacts produced with the aid of generative AI.

\subsection*{Reproducibility Statement}
To ensure reproducibility, we include our codebase in the supplementary material. We also present computational cost analyses in Appendix~\ref{sec:computation}, dataset descriptions in Appendix~\ref{sec:extra_exps}, and implementation details in Appendix~\ref{sec:impl_details}.

\newpage
\bibliography{iclr2027_conference}
\bibliographystyle{iclr2027_conference}

\appendix
\newpage
\section*{Appendix}
\section{Additional Experimental Details and Setup}
\label{sec:extra_exps}

We summarize the environments, and test-time dynamics shifts in Table~\ref{tab:env_list}. Across our evaluation suite, dynamics shifts span structural, physical, and morphological perturbations. Also we provide qualitative videos and code for our implementation here~\footnote{We provide qualitative videos and code at \href{https://anonymous.4open.science/w/AdaBFM/}{anonymous.4open.science/w/AdaBFM/} and \href{https://anonymous.4open.science/r/AdaBFM/}{anonymous.4open.science/r/AdaBFM/}, respectively.}. 

\subsection{Navigation}

\begin{figure}[h]
  \centering
  \includegraphics[width=0.8\linewidth]{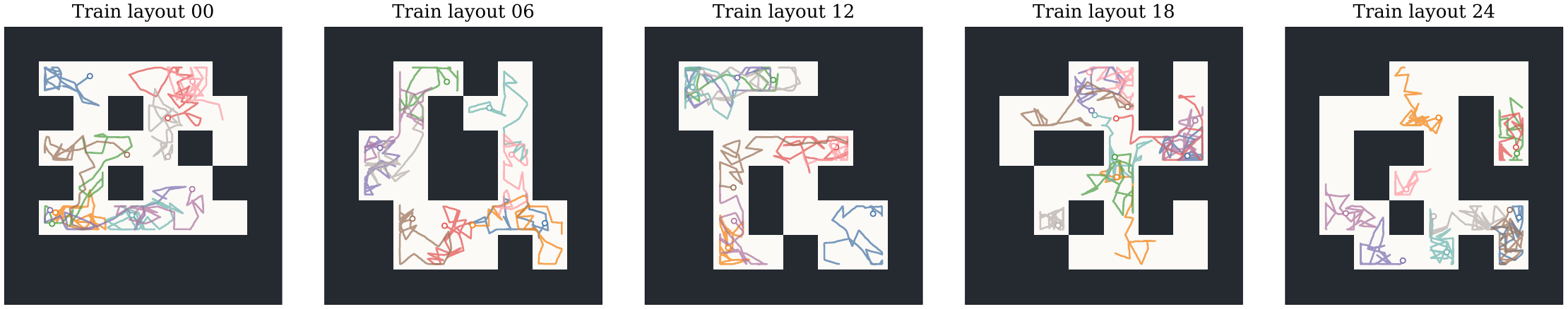}
\caption{\small\textbf{Reward-free offline data.} Ten representative trajectories collected by a random policy across the \texttt{PointMaze} training layouts. The dataset provides broad state coverage but is of low quality (no successful trajectories).}
  \label{fig:pointmaze_offline_data}
\end{figure}

\begin{figure}[h]
  \centering
  \includegraphics[width=0.8\linewidth]{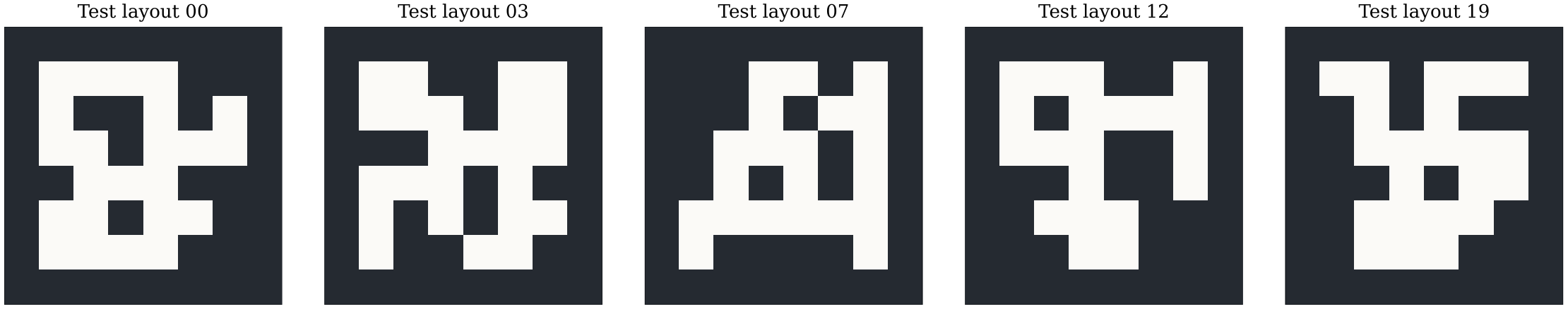}
  \caption{\small\textbf{Unseen layouts.} A subset of the unseen
  \texttt{PointMaze} layouts used for evaluation.}
  \label{fig:pointmaze_heldout_layouts}
\end{figure}

\begin{figure}[h]
  \centering
  \includegraphics[width=0.6\linewidth]{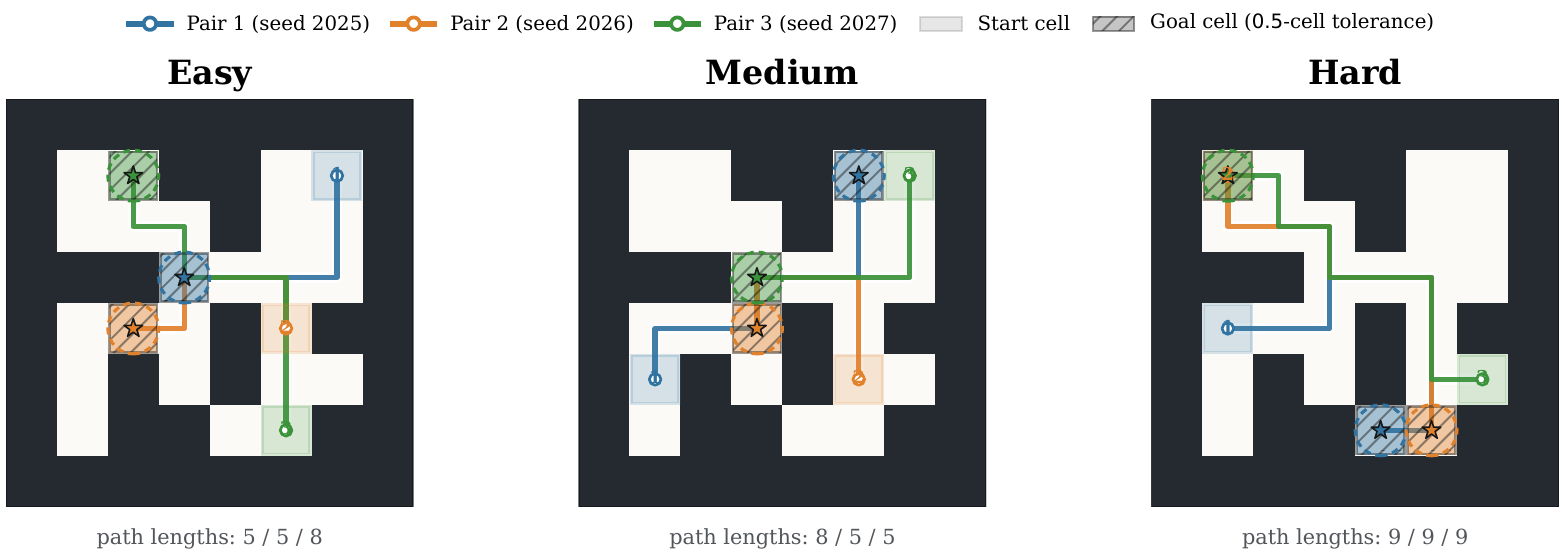}
\caption{\textbf{Evaluation tasks.} Easy, medium, and hard start-goal configurations on an unseen layout, defined by increasing shortest-path distance to the goal. We sample three distinct start-goal pairs for each
layout and difficulty level.}
  \label{fig:pointmaze_tasks}
\end{figure}

\paragraph{PointMaze.}
\label{sec:appx_pointmaze}
Figures~\ref{fig:pointmaze_offline_data} and~\ref{fig:pointmaze_tasks} illustrate \texttt{PointMaze}, a continuous-control MuJoCo environment~\citep{mujoco} with two-dimensional state and action spaces. Pretraining utilizes reward-free trajectories collected by a random policy across a set of training layouts. At evaluation, agents are deployed on unseen layouts (Figure~\ref{fig:pointmaze_heldout_layouts}). The downstream goal is known, with task difficulties (easy, medium, and hard) defined by start-goal pairs of progressively longer shortest-path distances. We aggregate results across 20 held-out layouts, four training seeds, and five evaluation seeds per task. Figure~\ref{fig:teaser}(a) visualizes representative online exploratory trajectories.

\textbf{Environment statistics.} 
Mean shortest-path lengths on train versus test layouts are $6.30$ vs.\ $5.88$ (easy), $6.24$ vs.\ $6.02$ (medium), and $9.37$ vs.\ $9.28$ (hard). Consequently, held-out tasks are slightly shorter on average, which partially explains their marginally higher success rates compared to the train split (Table~\ref{tab:zero-shot-layout-scaling}).

\paragraph{AntMaze.} For \texttt{AM-med}, we pretrain on the \textit{medium}-quality D4RL dataset~\citep{fu2020d4rl} under the nominal layouts \{\textit{medium, large}\}. At test time, we evaluate across the modified environmental layouts specified by \citet{lyu2024odrl}. While prior work restricts evaluation to a single diagonal start-goal pair, we introduce a more rigorous evaluating by testing across five distinct tasks per layout. Because the offline data provides limited state coverage from just one pretraining environment, solving these additional tasks requires robust continual training and sample-efficient exploration to navigate the novel dynamics and reach the downstream goal regions (see results in Table~\ref{tab:antmaze_full}).

\begin{table}[tb]
  \centering
  \scriptsize
  \setlength{\tabcolsep}{3.5pt}
  \renewcommand{\arraystretch}{0.94}
  \begin{tabular*}{\textwidth}{
    @{\extracolsep{\fill}}llrrrp{6.0cm}@{}
  }
    \toprule
    Category & Environment & Obs. & Act. & Horizon & Evaluated variations \\
    \midrule
    LocoNavigate
      & PointMaze & 2 & 2 & 250
      & \texttt{PM-rand} with 30 training and 20 unseen layouts. Easy, medium, and hard tasks. \\
      & AntMaze & 29 & 8 & 1,000
      & \texttt{AM-med} medium and large layouts. One nominal and six modified layouts. Five tasks per layout. \\
    \midrule
    Locomotion
      & Ant & 111 & 8 & 1,000
      & Nominal dynamics (med-quality). Shortened legs at three severities. Friction at $0.5\times$, $2\times$, and $5\times$. \\
      & HalfCheetah & 17 & 6 & 1,000
      & Nominal dynamics (med-quality). Thigh morphology at three severities. Friction at $0.5\times$, $2\times$, and $5\times$. \\
    \midrule
    Dextrous Manipulation
      & Adroit Pen & 45 & 24 & 100/200
      & Nominal environment with 100 steps. Disabled joints and shortened fingers at three severities with 200 steps. \\
      \midrule
\textcolor{black}{Humanoid Tracking}
  & \textcolor{black}{G1}
  & \textcolor{black}{98}
  & \textcolor{black}{29}
  & \textcolor{black}{30\,s}
  & \textcolor{black}{14 dynamics shifts across, friction (5), wind (3),
    slopes (4), and roughness (2). Proprioception and a fixed
    walking reference; no visual inputs.} \\
    \midrule
    OGBench
      & AntMaze Medium & 29 & 8 & 1,000
      & Navigate and Stitch. Five tasks per suite. \\
      & AntMaze Large & 29 & 8 & 1,000
      & Navigate and Stitch. Five tasks per suite. \\
      & SceneManipulator & 40 & 5 & 750
      & Five nominal tasks. \\
    \bottomrule
  \end{tabular*}
\caption{\small \textbf{Overview of environments.} We outline the observation spaces, action spaces, and episode lengths across all domains, detailing the specific layout variations, morphological changes, and friction shifts used for zero-shot and test-time adaptation.}
  \label{tab:env_list}
\end{table}
\subsection{Locomotion}

\begin{figure*}[t]
  \centering
  \includegraphics[width=\textwidth]{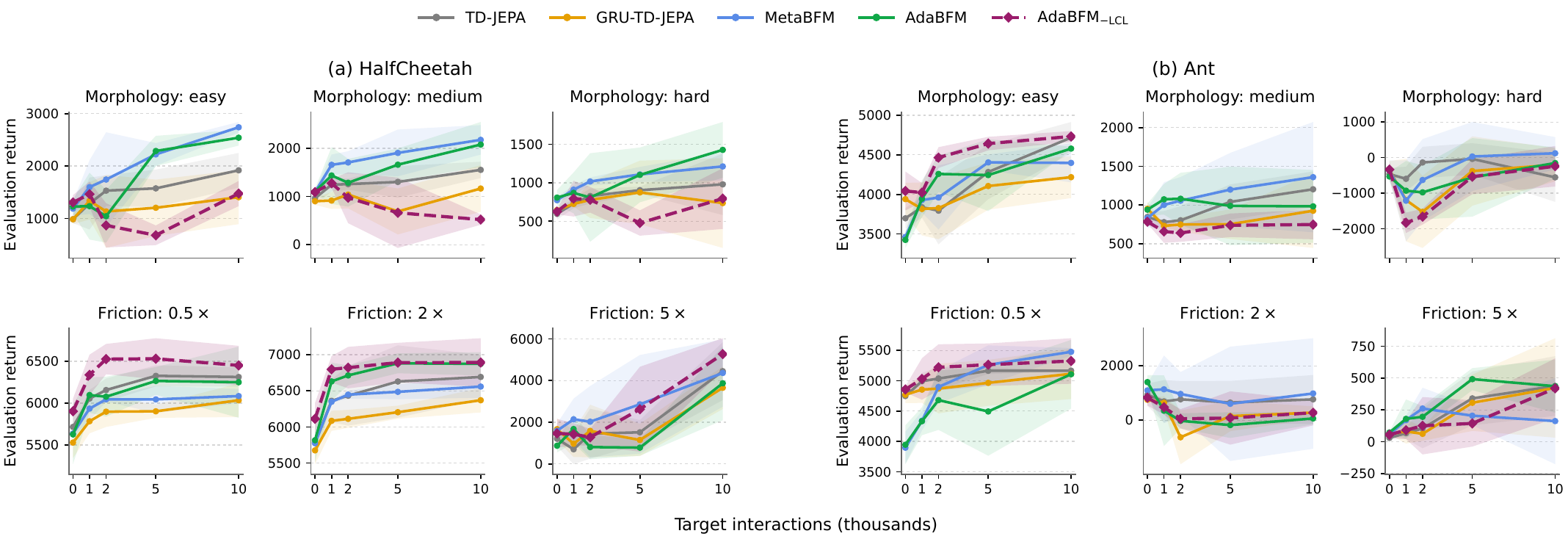}
\caption{\small\textbf{Online adaptation of locomotion tasks under dynamics shifts.} Test-time training progression using reward-free online transitions; no online rewards are used (see Tables~\ref{tab:halfcheetah-tta} and \ref{tab:ant-tta}).}
  \label{fig:full_halfcheetah-online-adaptation}
\end{figure*}

We pretrain all baselines on the \textit{{medium}-quality} D4RL datasets~\citep{fu2020d4rl} under nominal dynamics. Following the dynamics-shift protocol of \citet{lyu2024odrl}, we evaluate on \texttt{HalfCheetah} and \texttt{Ant} across six environments spanning morphological and friction changes. Because these perturbations alter the physical transition dynamics while preserving the underlying objective (i.e., forward locomotion), the task remains identical across offline pretraining and online deployment. This provides an ideal setting to evaluate reward-free adaptation using a fixed task (i.e., skill or behavior). We summarize the final adaptation performance across all shifts in Tables~\ref{tab:halfcheetah-tta} and~\ref{tab:ant-tta}, and visualize the corresponding continual training progression in Figure~\ref{fig:full_halfcheetah-online-adaptation}.

\subsection{Dextrous Manipulation}
We evaluate dextrous manipulation using the \texttt{Pen} task from the \texttt{Adroit} suite~\citep{rajeswaran2017learning}. We pretrain on a uniform mixture of Human, Cloned, and Expert offline datasets (comprising a total of $\sim$1M transitions) collected exclusively under nominal dynamics. To study dynamics adaptation, we evaluate these models across six shifted domains featuring broken joints and shrunk fingers at varying severities~\citep{lyu2024odrl}. Because these morphological shifts fundamentally alter the physical interaction frequently causing the agent to drop the pen recovering performance requires discovering entirely novel manipulation behaviors. Consequently, reward-free continual training alone is insufficient. In this setting, we instead alternate between optimistic task inference (optimizing the task coordinate $z_r$ using online rewards) and continual representation updates using exclusively the online-collected experience buffer.

{\color{black}
\subsection{Humanoid Motion Tracking}
\label{appx:humanoid}
We study online-to-online adaptation using the \texttt{G1} humanoid
in MJLab with GPU-accelerated MuJoCo Warp simulation~\cite{mujoco}.
All methods are pretrained for 50M environment interactions under
nominal dynamics using a retargeted LAFAN1 walking
reference~\citep{harvey2020robust}.
Policies receive proprioceptive observations and the motion reference,
without images, depth, or terrain observations.
We evaluate across 14 shifted configurations spanning friction (5),
wind (3), slopes (4), and terrain roughness (2).

At deployment, we retain the same motion reference and task-code (frozen $z$)
sequence inferred under nominal dynamics. Reward-free continual training updates only the policy,
successor predictors, and context encoders (Figure~\ref{fig:method_overview}). No online rewards or
tracking-error targets are used for the continual training. We compare zero-shot deployment with adaptation after 2,000 and
5,000 gradient updates.

An episode qualifies as tracking success if it completes the
30-second rollout with joint-angle RMSE below $0.25$ rad,
forward-speed MAE below $0.2$ m/s, and distance traveled at least
$60\%$ of the reference distance.
Tables~\ref{tab:humanoid-friction-wind}
and~\ref{tab:humanoid-terrain} present the detailed results.
}

\begin{figure*}[t]
  \centering
  \includegraphics[width=\textwidth]{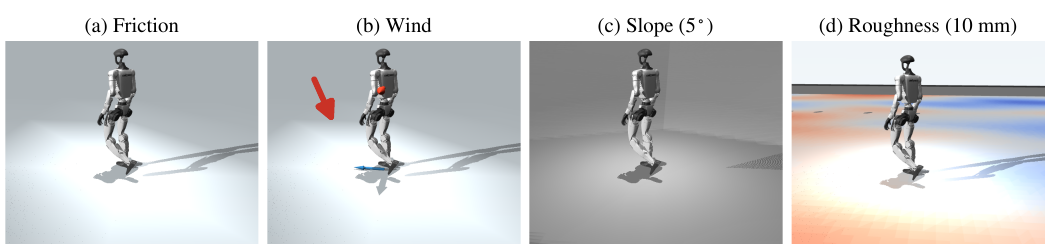}
  \caption{\textcolor{black}{\textbf{Humanoid dynamics shifts.}
  Representative G1 adaptation settings: friction changes, wind,
  a configured $5^\circ$ slope, and $10$\,mm terrain roughness.
  The red arrow indicates wind direction; surface colors highlight
  height variation. Policies receive
  proprioception and the motion reference, without visual inputs.}}
  \label{fig:humanoid-dynamics-setups}
\end{figure*}

\subsection{Baselines}
\label{sec:appx-baselines}
We compare memoryless and memory-based \glspl{bfm} under both zero-shot transfer and reward-free \gls{tta}. This comparison isolates whether interaction history improves adaptation to unseen dynamics, and whether sample-efficient data collection provides additional gains under the same online budget. All the methods receive the same reward-free pretraining data, and the online interaction budget.

\textbf{TD-JEPA.} TD-JEPA~\citep{bagatella2025td} is a zero-shot \gls{bfm} on which our variants are built. We use the authors' official implementation\footnote{\href{https://github.com/facebookresearch/td_jepa.git}{https://github.com/facebookresearch/td\_jepa.git}} as a memoryless baseline. Its policy and successor predictor condition on the current state and task coordinate, but not on interaction history.

\textbf{Belief-FB.} BFB~\citep{bobrin2025zero}\footnote{\href{https://github.com/maxsbob/BeliefConditionedFB.git}{https://github.com/maxsbob/BeliefConditionedFB.git}. The original codebase lacks continuous-control environments, we adapted it for our benchmarks.} is a zero-shot \gls{bfm} that extends Forward-Backward (FB) representations~\citep{touati2023does} by using a non-causal Transformer~\citep{vaswani2017attention} to infer an episode-level dynamics context and condition its successor predictions on this context. This context encoder is pretrained exclusively via a reward-free next-state prediction mean squared error (MSE) loss, after which its parameters are frozen. Furthermore, while the original protocol assumes access to offline trajectories from the test environment, we remove this assumption. Our adaptation infers its context entirely from online transitions collected by its own deployment policy.

\textbf{GRU-TD-JEPA.} We adapt the recurrent \gls{bfm} formulation of \citep{jeen2025zeroshot}\footnote{\href{https://github.com/enjeeneer/bfms-with-memory.git}{https://github.com/enjeeneer/bfms-with-memory.git}} to TD-JEPA. While \citep{jeen2025zeroshot} maintain separate memory modules for the actor and successor predictor, our adaptation utilizes a single, shared GRU to summarize the growing interaction history. This shared encoder conditions both the successor predictor and the policy. Crucially, we apply a stop-gradient operator to the shared features to prevent actor gradients from updating the memory module. Consequently, the recurrent representation is trained exclusively via the TD-JEPA representation loss. Unlike LCL, this baseline employs no separate self-supervised context-learning objective. We choose this design to test whether temporal-difference successor-feature learning alone can induce useful in-context memory, complementing MetaBFM's separately trained self-supervised context encoder and motivated by evidence that reinforcement-learning objectives can improve offline in-context learning~\citep{tarasov2025yes}.

\textbf{MetaBFM.} MetaBFM~\citep{grigsby2026metareinforcement}\footnote{Official code base unavailable} conditions a BFM with latent context learning (LCL, Section~\ref{sec:method_lcl}). Its causal context lets the policy adjust its behavior using observed dynamics history. LCL prediction error can also serve as an intrinsic curiosity signal for exploration. However, under a limited interaction budget, it may prioritize exploring regions unrelated to the downstream task. Moreover, LCL does not explicitly represent uncertainty over successor measures or assess how actions from the current state affect the reachability of task-relevant future states.

\textbf{AdaBFM.} Building on TD-JEPA and LCL, AdaBFM incorporates a bootstrapped successor ensemble to capture alternative successor predictions. Bellman-consistency scores reweight this ensemble into a surrogate successor belief, which conditions the policy to enable adaptive behavior. To resolve dynamics uncertainty, AdaBFM selects task-compatible behaviors that minimize successor-belief entropy, using the resulting reward-free transitions to continually update its successor predictor and policy.

{\color{black}
\textbf{Ada-GRU.} This variant replaces LCL with a shared GRU trained
through belief-weighted successor learning~\citep{jeen2025zeroshot,tarasov2025yes}.
It retains AdaBFM's successor ensemble, recursive belief updates,
and belief-conditioned control. We primarily evaluate this variant on
Adroit Pen to study whether recurrent control improves recovery under
dynamics shifts (Table~\ref{tab:pen-ct-reward-comparison}).

\textbf{AdaBFM$_{-\mathrm{LCL}}$.} This variant removes the LCL encoder
while retaining the successor ensemble and belief-conditioned control.
Removing LCL does not make AdaBFM history-free, its recursive successor
belief still accumulates evidence from past interactions.
}

\subsection{Test-time Adaptation (TTA)}
\label{sec:method_updates}

\textcolor{black}{
Table~\ref{tab:appx-tta-hparams} summarizes the \gls{tta} protocol.
We extend all baselines with continual training using transitions stored
in an online-only replay buffer, without revisiting the offline pretraining
dataset. During \gls{tta}, AdaBFM updates its context encoder
(Section~\ref{sec:appx_lcl}), successor ensemble, and policy, while keeping
the task encoder $\psi$ and task coordinate $z^*$ frozen for navigation
and locomotion. For non-AdaBFM baselines, we use our
\emph{random-feasible} exploration strategy, which samples exploration
coordinates uniformly from the task-compatible feasible set defined
in~\eqref{eq:method_feasible_set}. This strategy requires no ensemble
and provides a strong baseline in our exploration ablations. AdaBFM
instead selects candidates from the same feasible set using
\emph{successor-belief entropy reduction}
(Equation~\ref{eq:method_successor_ig}). Both strategies restrict exploration to the task-compatible feasible
set. Random-feasible samples uniformly from this set, whereas
successor-belief entropy reduction prioritizes candidates expected
to reduce belief uncertainty about the dynamics. Online rewards are used only
in the reward-based dexterous manipulation experiments, where
$z^*$ is refined using reward feedback, we also report a fully
reward-free \gls{tta} variant.
}

\begin{table*}[!ht]
  \centering
  \small
  \setlength{\tabcolsep}{5pt}
  \renewcommand{\arraystretch}{1.05}
  \resizebox{\textwidth}{!}{%
  \begin{tabular}{lcccc}
    \toprule
    TTA setting & Navigation & Locomotion
      & Dexterous manipulation & \textcolor{black}{Humanoid (G1)} \\
    \midrule
    Target-interaction budget $B$
      & 2,000 per layout
      & 10,000 per shift
      & 25,000 per shift
      & \textcolor{black}{$\approx 1{,}000 \times 1{,}024$ per shift} \\
    Episode horizon
      & 250 & 1,000 & 200
      & \textcolor{black}{1,500 (30\,s)} \\
    Update frequency
      & one per transition
      & one per five transitions
      & one per five transitions
      & \textcolor{black}{two per 1,024 transitions} \\
    Total learner iterations
      & 2,000 & 2,000 & 5,000
      & \textcolor{black}{2,000 / 5,000} \\
    Online reward used
      & no & no & yes / no
      & \textcolor{black}{no} \\
    Task encoder $\psi$
      & frozen & frozen & frozen
      & \textcolor{black}{frozen} \\
    Task coordinate $z^*$
      & frozen & frozen & frozen (RF) / updated (R)
      & \textcolor{black}{frozen} \\
    \bottomrule
  \end{tabular}%
  }
  \caption{\small\textbf{Test-time adaptation protocol.}
  Interaction budgets, update frequencies, and frozen task components.
  RF and R denote reward-free and reward-based adaptation.
  In dexterous manipulation, online rewards update $z^*$ only
  in the reward-based protocol. Humanoid uses MJLab with GPU-accelerated MuJoCo Warp simulation across 1,024 parallel environments.}
  \label{tab:appx-tta-hparams}
\end{table*}
\begin{table*}[t]
  \centering
  \scriptsize
  \providecommand{\seedstd}[1]{}
  \renewcommand{\seedstd}[1]{{\tiny$\pm$#1}}
  \setlength{\tabcolsep}{3.2pt}
  \renewcommand{\arraystretch}{0.86}
  \setlength{\aboverulesep}{0.35ex}
  \setlength{\belowrulesep}{0.35ex}
  \setlength{\cmidrulesep}{0.2ex}

  \begin{tabular}{@{}llrrrr|rrrr@{}}
    \toprule
    & & \multicolumn{8}{c}{Number of offline training layouts} \\
    \cmidrule(lr){3-10}
    & & \multicolumn{4}{c|}{\textit{Train layouts used in pretraining}}
      & \multicolumn{4}{c}{\textit{Unseen layouts (20)}} \\
    \cmidrule(lr){3-6}\cmidrule(lr){7-10}
    Task & Method & 1 & 3 & 10 & 30 & 1 & 3 & 10 & 30 \\
    \midrule

    \textit{Easy}
      & TD-JEPA
      & 11.1\seedstd{19.2}
      & 0.0\seedstd{0.0}
      & 0.0\seedstd{0.0}
      & 1.1\seedstd{0.0}
      & 0.0\seedstd{0.0}
      & 0.0\seedstd{0.0}
      & 0.0\seedstd{0.0}
      & 1.1\seedstd{1.0} \\
      & GRU-TD-JEPA
      & \textbf{77.8\seedstd{19.2}}
      & 48.1\seedstd{17.0}
      & 41.1\seedstd{5.1}
      & 52.2\seedstd{6.7}
      & \textbf{26.1\seedstd{1.9}}
      & 36.7\seedstd{8.8}
      & 46.1\seedstd{2.5}
      & 52.8\seedstd{1.9} \\
      & MetaBFM
      & 33.3\seedstd{33.3}
      & \textbf{59.3\seedstd{6.4}}
      & 38.9\seedstd{15.8}
      & 53.0\seedstd{3.9}
      & 16.1\seedstd{1.9}
      & 42.2\seedstd{5.9}
      & 55.0\seedstd{8.7}
      & 53.3\seedstd{5.8} \\
      & AdaBFM
      & 22.2\seedstd{38.5}
      & 33.3\seedstd{19.2}
      & \textbf{52.2\seedstd{15.0}}
      & \textbf{55.2\seedstd{6.1}}
      & 13.9\seedstd{1.0}
      & \textbf{43.3\seedstd{1.7}}
      & \textbf{59.4\seedstd{9.2}}
      & \textbf{60.0\seedstd{5.8}} \\

    \textit{Medium}
      & TD-JEPA
      & 0.0\seedstd{0.0}
      & 0.0\seedstd{0.0}
      & 0.0\seedstd{0.0}
      & 0.0\seedstd{0.0}
      & 0.6\seedstd{1.0}
      & 1.7\seedstd{1.7}
      & 1.1\seedstd{1.0}
      & 0.6\seedstd{1.0} \\
      & GRU-TD-JEPA
      & \textbf{88.9\seedstd{19.2}}
      & \textbf{66.7\seedstd{11.1}}
      & 40.0\seedstd{11.5}
      & 47.0\seedstd{3.4}
      & \textbf{35.6\seedstd{1.0}}
      & 26.7\seedstd{7.3}
      & 39.4\seedstd{5.9}
      & 47.8\seedstd{7.7} \\
      & MetaBFM
      & 55.6\seedstd{38.5}
      & 44.4\seedstd{29.4}
      & 41.1\seedstd{12.6}
      & 53.0\seedstd{1.7}
      & 19.4\seedstd{6.7}
      & \textbf{36.1\seedstd{4.2}}
      & 50.6\seedstd{3.5}
      & \textbf{57.8\seedstd{4.2}} \\
      & AdaBFM
      & 22.2\seedstd{19.2}
      & 48.1\seedstd{6.4}
      & \textbf{51.1\seedstd{8.4}}
      & \textbf{53.3\seedstd{3.3}}
      & 16.1\seedstd{2.5}
      & 35.0\seedstd{5.0}
      & \textbf{53.3\seedstd{4.4}}
      & 57.2\seedstd{1.0} \\

    \textit{Hard}
      & TD-JEPA
      & 0.0\seedstd{0.0}
      & 0.0\seedstd{0.0}
      & 0.0\seedstd{0.0}
      & 0.0\seedstd{0.0}
      & 0.0\seedstd{0.0}
      & 0.0\seedstd{0.0}
      & 0.0\seedstd{0.0}
      & 0.0\seedstd{0.0} \\
      & GRU-TD-JEPA
      & \textbf{22.2\seedstd{38.5}}
      & \textbf{11.1\seedstd{11.1}}
      & 6.7\seedstd{6.7}
      & 6.7\seedstd{1.1}
      & \textbf{3.3\seedstd{0.0}}
      & 5.0\seedstd{3.3}
      & 7.2\seedstd{2.5}
      & 10.6\seedstd{2.5} \\
      & MetaBFM
      & 0.0\seedstd{0.0}
      & \textbf{11.1\seedstd{11.1}}
      & 5.6\seedstd{3.8}
      & \textbf{12.2\seedstd{4.0}}
      & 1.7\seedstd{2.9}
      & \textbf{7.8\seedstd{4.2}}
      & 15.0\seedstd{7.6}
      & 13.9\seedstd{2.5} \\
      & AdaBFM
      & 11.1\seedstd{19.2}
      & 7.4\seedstd{12.8}
      & \textbf{10.0\seedstd{5.8}}
      & 7.4\seedstd{1.3}
      & 1.7\seedstd{0.0}
      & 7.2\seedstd{1.0}
      & \textbf{16.1\seedstd{5.4}}
      & \textbf{15.0\seedstd{6.0}} \\

    \textit{Avg.}
      & TD-JEPA
      & 3.7\seedstd{6.4}
      & 0.0\seedstd{0.0}
      & 0.0\seedstd{0.0}
      & 0.4\seedstd{0.0}
      & 0.2\seedstd{0.3}
      & 0.6\seedstd{0.6}
      & 0.4\seedstd{0.3}
      & 0.6\seedstd{0.0} \\
      & GRU-TD-JEPA
      & \textbf{63.0\seedstd{23.1}}
      & \textbf{42.0\seedstd{11.9}}
      & 29.3\seedstd{2.8}
      & 35.3\seedstd{3.0}
      & \textbf{21.7\seedstd{1.0}}
      & 22.8\seedstd{6.4}
      & 30.9\seedstd{2.0}
      & 37.0\seedstd{2.1} \\
      & MetaBFM
      & 29.6\seedstd{23.1}
      & 38.3\seedstd{11.9}
      & 28.5\seedstd{7.8}
      & \textbf{39.4\seedstd{2.5}}
      & 12.4\seedstd{2.6}
      & \textbf{28.7\seedstd{3.1}}
      & 40.2\seedstd{2.0}
      & 41.7\seedstd{3.1} \\
      & AdaBFM
      & 18.5\seedstd{17.0}
      & 29.6\seedstd{11.1}
      & \textbf{37.8\seedstd{8.0}}
      & 38.6\seedstd{2.5}
      & 10.6\seedstd{0.6}
      & 28.5\seedstd{2.2}
      & \textbf{43.0\seedstd{5.3}}
      & \textbf{44.1\seedstd{2.6}} \\
    \bottomrule
  \end{tabular}
\caption{\small\textbf{Zero-shot transfer across pretraining diversity in \texttt{PM-rand}.} Success (\%) on training layouts versus 20 unseen layouts with three task difficulties each (60 test configurations). For each diversity level, the train split evaluates only the specific 1, 3, 10, or 30 layouts used during pretraining; thus, train-split results are not directly comparable across columns.}
  \label{tab:zero-shot-layout-scaling}
\end{table*}
\section{Additional Experimental Results}
\subsection{Additional Results on PointMaze Tasks}
\label{app:extra_pointmaze}

\paragraph{Task-feasiblity.}
We ablate the task-value slack parameter $\epsilon$ in~\eqref{eq:method_feasible_set} on the \textit{hard} class of tasks across unseen layouts after pretraining AdaBFM on 30 training layouts. As shown in Table~\ref{tab:appx-random30-epsilon}, $\epsilon=0.5$ yields the best performance, which we adopt across all experiments. Candidate zero is always set to the target task coordinate ($z_0^E = z^*$), providing a task-directed, exploitative fallback. However, under poor task coverage (e.g., in completely unseen goal regions), this behavior alone may fail to discover successful paths. This limitation stems from the offline dataset: because online rewards are unavailable during pretraining, the task coordinate may not accurately represent novel target regions (see Section~\ref{sec:discuss} for further discussion). Nevertheless, we present preliminary results in Section~\ref{sec:reward_based_adaptation} on leveraging online rewards for adaptation under unseen dynamics.

\begin{table}[h]
  \centering
  \small
  \setlength{\tabcolsep}{10pt}
  \begin{tabular}{rr}
    \toprule
    Task-value slack $\epsilon$ & Success AUC (\%) $\uparrow$ \\
    \midrule
    $0.25$    & $60.7 \pm 12.7$  \\
    $0.5$     & $\mathbf{66.0 \pm 9.2}$ \\
    $1$       & $51.3 \pm 7.9$ \\
    $\infty$  & $44.3 \pm 10.1$ \\
    \bottomrule
  \end{tabular}
\caption{\small\textbf{Task-compatibility slack on unseen \texttt{PM-rand} layouts.} AUC\% for the hard \texttt{PointMaze} task, measured across a 2,000-transition test-time adaptation budget.}
  \label{tab:appx-random30-epsilon}
\end{table}

\textbf{Zero-shot performance on PointMaze tasks.} Table~\ref{tab:zero-shot-layout-scaling} reports zero-shot success across varying pretraining diversity. In low-diversity regimes (e.g., single-layout pretraining), GRU-TD-JEPA outperforms other baselines, achieving an average success rate of 21.7\%, compared to 12.4\% for MetaBFM and 10.6\% for AdaBFM. In this setting, a recurrent model can efficiently capture the temporal regularities of the single observed layout without needing to disentangle competing dynamics hypotheses. Conversely, context-conditioned MetaBFM and the AdaBFM ensemble receive insufficient layout variance during pretraining to construct informative latent contexts or distinct successor hypotheses, rendering ensemble disagreement largely uninformative.

This trend reverses as pretraining diversity expands. Exposure to varied layouts provides sufficient variation for the context encoder to identify layout-dependent dynamics and for the AdaBFM ensemble to form complementary successor predictions. Consequently, AdaBFM yields stronger performance, particularly in harder tasks where successor-belief entropy reduction helps collect online data to disambiguate and update the successor and policy parameters.

\begin{table*}[t]
   \centering
   \tiny
   \providecommand{\seedstd}[1]{{\scriptsize$\pm$#1}}
   \setlength{\tabcolsep}{3pt}
   \renewcommand{\arraystretch}{0.97}
   \begin{tabular}{llrrrr}
     \toprule
     & & \multicolumn{4}{c}{Number of offline training layouts} \\
     \cmidrule(lr){3-6}
     Task & Method & 1 & 3 & 10 & 30 \\
     \midrule
     \textit{Easy} & TD-JEPA
        & 4.4\seedstd{1.0} {\scriptsize(+4.4)}
        & 3.3\seedstd{1.7} {\scriptsize(+3.3)}
        & 1.1\seedstd{1.0} {\scriptsize(+1.1)}
        & 0.0\seedstd{0.0} {\scriptsize(+0.0)} \\
        & GRU-TD-JEPA
        & 70.0\seedstd{15.0} {\scriptsize(+43.9)}
        & 78.3\seedstd{7.6} {\scriptsize(+41.7)}
        & 83.3\seedstd{2.9} {\scriptsize(+37.2)}
        & 75.0\seedstd{5.0} {\scriptsize(+22.2)} \\
        & MetaBFM
        & \textbf{88.3\seedstd{7.6} {\scriptsize(+72.2)}}
        & 78.3\seedstd{7.6} {\scriptsize(+36.1)}
        & 88.3\seedstd{7.6} {\scriptsize(+33.3)}
        & 86.7\seedstd{2.9} {\scriptsize(+33.4)} \\
        & AdaBFM
        & 75.0\seedstd{8.7} {\scriptsize(+61.1)}
        & \textbf{91.7\seedstd{2.9} {\scriptsize(+48.3)}}
        & \textbf{95.0\seedstd{5.0} {\scriptsize(+35.6)}}
        & \textbf{95.0\seedstd{5.0} {\scriptsize(+35.0)}} \\
     \addlinespace
     \textit{Medium} & TD-JEPA
        & 2.8\seedstd{1.9} {\scriptsize(+2.8)}
        & 4.4\seedstd{3.5} {\scriptsize(+4.4)}
        & 2.2\seedstd{1.9} {\scriptsize(+2.2)}
        & 1.7\seedstd{2.9} {\scriptsize(+1.7)} \\
        & GRU-TD-JEPA
        & 61.7\seedstd{5.8} {\scriptsize(+26.1)}
        & 58.3\seedstd{14.4} {\scriptsize(+31.7)}
        & 58.3\seedstd{7.6} {\scriptsize(+18.9)}
        & 66.7\seedstd{7.6} {\scriptsize(+18.9)} \\
        & MetaBFM
        & \textbf{65.0\seedstd{8.7} {\scriptsize(+45.6)}}
        & 80.0\seedstd{0.0} {\scriptsize(+43.9)}
        & 81.7\seedstd{7.6} {\scriptsize(+31.1)}
        & 78.3\seedstd{7.6} {\scriptsize(+20.5)} \\
        & AdaBFM
        & 58.3\seedstd{7.6} {\scriptsize(+42.2)}
        & \textbf{81.7\seedstd{2.9} {\scriptsize(+46.7)}}
        & \textbf{85.0\seedstd{5.0} {\scriptsize(+31.7)}}
        & \textbf{85.0\seedstd{5.0} {\scriptsize(+27.8)}} \\
     \addlinespace
     \textit{Hard} & TD-JEPA
        & 0.0\seedstd{0.0} {\scriptsize(+0.0)}
        & 0.0\seedstd{0.0} {\scriptsize(+0.0)}
        & 0.0\seedstd{0.0} {\scriptsize(+0.0)}
        & 0.0\seedstd{0.0} {\scriptsize(+0.0)} \\
        & GRU-TD-JEPA
        & 23.3\seedstd{2.9} {\scriptsize(+20.0)}
        & 26.7\seedstd{2.9} {\scriptsize(+21.7)}
        & 28.3\seedstd{2.9} {\scriptsize(+21.1)}
        & 41.7\seedstd{2.9} {\scriptsize(+31.1)} \\
        & MetaBFM
        & \textbf{30.0\seedstd{10.0} {\scriptsize(+28.3)}}
        & \textbf{50.0\seedstd{5.0} {\scriptsize(+42.2)}}
        & 48.3\seedstd{5.8} {\scriptsize(+33.3)}
        & 51.7\seedstd{10.4} {\scriptsize(+37.8)} \\
        & AdaBFM
        & 23.3\seedstd{5.8} {\scriptsize(+21.7)}
        & 45.0\seedstd{17.3} {\scriptsize(+37.8)}
        & \textbf{50.0\seedstd{5.0} {\scriptsize(+33.9)}}
        & \textbf{56.7\seedstd{2.9} {\scriptsize(+41.7)}} \\
     \midrule
     Avg. & TD-JEPA
        & 2.4\seedstd{0.8} {\scriptsize(+2.4)}
        & 2.6\seedstd{1.4} {\scriptsize(+2.6)}
        & 1.1\seedstd{0.6} {\scriptsize(+1.1)}
        & 0.6\seedstd{1.0} {\scriptsize(+0.6)} \\
        & GRU-TD-JEPA
          & 51.7\seedstd{4.4} {\scriptsize(+30.0)}
          & 54.4\seedstd{6.7} {\scriptsize(+31.7)}
          & 56.7\seedstd{1.7} {\scriptsize(+25.7)}
          & 61.1\seedstd{1.9} {\scriptsize(+24.1)} \\
          & MetaBFM
          & \textbf{61.1\seedstd{5.1} {\scriptsize(+48.7)}}
          & 69.4\seedstd{3.8} {\scriptsize(+40.7)}
          & 72.8\seedstd{3.5} {\scriptsize(+32.6)}
          & 72.2\seedstd{4.2} {\scriptsize(+30.5)} \\
          & AdaBFM
          & 52.2\seedstd{6.7} {\scriptsize(+41.7)}
          & \textbf{72.8\seedstd{7.7} {\scriptsize(+44.3)}}
          & \textbf{76.7\seedstd{5.0} {\scriptsize(+33.7)}}
          & \textbf{78.9\seedstd{1.7} {\scriptsize(+34.8)}} \\
     \bottomrule
   \end{tabular}
\caption{\textbf{TTA across pretraining diversity in \texttt{PM-rand}.} Test success after TTA (\%); parentheses report the absolute gain compared to zero-shot success in Table~\ref{tab:zero-shot-layout-scaling}.}
\label{tab:o2o-layout-scaling}
 \end{table*}

\textbf{Post-\gls{tta} performance.} Table~\ref{tab:o2o-layout-scaling} shows that when pretrained on only a single layout, MetaBFM achieves the strongest performance following \gls{tta}. Although simpler recurrent models offer a stronger zero-shot prior, MetaBFM's compact latent representation allows rapid downstream adaptation to local constraints such as wall collisions under short online budgets. AdaBFM also improves substantially, though limited pretraining diversity prevents its ensemble from forming sufficiently distinct successor predictions. With three or more pretraining layouts, these ensemble predictions become far more informative, allowing AdaBFM to achieve the highest average post-\gls{tta} performance.

\textbf{Ensemble Size.} We evaluate the impact of ensemble size across tasks in \texttt{PM-rand30}. Generally, larger ensemble sizes improve performance, although an ensemble of $K=10$ already achieves reasonable performance across both easy and hard task suites. As discussed in Section~\ref{sec:discuss}, a key limitation of such posterior estimation methods is that they remain approximate. Complete hyperparameter choices are detailed in Table~\ref{tab:appx-tdjepa-hparams}.

\begin{table*}[h]
  \centering
  \tiny
  \setlength{\tabcolsep}{4pt}
  \renewcommand{\arraystretch}{0.80}
  \begin{tabular}{lrrrr}
    \toprule
    Method & Easy & Medium & Hard & Avg. \\
    \midrule
    AdaBFM & $95.0\pm5.0$ & $85.0\pm5.0$ & $56.7\pm2.9$ & $78.9\pm1.7$ \\
    AdaBFM (\tiny{$-$LCL}) & $16.67\pm10.41$ & $6.67\pm5.77$ & $0.00\pm0.00$ & $7.78\pm5.36$ \\
    \bottomrule
  \end{tabular}
\caption{\small\textbf{Effect of LCL on \texttt{PM-rand30}.} Evaluation of AdaBFM with and without latent context conditioning across PointMaze tasks.}  \label{tab:random30-lcl-descriptive-comparison}
\end{table*}

\textbf{Effect of Latent Context Learning.}
\textcolor{black}{As shown in Table~\ref{tab:random30-lcl-descriptive-comparison}, removing \gls{lcl} ($\mathrm{AdaBFM}_{-\mathrm{LCL}}$) reduces average success from $78.9\%$ to $7.8\%$. The variant without LCL fails completely on hard tasks. This is consistent with representation interference under diverse maze dynamics~\citep{bobrin2025zero}. Although this variant retains recursive successor-belief inference, it lacks explicit context encoding. The results suggest that belief inference alone is insufficient to resolve layout-dependent dynamics in this setting.}

 \begin{figure}[t]
  \centering
  \includegraphics[width=0.8\linewidth]{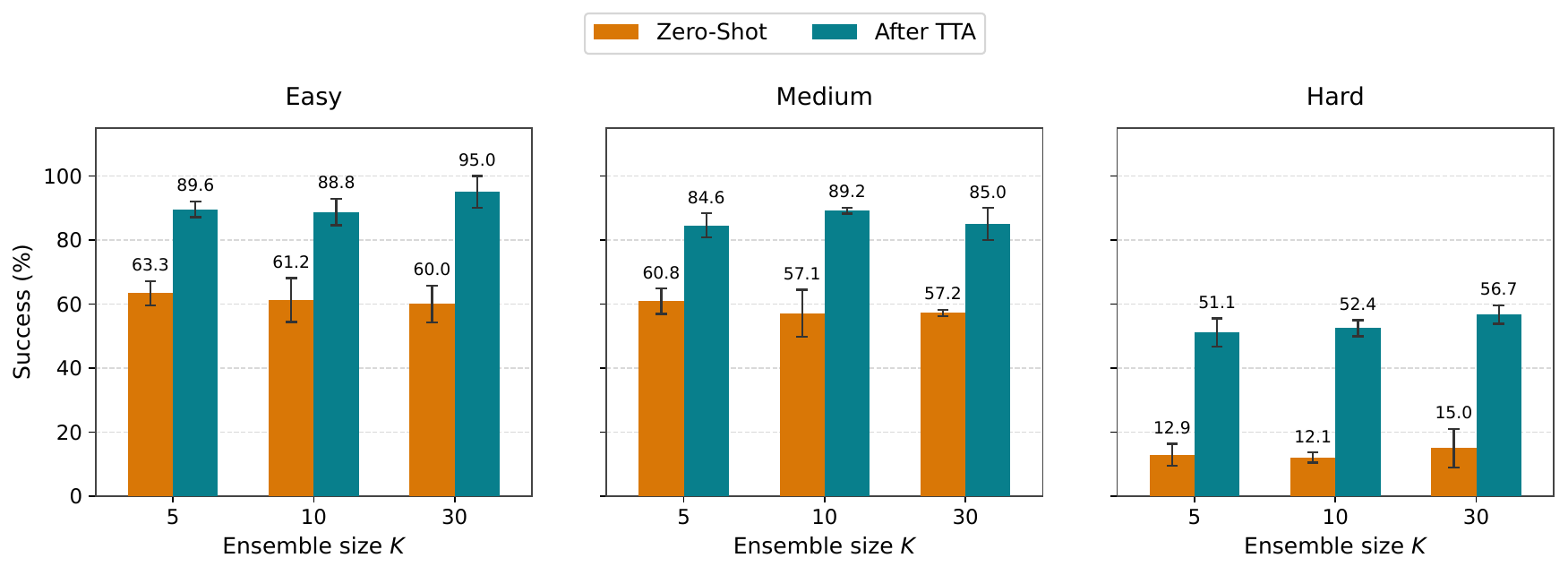}
\caption{\small\textbf{Ensemble size ablation in \texttt{PM-rand30}.} Effect of ensemble size $K$ on zero-shot and post-\gls{tta} performance.}
  \label{fig:random30-ensemble-size}
\end{figure}

 \begin{figure}[t]
  \centering
  \includegraphics[width=0.8\linewidth]{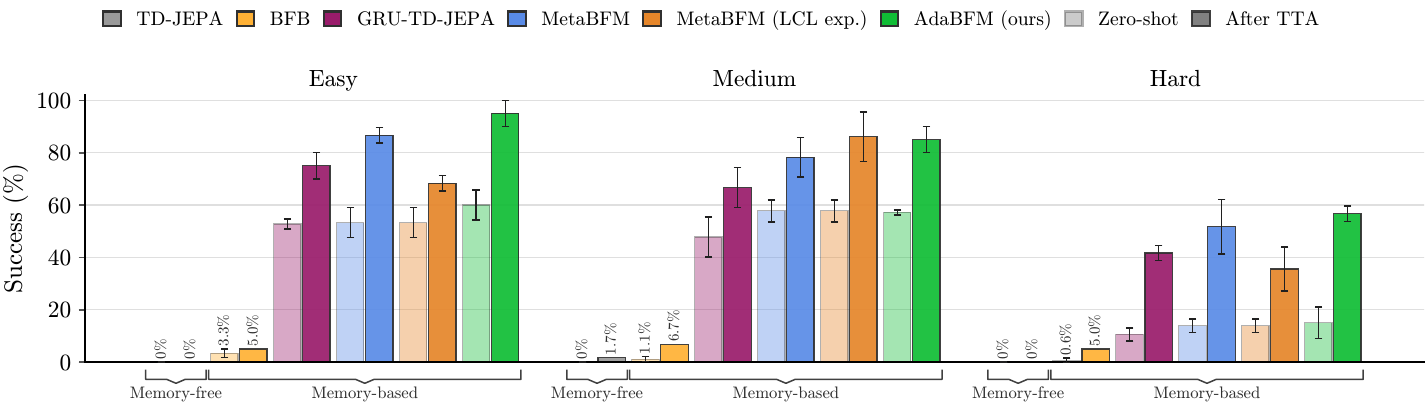}
\caption{\textbf{Zero-shot transfer and TTA on unseen maze layouts.} Mean success before and after TTA, darker bars denote post-adaptation performance.}
  \label{fig:pointmaze-ct-stuff}
\end{figure}

\subsubsection{How does pretraining diversity affect transfer?}
\label{sec:exp_diversity}

While Antmaze, locomotion, and {Adroit} use single-environment data, scaling layout diversity in \texttt{PM-rand} functions as offline meta-training (Tables~\ref{tab:zero-shot-layout-scaling} \&~\ref{tab:o2o-layout-scaling}).

Pretraining on diverse dynamics often induces severe representation interference in \glspl{bfm}~\citep{bobrin2025zero, grigsby2026metareinforcement}. In maze environments, memoryless variants such as TD-JEPA suffer performance collapse under diverse datasets (Table~\ref{tab:random30-lcl-descriptive-comparison}). Furthermore, layout scaling in \texttt{PM-rand} reveals two distinct adaptation regimes. Under a single pretraining layout, the ensemble observes insufficient dynamics variation to learn distinguishable successor hypotheses. Consequently, under a single layout, GRU-TD-JEPA achieves the strongest zero-shot transfer (Table~\ref{tab:zero-shot-layout-scaling}), while MetaBFM adapts best online. With three or more pretraining layouts, AdaBFM leads across both settings; scaling from 1 to 30 layouts yields relative performance gains of 34\% in zero-shot transfer and 27\% in \gls{tta}.

\subsection{Additional Results on Locomotion Tasks}
  \label{app:loco_extra}

\begin{table*}[t]
  \centering
  \scriptsize
  \providecommand{\seedstd}[1]{{\scriptsize$\pm$#1}}
  \setlength{\tabcolsep}{3.1pt}
  \begin{tabular}{lrrrrrr}
    \toprule
    Rule & Morph. easy & Morph. med. & Morph. hard & Fric. $0.5\times$ & Fric. $2\times$ & Fric. $5\times$ \\
    \midrule
    \multicolumn{7}{l}{\textit{HalfCheetah (thigh morphology)}} \\
    \addlinespace[1pt]
        Zero-shot & 1228.3\seedstd{134.0} & 1101.3\seedstd{54.3} & 807.3\seedstd{98.4} & 5626.3\seedstd{356.5} & 5815.6\seedstd{302.4} & 874.9\seedstd{321.1} \\
    \midrule
    Task only & 2726.3\seedstd{319.1} & \textbf{2347.2\seedstd{52.5}} & 1340.3\seedstd{199.0} & 6172.9\seedstd{343.1} & 6759.6\seedstd{213.4} & 4360.9\seedstd{1931.8} \\
    Random feasible & 2657.9\seedstd{349.2} & 1879.5\seedstd{142.4} & \textbf{1340.6\seedstd{100.2}} & 6257.1\seedstd{170.5} & \textbf{7026.5\seedstd{153.5}} & 4478.5\seedstd{2316.3} \\
    SF disagreement & 2561.6\seedstd{429.6} & 1785.7\seedstd{386.0} & 1111.0\seedstd{226.8} & 6132.8\seedstd{441.2} & 6821.7\seedstd{271.3} & 4551.2\seedstd{1920.0} \\
    LCL error & 2586.3\seedstd{162.4} & 1915.5\seedstd{302.9} & 1197.3\seedstd{213.0} & 6267.6\seedstd{357.6} & 6992.1\seedstd{404.1} & 3700.7\seedstd{1405.7} \\
    Belief ER & \textbf{2836.9\seedstd{636.4}} & 2099.7\seedstd{71.3} & 1327.4\seedstd{311.5} & \textbf{6530.9\seedstd{178.6}} & 6955.7\seedstd{328.1} & \textbf{4739.5\seedstd{1620.7}} \\
    \addlinespace[2pt]
    \multicolumn{7}{l}{\textit{Ant (all-leg morphology)}} \\
    \addlinespace[1pt]
        Zero-shot & 3424.5\seedstd{101.7} & 940.0\seedstd{77.8} & -533.5\seedstd{130.1} & 3944.5\seedstd{320.6} & 1401.8\seedstd{253.9} & 73.0\seedstd{7.0} \\
    \midrule
    Task only & 4357.0\seedstd{353.2} & \textbf{1523.9\seedstd{386.4}} & -65.9\seedstd{716.8} & 4992.0\seedstd{426.0} & 286.7\seedstd{450.9} & \textbf{563.5\seedstd{155.9}} \\
    Random feasible & 3964.5\seedstd{341.2} & 1152.9\seedstd{785.1} & 76.6\seedstd{412.8} & 4658.2\seedstd{384.1} & 127.9\seedstd{2063.2} & 493.2\seedstd{121.4} \\
    SF disagreement & 2949.6\seedstd{2101.8} & 708.7\seedstd{213.1} & 15.0\seedstd{287.4} & 4916.0\seedstd{332.5} & 398.6\seedstd{544.5} & 239.6\seedstd{205.7} \\
    LCL error & 4036.1\seedstd{724.1} & 1445.7\seedstd{794.5} & -786.2\seedstd{674.1} & 4429.2\seedstd{624.0} & 100.1\seedstd{529.2} & 367.9\seedstd{242.6} \\
    Belief ER &  \textbf{4463.3\seedstd{84.6}} & 1073.6\seedstd{973.0} & \textbf{190.7\seedstd{441.6}} & \textbf{5476.8\seedstd{62.9}} & {\textbf{540.2\seedstd{358.7}}} & 453.2\seedstd{69.2} \\
    \bottomrule
  \end{tabular}
\caption{\textbf{AdaBFM explore-exploit ablation on locomotion.} Zero-shot and post-TTA returns under morphology and friction shifts. Bold indicates the highest post-TTA mean per shift.}
  \label{tab:hc-apebfm-collection-rules}
  \vspace{-10pt}
\end{table*}

\begin{table*}[t]
  \centering
  \scriptsize
  \providecommand{\seedstd}[1]{}
  \renewcommand{\seedstd}[1]{{\tiny$\pm$#1}}
  \providecommand{\locrev}[1]{\textcolor{black}{#1}}
  \renewcommand{\arraystretch}{0.91}
  \setlength{\tabcolsep}{3.2pt}

  \resizebox{\linewidth}{!}{%
\begin{tabular}{@{}lrrrrrr@{}}
    \toprule
    & TD-JEPA & BFB & GRU-TD-JEPA & MetaBFM & AdaBFM & \locrev{AdaBFM$_{-\mathrm{LCL}}$} \\
    \midrule
    Nominal ZS
      & 5802.4\seedstd{21.3}
      & 3860.1\seedstd{346.9}
      & 5651.6\seedstd{182.8}
      & 5788.9\seedstd{14.1}
      & 5781.9\seedstd{328.0} & \locrev{\textbf{6063.4\seedstd{72.6}}} \\
    \bottomrule
  \end{tabular}%
  }

  \begin{minipage}[t]{0.48\textwidth}
    \centering
    \textbf{(a) Thigh morphology}\par\smallskip
    \setlength{\tabcolsep}{1.7pt}
    \begin{tabular}{@{}llrrr@{}}
      \toprule
      Shift & Method & ZS & TTA & $\Delta$ \\
      \midrule
      Easy & TD-JEPA & 985.5\seedstd{73.8} & 1918.5\seedstd{330.9} & +933.1\seedstd{264.8} \\
           & BFB & 893.3\seedstd{151.0} & 400.8\seedstd{991.6} & -492.6\seedstd{1127.6} \\
           & GRU-TD-JEPA & 985.2\seedstd{92.1} & 1406.1\seedstd{514.4} & +420.9\seedstd{436.8} \\
           & MetaBFM & 1187.8\seedstd{132.0} & \textbf{2739.3\seedstd{100.5}} & \textbf{+1551.6\seedstd{232.5}} \\
           & AdaBFM & 1228.3\seedstd{134.0} & 2539.9\seedstd{149.7} & +1311.6\seedstd{155.5} \\
           & \locrev{AdaBFM$_{-\mathrm{LCL}}$} & \locrev{\textbf{1305.5\seedstd{140.1}}} & \locrev{1475.3\seedstd{240.1}} & \locrev{+169.8\seedstd{328.6}} \\
      \midrule
      Medium & TD-JEPA & 959.8\seedstd{138.9} & 1551.5\seedstd{169.9} & +591.7\seedstd{87.6} \\
             & BFB & 806.6\seedstd{158.7} & 836.8\seedstd{420.6} & +30.2\seedstd{505.4} \\
             & GRU-TD-JEPA & 900.9\seedstd{76.4} & 1164.1\seedstd{483.3} & +263.2\seedstd{406.9} \\
             & MetaBFM & 1088.7\seedstd{46.4} & \textbf{2174.3\seedstd{306.0}} & \textbf{+1085.6\seedstd{351.6}} \\
             & AdaBFM & \textbf{1101.3\seedstd{54.3}} & 2076.7\seedstd{468.1} & +975.3\seedstd{429.3} \\
           & \locrev{AdaBFM$_{-\mathrm{LCL}}$} & \locrev{1090.3\seedstd{97.8}} & \locrev{519.9\seedstd{107.4}} & \locrev{-570.4\seedstd{134.5}} \\
      \midrule
      Hard & TD-JEPA & 595.9\seedstd{75.7} & 979.4\seedstd{398.5} & +383.5\seedstd{428.2} \\
           & BFB & 598.7\seedstd{95.5} & 273.2\seedstd{431.8} & -325.5\seedstd{515.0} \\
           & GRU-TD-JEPA & 645.0\seedstd{27.5} & 736.1\seedstd{583.1} & +91.0\seedstd{608.8} \\
           & MetaBFM & 773.3\seedstd{42.9} & 1212.3\seedstd{181.4} & +439.1\seedstd{222.8} \\
           & AdaBFM & \textbf{807.3\seedstd{98.4}} & \textbf{1427.4\seedstd{362.4}} & \textbf{+620.0\seedstd{326.3}} \\
           & \locrev{AdaBFM$_{-\mathrm{LCL}}$} & \locrev{625.0\seedstd{37.1}} & \locrev{794.6\seedstd{394.6}} & \locrev{+169.6\seedstd{430.4}} \\
      \bottomrule
    \end{tabular}
  \end{minipage}\hfill
  \begin{minipage}[t]{0.48\textwidth}
    \centering
    \textbf{(b) Friction}\par\smallskip
    \setlength{\tabcolsep}{1.7pt}
    \begin{tabular}{@{}llrrr@{}}
      \toprule
      Shift & Method & ZS & TTA & $\Delta$ \\
      \midrule
      $0.5\times$ & TD-JEPA & 5715.2\seedstd{25.9} & 6013.2\seedstd{115.0} & +298.0\seedstd{135.4} \\
                   & BFB & 4123.2\seedstd{223.6} & 1539.1\seedstd{2214.6} & -2584.1\seedstd{2022.1} \\
                   & GRU-TD-JEPA & 5528.2\seedstd{185.1} & 6034.6\seedstd{201.4} & +506.4\seedstd{378.6} \\
                   & MetaBFM & 5636.7\seedstd{37.9} & 6084.7\seedstd{84.9} & +448.0\seedstd{121.3} \\
                   & AdaBFM & 5626.3\seedstd{356.5} & 6250.6\seedstd{425.8} & \textbf{+624.4\seedstd{303.9}} \\
           & \locrev{AdaBFM$_{-\mathrm{LCL}}$} & \locrev{\textbf{5903.0\seedstd{150.7}}} & \locrev{\textbf{6451.8\seedstd{234.2}}} & \locrev{+548.8\seedstd{165.0}} \\
      \midrule
      $2\times$ & TD-JEPA & 5782.2\seedstd{84.4} & 6691.5\seedstd{309.4} & +909.2\seedstd{344.0} \\
                 & BFB & 4195.6\seedstd{211.2} & 2661.1\seedstd{1662.2} & -1534.5\seedstd{1511.5} \\
                 & GRU-TD-JEPA & 5675.4\seedstd{191.3} & 6369.1\seedstd{168.9} & +693.7\seedstd{333.0} \\
                 & MetaBFM & 5773.9\seedstd{24.1} & 6558.1\seedstd{155.1} & +784.2\seedstd{136.2} \\
                 & AdaBFM & 5815.6\seedstd{302.4} & 6872.9\seedstd{161.9} & \textbf{+1057.3\seedstd{395.4}} \\
           & \locrev{AdaBFM$_{-\mathrm{LCL}}$} & \locrev{\textbf{6112.1\seedstd{218.8}}} & \locrev{\textbf{6891.7\seedstd{335.6}}} & \locrev{+779.6\seedstd{175.3}} \\
      \midrule
      $5\times$ & TD-JEPA & 1209.6\seedstd{353.4} & 4448.7\seedstd{1386.8} & +3239.1\seedstd{1674.6} \\
                 & BFB & \textbf{1729.8\seedstd{920.6}} & 1314.1\seedstd{1231.6} & -415.7\seedstd{684.5} \\
                 & GRU-TD-JEPA & 1669.3\seedstd{517.1} & 3654.3\seedstd{1019.4} & +1985.0\seedstd{504.5} \\
                 & MetaBFM & 1592.7\seedstd{344.4} & 4362.9\seedstd{1615.7} & +2770.2\seedstd{1901.9} \\
                 & AdaBFM & 874.9\seedstd{321.1} & 4725.5\seedstd{1620.7} & \textbf{+3850.6\seedstd{1921.8}} \\
           & \locrev{AdaBFM$_{-\mathrm{LCL}}$} & \locrev{1467.8\seedstd{690.4}} & \locrev{\textbf{5268.2\seedstd{761.7}}} & \locrev{+3800.3\seedstd{1232.4}} \\
      \bottomrule
    \end{tabular}
  \end{minipage}
    \caption{\textbf{HalfCheetah test-time adaptation under dynamics shifts.}
  Zero-shot (ZS) and post-TTA returns; $\Delta$ is the paired gain.}
  \label{tab:halfcheetah-tta}
\end{table*}

\begin{table*}[th]
  \centering
  \scriptsize
  \providecommand{\seedstd}[1]{}
  \renewcommand{\seedstd}[1]{{\tiny$\pm$#1}}
  \providecommand{\locrev}[1]{\textcolor{black}{#1}}
  \renewcommand{\arraystretch}{0.91}
  \setlength{\tabcolsep}{3.2pt}

  \resizebox{\linewidth}{!}{%
\begin{tabular}{@{}lrrrrrr@{}}
    \toprule
    & TD-JEPA & BFB & GRU-TD-JEPA & MetaBFM & AdaBFM & \locrev{AdaBFM$_{-\mathrm{LCL}}$} \\
    \midrule
    Nominal ZS
      & \textbf{4396.3\seedstd{38.0}}
      & 1817.4\seedstd{823.7}
      & 3405.7\seedstd{932.5}
      & 3716.8\seedstd{165.2}
      & 3607.5\seedstd{415.1} & \locrev{4303.5\seedstd{331.9}} \\
    \bottomrule
  \end{tabular}%
  }

  \begin{minipage}[t]{0.48\textwidth}
    \centering
    \textbf{(a) All-leg morphology}\par\smallskip
    \setlength{\tabcolsep}{1.7pt}
    \begin{tabular}{@{}llrrr@{}}
      \toprule
      Shift & Method & ZS & TTA & $\Delta$ \\
      \midrule
      Easy & TD-JEPA & 3697.7\seedstd{129.3} & 4517.6\seedstd{197.2} & +819.9\seedstd{68.0} \\
           & BFB & 2752.3\seedstd{340.4} & 129.0\seedstd{1731.2} & -2623.3\seedstd{1553.9} \\
           & GRU-TD-JEPA & 3939.7\seedstd{206.3} & 4217.4\seedstd{264.4} & +277.7\seedstd{64.9} \\
           & MetaBFM & 3462.3\seedstd{66.6} & 4397.9\seedstd{246.6} & +935.6\seedstd{238.4} \\
           & AdaBFM & 3424.5\seedstd{101.7} & 4578.5\seedstd{23.3} & \textbf{+1153.9\seedstd{107.5}} \\
           & \locrev{AdaBFM$_{-\mathrm{LCL}}$} & \locrev{\textbf{4043.1\seedstd{245.3}}} & \locrev{\textbf{4731.8\seedstd{68.3}}} & \locrev{+688.7\seedstd{177.6}} \\
      \midrule
      Medium & TD-JEPA & 845.4\seedstd{66.5} & 1203.5\seedstd{230.0} & +358.0\seedstd{248.9} \\
             & BFB & 737.4\seedstd{225.4} & -186.9\seedstd{758.9} & -924.3\seedstd{763.1} \\
             & GRU-TD-JEPA & \textbf{951.8\seedstd{88.8}} & 925.7\seedstd{480.0} & -26.0\seedstd{554.9} \\
             & MetaBFM & 832.6\seedstd{127.3} & \textbf{1360.1\seedstd{712.2}} & \textbf{+527.6\seedstd{698.8}} \\
             & AdaBFM & 940.0\seedstd{77.8} & 983.0\seedstd{470.4} & +42.9\seedstd{403.6} \\
           & \locrev{AdaBFM$_{-\mathrm{LCL}}$} & \locrev{784.8\seedstd{23.8}} & \locrev{747.8\seedstd{190.5}} & \locrev{-37.0\seedstd{209.7}} \\
      \midrule
      Hard & TD-JEPA & -464.7\seedstd{172.3} & -555.9\seedstd{690.9} & -91.2\seedstd{533.4} \\
           & BFB & \textbf{164.1\seedstd{62.3}} & -934.6\seedstd{959.7} & -1098.7\seedstd{1000.0} \\
           & GRU-TD-JEPA & -344.6\seedstd{248.8} & -201.6\seedstd{466.8} & +143.0\seedstd{553.6} \\
           & MetaBFM & -362.5\seedstd{282.7} & 121.8\seedstd{454.9} & +484.3\seedstd{519.7} \\
           & AdaBFM & -533.5\seedstd{130.1} & \textbf{190.7\seedstd{441.6}} & \textbf{+724.2\seedstd{503.4}} \\
           & \locrev{AdaBFM$_{-\mathrm{LCL}}$} & \locrev{-337.1\seedstd{231.7}} & \locrev{-243.7\seedstd{570.1}} & \locrev{+93.4\seedstd{501.6}} \\
      \bottomrule
    \end{tabular}
  \end{minipage}\hfill
  \begin{minipage}[t]{0.48\textwidth}
    \centering
    \textbf{(b) Friction}\par\smallskip
    \setlength{\tabcolsep}{1.7pt}
    \begin{tabular}{@{}llrrr@{}}
      \toprule
      Shift & Method & ZS & TTA & $\Delta$ \\
      \midrule
      $0.5\times$ & TD-JEPA & 4748.0\seedstd{22.8} & 5166.2\seedstd{17.2} & +418.3\seedstd{22.4} \\
                   & BFB & 2630.4\seedstd{368.8} & -121.0\seedstd{824.5} & -2751.4\seedstd{1184.7} \\
                   & GRU-TD-JEPA & 4769.9\seedstd{138.2} & 5115.0\seedstd{416.8} & +345.1\seedstd{295.2} \\
                   & MetaBFM & 3895.9\seedstd{264.2} & 5107.5\seedstd{566.1} & +1211.5\seedstd{312.6} \\
                   & AdaBFM & 3944.5\seedstd{320.6} & \textbf{5476.8\seedstd{62.9}} & \textbf{+1532.2\seedstd{345.5}} \\
           & \locrev{AdaBFM$_{-\mathrm{LCL}}$} & \locrev{\textbf{4856.1\seedstd{49.7}}} & \locrev{5325.4\seedstd{375.8}} & \locrev{+469.3\seedstd{386.2}} \\
      \midrule
      $2\times$ & TD-JEPA & 936.9\seedstd{407.9} & 766.9\seedstd{894.3} & -170.0\seedstd{751.0} \\
                 & BFB & 265.1\seedstd{483.4} & -281.8\seedstd{302.8} & -546.9\seedstd{372.8} \\
                 & GRU-TD-JEPA & 753.2\seedstd{40.8} & 280.1\seedstd{230.1} & -473.1\seedstd{209.2} \\
                 & MetaBFM & 1095.9\seedstd{237.8} & \textbf{982.8\seedstd{2030.7}} & \textbf{-113.0\seedstd{1816.2}} \\
                 & AdaBFM & \textbf{1401.8\seedstd{253.9}} & 65.0\seedstd{220.6} & -1336.8\seedstd{81.3} \\
           & \locrev{AdaBFM$_{-\mathrm{LCL}}$} & \locrev{830.9\seedstd{290.0}} & \locrev{274.5\seedstd{464.7}} & \locrev{-556.4\seedstd{395.5}} \\
      \midrule
      $5\times$ & TD-JEPA & 30.2\seedstd{13.0} & 407.9\seedstd{234.2} & \textbf{+377.7\seedstd{223.9}} \\
                 & BFB & -119.0\seedstd{27.4} & -162.0\seedstd{127.9} & -43.0\seedstd{100.8} \\
                 & GRU-TD-JEPA & 59.9\seedstd{2.7} & 422.5\seedstd{390.1} & +362.6\seedstd{392.3} \\
                 & MetaBFM & 57.6\seedstd{16.3} & 162.4\seedstd{338.1} & +104.8\seedstd{329.5} \\
                 & AdaBFM & \textbf{73.0\seedstd{7.0}} & \textbf{436.2\seedstd{208.2}} & +363.1\seedstd{201.4} \\
           & \locrev{AdaBFM$_{-\mathrm{LCL}}$} & \locrev{55.5\seedstd{21.3}} & \locrev{419.6\seedstd{234.5}} & \locrev{+364.1\seedstd{225.5}} \\
      \bottomrule
    \end{tabular}
  \end{minipage}
    \caption{\textbf{Ant test-time adaptation under dynamics shifts.}
  Zero-shot (ZS) and post-TTA returns; $\Delta$ is the paired gain.}
  \label{tab:ant-tta}
\end{table*}

  Overall, Tables~\ref{tab:ant-tta} and~\ref{tab:halfcheetah-tta} show that
  continual training of the BFM representation generally improves adaptation to
  unseen dynamics. The corresponding learning curves in
  Figure~\ref{fig:halfcheetah-online-adaptation} exhibit a broadly upward trend as
  additional target interactions are collected, although the benefit vary across
  models and dynamics.

\textbf{Exploration and online continual training.}
Compared with PointMaze, locomotion is more locally recoverable. The effect of an exploratory action is typically short-lived and can be corrected by subsequent actions. In PointMaze, by contrast, an early decision may send the agent into the wrong corridor, having a long-term effect on goal reachability. Consequently, \textit{random-feasible} exploration is already a strong locomotion baseline (Table~\ref{tab:hc-apebfm-collection-rules}), as it collects diverse dynamics-relevant transitions while largely preserving forward motion behavior.

\textbf{\gls{tta} results.}
AdaBFM's strong zero-shot performance on unseen dynamics highlights the benefit of its belief-conditioned policy parameterization (Tables~\ref{tab:ant-tta} and~\ref{tab:halfcheetah-tta}). The adaptive policy can select behavior appropriate to an unseen shift before any gradient updates are performed. During \gls{tta}, informative target transitions sharpen this belief and refine the underlying representation, yielding particularly strong results for Ant morphology changes and HalfCheetah friction changes. The memoryless TD-JEPA baseline also improves substantially and remains competitive, showing that continual representation learning alone can be effective, while AdaBFM gains further robustness by explicitly representing and resolving dynamics uncertainty.

\begin{table*}[t]
  \centering
  \scriptsize
  \providecommand{\seedstd}[1]{}
  \renewcommand{\seedstd}[1]{{\tiny$\pm$#1}}
  \setlength{\tabcolsep}{3.2pt}
  \renewcommand{\arraystretch}{0.91}
  \begin{tabular}{@{}llrrrr@{}}
    \toprule
    & & \multicolumn{2}{c}{Nominal: tasks solved (\%)} & \multicolumn{2}{c}{Unseen: tasks solved (\%)} \\
    \cmidrule(lr){3-4}\cmidrule(lr){5-6}
    Maze family & Method & Zero-shot & After TTA & Zero-shot & After TTA \\
    \midrule
    Medium & TD-JEPA & \textbf{85.00\seedstd{10.00}} & \textbf{80.00\seedstd{23.00}} & {35.83\seedstd{5.70}} & 39.17\seedstd{5.00} \\
     & GRU-TD-JEPA & 45.00\seedstd{30.00} & 75.00\seedstd{19.20} & 25.83\seedstd{6.87} & 42.50\seedstd{8.33} \\
     & BFB & 15.00\seedstd{19.20} & 35.00\seedstd{34.20} & 30.00\seedstd{4.70} & 26.67\seedstd{13.07} \\
     & MetaBFM & 60.00\seedstd{16.40} & 70.00\seedstd{20.00} & 32.50\seedstd{5.70} & 42.50\seedstd{7.40} \\
     & AdaBFM & 75.00\seedstd{19.20} & 75.00\seedstd{30.00} & \textbf{35.83\seedstd{4.20}} & \textbf{46.67\seedstd{3.83}} \\
    \midrule
    Large & TD-JEPA & \textbf{25.00\seedstd{19.20}} & 10.00\seedstd{11.60} & 20.83\seedstd{1.67} & 18.33\seedstd{6.37} \\
     & GRU-TD-JEPA & 20.00\seedstd{16.40} & 20.00\seedstd{16.40} & \textbf{25.83\seedstd{3.20}} & 25.83\seedstd{3.20} \\
     & BFB & 15.00\seedstd{19.20} & 15.00\seedstd{19.20} & 11.67\seedstd{5.77} & 13.33\seedstd{4.70} \\
     & MetaBFM & 15.00\seedstd{10.00} & 20.00\seedstd{16.40} & 21.67\seedstd{4.30} & 28.33\seedstd{4.30} \\
     & AdaBFM & 10.00\seedstd{11.60} & \textbf{35.00\seedstd{10.00}} & 20.83\seedstd{7.40} & \textbf{40.83\seedstd{1.67}} \\
    \bottomrule
  \end{tabular}
\caption{\small\textbf{AntMaze adaptation performance (\% tasks solved).} Comparison of zero-shot and post-\gls{tta} success rates across varying maze scales.}
    \label{tab:antmaze_full}
\end{table*}

\subsection{Additional results on AntMaze}

Table~\ref{tab:antmaze_full} presents the complete evaluation where baselines were pretrained on a single nominal dataset from D4RL~\citep{fu2020d4rl} and evaluated across six different mazes of corresponding sizes, covering five distinct tasks per maze. Each task result is reported as an average over 10 evaluation seeds, with the standard deviation taken across training seeds. While the trajectories are of medium quality, they lack diversity and coverage, resulting in trends similar to those observed in single-layout PointMaze pretraining. While GRU-TD-JEPA achieves the strongest zero-shot performance on
large mazes, AdaBFM achieves the highest post-\gls{tta} success
on both maze sizes.

\begin{figure*}[t]
  \centering
  \captionsetup{
    labelfont={color=red},
    textfont={color=red}
  }
  \captionsetup[subfigure]{
    labelformat=parens,
    labelfont={color=red},
    textfont={color=red}
  }

  \begin{subfigure}[b]{0.49\textwidth}
    \centering
    \includegraphics[width=\linewidth]{
      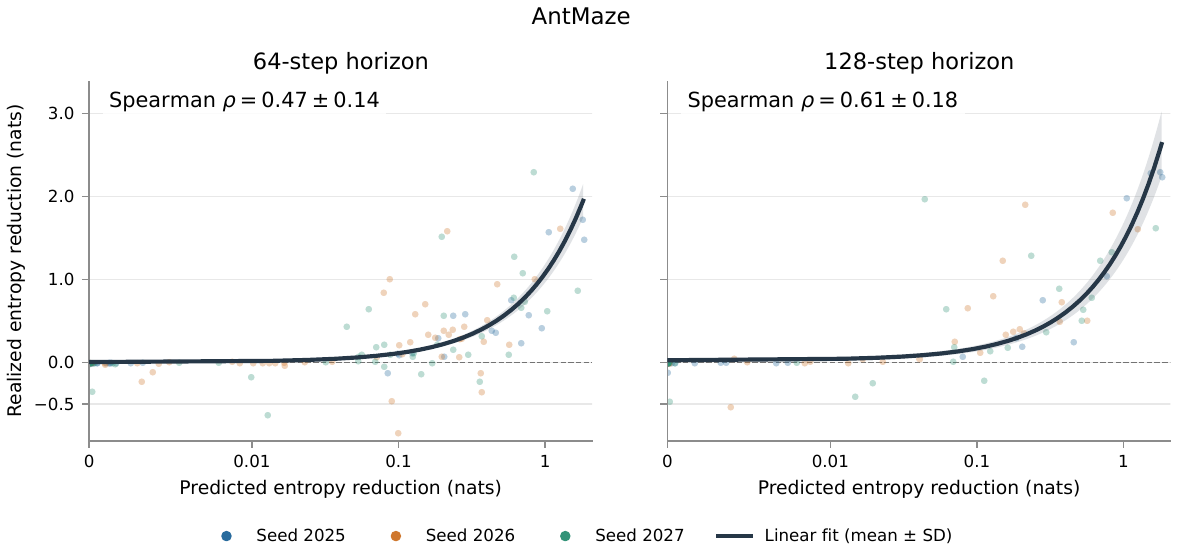}
    \caption{Predicted versus observed reductions.}
    \label{fig:entropy-reduction-correlation}
  \end{subfigure}
  \hfill
  \begin{subfigure}[b]{0.49\textwidth}
    \centering
    \includegraphics[width=\linewidth]{
      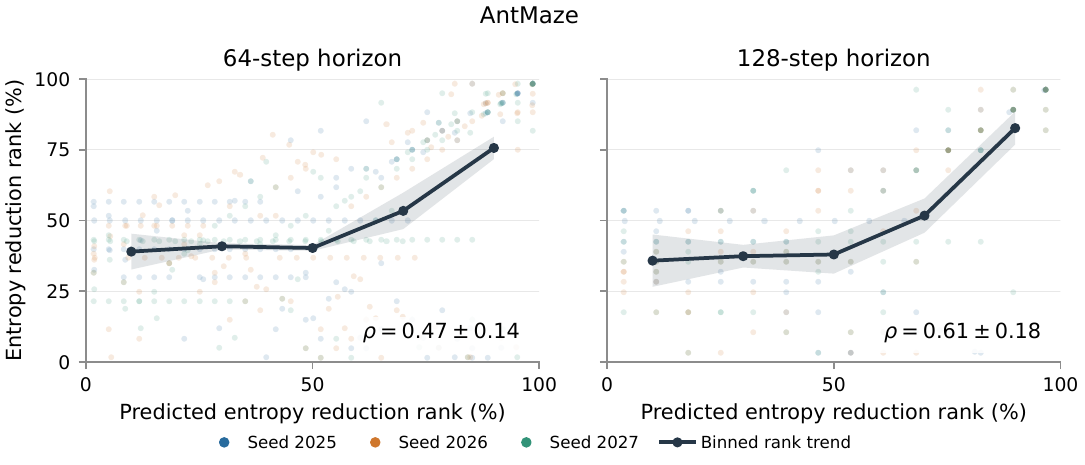}
    \caption{Rank correlation.}
    \label{fig:entropy-reduction-ranks}
  \end{subfigure}

  \caption{\textbf{Predicted and observed entropy reduction in AntMaze.}}
  \label{fig:entropy-reduction}
\end{figure*}

\textcolor{black}{\textbf{Predicted and observed entropy reduction.}
We examine whether predicted entropy reductions are followed by observed
decreases in belief entropy during reward-free continual training.
For each $h$-step window, with $h\in\{64,128\}$, we evaluate the selected
behavior's counterfactual entropy-reduction score
from~\eqref{eq:method_successor_ig} once at the start of the window and
compare it with the observed reduction
$\mathcal H(b_t)-\mathcal H(b_{t+h})$ over the subsequent $h$ transitions.
Behavior reselection and continual training remain active within each
window. Figure~\ref{fig:entropy-reduction-correlation} compares the
predicted and observed reductions, and
Figure~\ref{fig:entropy-reduction-ranks} shows the same comparison using
their ranks. Across AntMaze test layouts and three training seeds, we
observe positive Spearman rank correlations of $0.47 \pm 0.14$ and
$0.61 \pm 0.18$ for the 64-step and 128-step horizons, respectively.
These results suggest that the predicted entropy-reduction score
provides a useful surrogate for changes in successor-belief uncertainty.}
\subsection{Additional results on Adroit}
\begin{table*}[t]
  \centering
  \scriptsize
  \providecommand{\seedstd}[1]{}
  \renewcommand{\seedstd}[1]{{\tiny$\pm$#1}}
  \providecommand{\penrev}[1]{\textcolor{black}{#1}}
  \setlength{\tabcolsep}{3.2pt}
  \renewcommand{\arraystretch}{0.96}

  \textbf{Nominal}\par\smallskip
  \resizebox{\linewidth}{!}{%
    \begin{tabular}{@{}lrrrrrrr@{}}
      \toprule
      Protocol & TD-JEPA & BFB & GRU-TD-JEPA & MetaBFM & AdaBFM
        & \penrev{Ada-GRU} & \penrev{AdaBFM$_{-\mathrm{LCL}}$} \\
      \midrule
      Offline evaluation
        & 20.0\seedstd{0.0} & 20.0\seedstd{14.1}
        & 60.0\seedstd{0.0} & 8.0\seedstd{8.5}
        & 16.0\seedstd{19.8}
        & \penrev{70.0\seedstd{11.1}} & \penrev{\textbf{79.3\seedstd{2.3}}} \\
      Reward-free CT
        & 45.0\seedstd{21.2} & 10.0\seedstd{0.0}
        & 53.0\seedstd{15.6} & 8.0\seedstd{11.3}
        & 45.0\seedstd{21.2}
        & \penrev{61.3\seedstd{28.1}} & \penrev{\textbf{66.7\seedstd{4.2}}} \\
      Reward-based CT
        & \textbf{88.0\seedstd{11.3}} & 50.0\seedstd{0.0}
        & 61.0\seedstd{9.9} & 77.0\seedstd{1.4}
        & 79.0\seedstd{9.9}
        & \penrev{66.0\seedstd{20.0}} & \penrev{82.7\seedstd{2.3}} \\
      \bottomrule
    \end{tabular}%
  }

  \vspace{5pt}
  \begin{minipage}[t]{0.495\textwidth}
    \centering
    \textbf{(a) Broken joints}\par\smallskip
    \setlength{\tabcolsep}{2.1pt}
    \resizebox{\linewidth}{!}{%
      \begin{tabular}{@{}llrrr@{}}
        \toprule
        Severity & Method & Offline & RF CT & R CT \\
        \midrule
        Easy & TD-JEPA & 15.0\seedstd{7.1} & 15.0\seedstd{7.1} & 49.0\seedstd{7.1} \\
         & BFB & 8.0\seedstd{2.8} & 5.0\seedstd{7.1} & 37.0\seedstd{9.9} \\
         & GRU-TD-JEPA & \textbf{40.0\seedstd{0.0}} & 37.0\seedstd{18.4} & 46.0\seedstd{11.3} \\
         & MetaBFM & 11.0\seedstd{12.7} & 8.0\seedstd{8.5} & 50.0\seedstd{8.5} \\
         & AdaBFM & 9.0\seedstd{9.9} & 35.0\seedstd{21.2} & \textbf{52.0\seedstd{8.5}} \\
         & \penrev{Ada-GRU} & \penrev{26.7\seedstd{4.2}} & \penrev{16.0\seedstd{7.2}} & \penrev{22.7\seedstd{3.1}} \\
         & \penrev{AdaBFM$_{-\mathrm{LCL}}$} & \penrev{39.3\seedstd{3.1}} & \penrev{\textbf{43.3\seedstd{11.0}}} & \penrev{44.7\seedstd{13.3}} \\
        \midrule
        Medium & TD-JEPA & 10.0\seedstd{0.0} & 10.0\seedstd{14.1} & 15.0\seedstd{4.2} \\
         & BFB & 2.0\seedstd{0.0} & 0.0\seedstd{0.0} & 10.0\seedstd{2.8} \\
         & GRU-TD-JEPA & \textbf{25.0\seedstd{21.2}} & \textbf{18.0\seedstd{14.1}} & 12.0\seedstd{2.8} \\
         & MetaBFM & 3.0\seedstd{4.2} & 8.0\seedstd{8.5} & 10.0\seedstd{0.0} \\
         & AdaBFM & 4.0\seedstd{2.8} & 10.0\seedstd{14.1} & \textbf{22.0\seedstd{8.5}} \\
         & \penrev{Ada-GRU} & \penrev{10.0\seedstd{7.2}} & \penrev{5.3\seedstd{2.3}} & \penrev{7.3\seedstd{2.3}} \\
         & \penrev{AdaBFM$_{-\mathrm{LCL}}$} & \penrev{16.7\seedstd{10.1}} & \penrev{14.0\seedstd{8.7}} & \penrev{12.7\seedstd{5.0}} \\
        \midrule
        Hard & TD-JEPA & 5.0\seedstd{7.1} & 5.0\seedstd{7.1} & 10.0\seedstd{0.0} \\
         & BFB & 2.0\seedstd{0.0} & 5.0\seedstd{7.1} & 8.0\seedstd{2.8} \\
         & GRU-TD-JEPA & \textbf{20.0\seedstd{0.0}} & \textbf{14.0\seedstd{5.7}} & \textbf{11.0\seedstd{4.2}} \\
         & MetaBFM & 2.0\seedstd{0.0} & 2.0\seedstd{0.0} & 8.0\seedstd{5.7} \\
         & AdaBFM & 4.0\seedstd{5.7} & 0.0\seedstd{0.0} & 5.0\seedstd{7.1} \\
         & \penrev{Ada-GRU} & \penrev{8.7\seedstd{4.2}} & \penrev{6.0\seedstd{2.0}} & \penrev{9.3\seedstd{5.0}} \\
         & \penrev{AdaBFM$_{-\mathrm{LCL}}$} & \penrev{9.3\seedstd{2.3}} & \penrev{5.3\seedstd{3.1}} & \penrev{6.0\seedstd{3.5}} \\
        \midrule
        Average & TD-JEPA & 10.0\seedstd{4.7} & 10.0\seedstd{4.7} & 24.7\seedstd{0.9} \\
         & BFB & 4.0\seedstd{0.9} & 3.3\seedstd{0.0} & 18.3\seedstd{3.3} \\
         & GRU-TD-JEPA & \textbf{28.3\seedstd{7.1}} & \textbf{23.0\seedstd{12.7}} & 23.0\seedstd{6.1} \\
         & MetaBFM & 5.3\seedstd{5.7} & 6.0\seedstd{5.7} & 22.7\seedstd{0.9} \\
         & AdaBFM & 5.7\seedstd{6.1} & 15.0\seedstd{11.8} & \textbf{26.3\seedstd{3.3}} \\
         & \penrev{Ada-GRU} & \penrev{15.1\seedstd{2.8}} & \penrev{9.1\seedstd{2.0}} & \penrev{13.1\seedstd{2.8}} \\
         & \penrev{AdaBFM$_{-\mathrm{LCL}}$} & \penrev{21.8\seedstd{3.0}} & \penrev{20.9\seedstd{4.7}} & \penrev{21.1\seedstd{5.2}} \\
        \bottomrule
      \end{tabular}%
    }
  \end{minipage}\hfill
  \begin{minipage}[t]{0.495\textwidth}
    \centering
    \textbf{(b) Shrunk fingers}\par\smallskip
    \setlength{\tabcolsep}{2.1pt}
    \resizebox{\linewidth}{!}{%
      \begin{tabular}{@{}llrrr@{}}
        \toprule
        Severity & Method & Offline & RF CT & R CT \\
        \midrule
        Easy & TD-JEPA & 5.0\seedstd{1.4} & \textbf{10.0\seedstd{0.0}} & 10.0\seedstd{5.7} \\
         & BFB & 4.0\seedstd{0.0} & 0.0\seedstd{0.0} & 7.0\seedstd{9.9} \\
         & GRU-TD-JEPA & \textbf{15.0\seedstd{7.1}} & 4.0\seedstd{5.7} & 8.0\seedstd{2.8} \\
         & MetaBFM & 3.0\seedstd{1.4} & 0.0\seedstd{0.0} & \textbf{12.0\seedstd{5.7}} \\
         & AdaBFM & 2.0\seedstd{2.8} & 0.0\seedstd{0.0} & 5.0\seedstd{4.2} \\
         & \penrev{Ada-GRU} & \penrev{2.7\seedstd{3.1}} & \penrev{8.7\seedstd{6.1}} & \penrev{6.0\seedstd{2.0}} \\
         & \penrev{AdaBFM$_{-\mathrm{LCL}}$} & \penrev{4.0\seedstd{4.0}} & \penrev{2.7\seedstd{2.3}} & \penrev{4.0\seedstd{2.0}} \\
        \midrule
        Medium & TD-JEPA & 16.0\seedstd{11.3} & 20.0\seedstd{14.1} & \textbf{41.0\seedstd{4.2}} \\
         & BFB & 6.0\seedstd{2.8} & 15.0\seedstd{21.2} & 29.0\seedstd{1.4} \\
         & GRU-TD-JEPA & 40.0\seedstd{0.0} & 32.0\seedstd{0.0} & 40.0\seedstd{0.0} \\
         & MetaBFM & 4.0\seedstd{5.7} & 20.0\seedstd{14.1} & 34.0\seedstd{2.8} \\
         & AdaBFM & 14.0\seedstd{19.8} & 25.0\seedstd{7.1} & 40.0\seedstd{2.8} \\
         & \penrev{Ada-GRU} & \penrev{36.7\seedstd{2.3}} & \penrev{33.3\seedstd{3.1}} & \penrev{34.0\seedstd{8.7}} \\
         & \penrev{AdaBFM$_{-\mathrm{LCL}}$} & \penrev{\textbf{44.7\seedstd{3.1}}} & \penrev{\textbf{38.7\seedstd{4.6}}} & \penrev{40.7\seedstd{9.2}} \\
        \midrule
        Hard & TD-JEPA & 2.0\seedstd{2.8} & 25.0\seedstd{21.2} & 19.0\seedstd{9.9} \\
         & BFB & 6.0\seedstd{5.7} & 15.0\seedstd{7.1} & 5.0\seedstd{1.4} \\
         & GRU-TD-JEPA & 10.0\seedstd{0.0} & 16.0\seedstd{11.3} & 19.0\seedstd{4.2} \\
         & MetaBFM & 2.0\seedstd{2.8} & 20.0\seedstd{28.3} & 23.0\seedstd{1.4} \\
         & AdaBFM & 9.0\seedstd{12.7} & \textbf{30.0\seedstd{14.1}} & \textbf{29.0\seedstd{1.4}} \\
         & \penrev{Ada-GRU} & \penrev{11.3\seedstd{5.8}} & \penrev{20.0\seedstd{11.1}} & \penrev{18.7\seedstd{5.0}} \\
         & \penrev{AdaBFM$_{-\mathrm{LCL}}$} & \penrev{\textbf{17.3\seedstd{4.2}}} & \penrev{15.3\seedstd{3.1}} & \penrev{16.7\seedstd{1.2}} \\
        \midrule
        Average & TD-JEPA & 7.7\seedstd{5.2} & 18.3\seedstd{11.8} & 23.3\seedstd{2.8} \\
         & BFB & 5.3\seedstd{2.8} & 10.0\seedstd{9.4} & 13.7\seedstd{4.2} \\
         & GRU-TD-JEPA & 21.7\seedstd{2.4} & 17.3\seedstd{5.7} & 22.3\seedstd{2.4} \\
         & MetaBFM & 3.0\seedstd{3.3} & 13.3\seedstd{4.7} & 23.0\seedstd{3.3} \\
         & AdaBFM & 8.3\seedstd{11.8} & 18.3\seedstd{2.4} & \textbf{24.7\seedstd{1.9}} \\
         & \penrev{Ada-GRU} & \penrev{16.9\seedstd{2.1}} & \penrev{\textbf{20.7\seedstd{5.5}}} & \penrev{19.6\seedstd{4.8}} \\
         & \penrev{AdaBFM$_{-\mathrm{LCL}}$} & \penrev{\textbf{22.0\seedstd{1.8}}} & \penrev{18.9\seedstd{2.7}} & \penrev{20.4\seedstd{3.4}} \\
        \bottomrule
      \end{tabular}%
    }
  \end{minipage}

  \caption{\textbf{Results on Adroit Pen across dynamics shifts.}
  Offline evaluation reports zero-shot success.
  RF CT and R CT denote reward-free and reward-based continual training.}
  \label{tab:pen-ct-reward-comparison}
\end{table*}
We pretrain on a mixture of human, cloned, and expert offline datasets collected exclusively on the nominal environment from D4RL~\citep{fu2020d4rl}. Table~\ref{tab:pen-ct-reward-comparison} presents the zero-shot and continual training results on the Adroit Pen tasks. Qualitatively, we observe that the dynamics shifts proposed in ODRL~\citep{lyu2024odrl} present severe zero-shot challenges, often causing the agent to drop the pen, resulting in an unrecoverable failure. This occurs because dynamics shifts such as broken joints or a shrunk finger require fundamentally different control behaviors to hold and manipulate the pen. While reward-free continual training recovers a portion of performance, we also evaluate an optimistic task update mechanism (OpTI-\gls{bfm}~\citep{rupf2025optimistic}), which operates under continual episodic updates with binary or sparse rewards without requiring privileged resets. OpTI-\gls{bfm} uses observed rewards to update a reward posterior and search the pretrained behavior space optimistically for promising candidate behaviors. Alternating this search with continual training iteratively improves both the policy and successor predictions using transitions collected under the shifted dynamics. Table~\ref{tab:pen-ct-reward-comparison} presents the full results for this task.

{\color{black}
\noindent\textbf{History-dependent recovery under actuator faults.}
Prior work shows that residual and recurrent policies can
use action-response history to compensate for actuator
faults~\citep{deng2026residual,openai2019solvingrubikscuberobot}.
GRU-TD-JEPA's strong zero-shot performance under broken
joints is consistent with recurrent memory trained through
successor prediction~\citep{tarasov2025yes,ni2022recurrent}.
AdaBFM$_{-\mathrm{LCL}}$ achieves comparable aggregate
performance while integrating interaction history through
recursive successor-belief updates.
Under hard shrunk-finger shifts, full AdaBFM performs best
after both reward-free and reward-based CT, suggesting
that explicit context learning can also support
adaptation to morphological changes.
}

\subsection{Visualization of Representations}
\begin{figure*}[t]
  \centering
  \includegraphics[width=\textwidth]{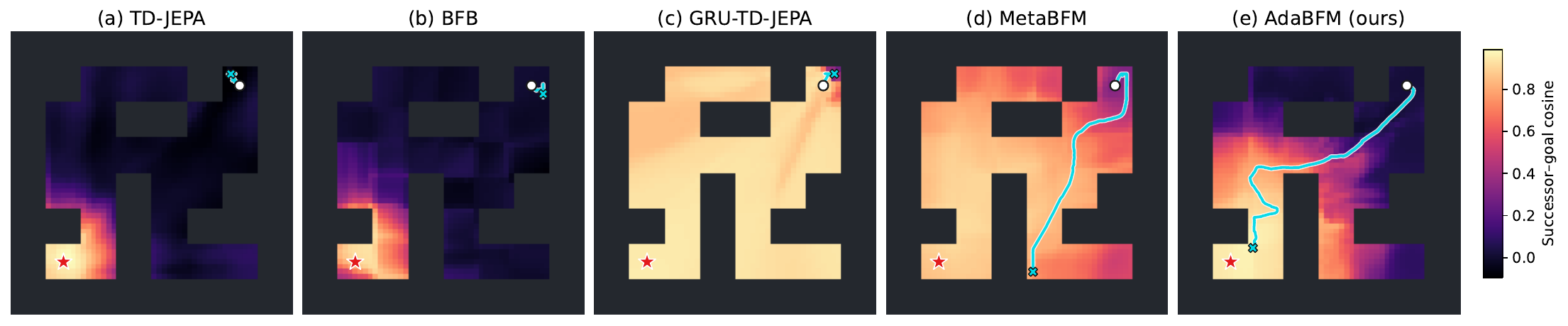}
\caption{\textbf{Post-TTA successor geometry on an unseen maze.} Colors show
the cosine similarity $\cos\!\big(T_\phi(\phi(s),a,z_g),\psi(g)\big)$ between
the adapted successor prediction and the goal feature. Brighter values indicate
states predicted to be more aligned with the goal, revealing shortest-path
structure. The white circle and red star denote the start and goal (see Figure~\ref{fig:succ-measure-all20}).}
\label{fig:succ-measure}
\end{figure*}

\begin{figure*}[t]
  \centering
  \includegraphics[width=\textwidth]{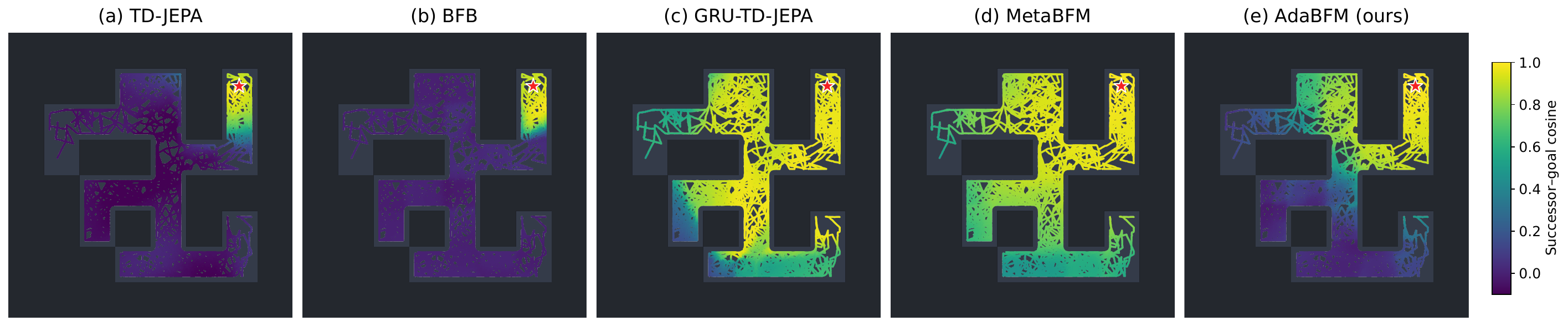}
\caption{\textbf{Successor geometry on train layout.} Colors show offline trajectories colored according to the cosine similarity $\cos\!\big(T_\phi(\phi(s),a,z_g),\psi(g)\big)$ between the adapted successor prediction and the goal feature. Brighter values indicate states predicted to be more aligned with the goal, revealing shortest-path structure. The white circle and red star denote the start and goal.}
\label{fig:succ-measure-1}
\end{figure*}

Similar to TD-JEPA~\citep{lawson2026selfpredictive, bagatella2025td}, given a state-action pair
$(s,a)$ and a goal $g$, we visualize the cosine similarity between the
successor prediction $T_\phi(\phi(s),a,z_g)$ and the goal feature $\psi(g)$.
\textcolor{black}{Intuitively, this captures whether the representations reflect the dynamics of the MDP, reachability and its long-horizon structure, beyond the goal location alone.}
Figure~\ref{fig:succ-measure} shows these similarities on an unseen
\texttt{PointMaze} layout after TTA, together with policy rollouts.
Figure~\ref{fig:succ-measure-1} shows the same quantity along shared offline
trajectories in a training layout. Higher similarity indicates stronger
alignment with the goal feature; high similarity far from the goal may
suggest optimistic predictions of goal reachability. We present exhaustive visualizations in Figures~\ref{fig:succ-measure-all30} and \ref{fig:succ-measure-all20}

\textcolor{black}{
In the shown examples, AdaBFM exhibits more differentiated similarity
patterns across corridors and branches, more consistently reflecting
differences in goal reachability. Whereas most of the baselines, instead exhibit an
overly uniform spread of high similarities, including at states far from
the goal. This suggests optimistic predictions of the horizon, with
insufficient distinction between states that require different numbers
of transitions to reach the goal. Such patterns may reflect difficulty
discerning different dynamics, potentially leaving predictions averaged
across them. AdaBFM's belief-weighted successor prediction explicitly
reweights hypotheses according to the observed transitions, providing
a mechanism for resolving this ambiguity and capturing the current dynamics.
}

\subsection{\textcolor{black}{Additional Results on Humanoid Tracking}}
\label{app:humanoid_extra}

\begin{table*}[t]
      \centering
      \color{black}
      \small
    \providecommand{\seedstd}[1]{}
    \renewcommand{\seedstd}[1]{{\tiny$\pm$#1}}
      \setlength{\tabcolsep}{6pt}
      \renewcommand{\arraystretch}{1.05}
      \begin{tabular}{@{}lrrr@{}}
        \toprule
    Method & ZS & RF CT (2,000) & RF CT (5,000) \\
        \midrule
          TD-JEPA & 41.9\seedstd{28.8} & 40.3\seedstd{28.1} & 39.6\seedstd{27.6} \\
          GRU-TD-JEPA & 21.9\seedstd{32.8} & 22.3\seedstd{31.3} & 21.0\seedstd{29.8} \\
          MetaBFM & 32.2\seedstd{47.6} & 32.1\seedstd{47.2} & 32.4\seedstd{47.0} \\
          AdaBFM & 24.0\seedstd{19.6} & 25.8\seedstd{17.7} & 29.7\seedstd{16.2} \\
          $\mathrm{AdaBFM}_{{-\mathrm{LCL}}}$ & \textbf{71.9\seedstd{10.3}} & \textbf{74.4\seedstd{13.2}} & \textbf{74.5\seedstd{11.2}} \\
        \bottomrule
      \end{tabular}
    \caption{\small\color{black}\textbf{Overall humanoid adaptation.}
      Tracking success (\%) averaged over 14 dynamics shifts. Zero-shot (ZS) and reward-free continual training (RF CT) results after 2,000 and 5,000 gradient updates.}
      \label{tab:humanoid-overall}
    \end{table*}
    
    \begin{table*}[t]
      \centering
      \color{black}
    \providecommand{\seedstd}[1]{}
    \renewcommand{\seedstd}[1]{{\tiny$\pm$#1}}
    \begin{minipage}[t]{0.49\textwidth}
    \centering
    \textbf{(a) Friction (5)}\par\smallskip
    \scriptsize
    \setlength{\tabcolsep}{2pt}
    \renewcommand{\arraystretch}{1.05}
    \begin{tabular}{@{}lrrr@{}}
    \toprule
    Method & ZS & RF CT (2,000) & RF CT (5,000) \\
    \midrule
    \multicolumn{4}{@{}l}{\textit{Friction $0.8\times$}} \\
          TD-JEPA & 62.2\seedstd{53.8} & 60.8\seedstd{52.0} & 64.6\seedstd{49.8} \\
          GRU-TD-JEPA & 33.0\seedstd{57.1} & 33.3\seedstd{57.7} & 33.3\seedstd{57.7} \\
          MetaBFM & 36.8\seedstd{55.0} & 37.8\seedstd{54.3} & 37.2\seedstd{54.7} \\
          AdaBFM & 43.8\seedstd{49.3} & 40.3\seedstd{44.1} & 43.4\seedstd{47.9} \\
          $\mathrm{AdaBFM}_{{-\mathrm{LCL}}}$ & \textbf{100.0\seedstd{0.0}} & \textbf{100.0\seedstd{0.0}} & \textbf{99.7\seedstd{0.6}} \\
    \addlinespace[2pt]
    \multicolumn{4}{@{}l}{\textit{Friction $0.6\times$}} \\
          TD-JEPA & 54.5\seedstd{48.7} & 52.1\seedstd{47.1} & 46.9\seedstd{42.3} \\
          GRU-TD-JEPA & 33.3\seedstd{57.7} & 33.3\seedstd{57.7} & 33.3\seedstd{57.7} \\
          MetaBFM & 36.8\seedstd{55.0} & 36.1\seedstd{55.5} & 35.1\seedstd{56.3} \\
          AdaBFM & 31.2\seedstd{52.3} & 34.4\seedstd{43.3} & 28.8\seedstd{45.5} \\
          $\mathrm{AdaBFM}_{{-\mathrm{LCL}}}$ & \textbf{99.0\seedstd{1.8}} & \textbf{97.6\seedstd{4.2}} & \textbf{100.0\seedstd{0.0}} \\
    \addlinespace[2pt]
    \multicolumn{4}{@{}l}{\textit{Friction $0.4\times$}} \\
          TD-JEPA & 56.9\seedstd{49.9} & 57.6\seedstd{50.6} & 58.7\seedstd{51.4} \\
          GRU-TD-JEPA & 14.9\seedstd{25.9} & 19.8\seedstd{34.3} & 21.2\seedstd{36.7} \\
          MetaBFM & 33.3\seedstd{57.7} & 33.7\seedstd{57.4} & 33.7\seedstd{57.4} \\
          AdaBFM & 7.6\seedstd{12.3} & 6.6\seedstd{10.5} & 7.6\seedstd{13.2} \\
          $\mathrm{AdaBFM}_{{-\mathrm{LCL}}}$ & \textbf{69.4\seedstd{52.9}} & \textbf{70.8\seedstd{47.8}} & \textbf{68.8\seedstd{50.6}} \\
    \addlinespace[2pt]
    \multicolumn{4}{@{}l}{\textit{Friction $0.25\times$}} \\
          TD-JEPA & 27.1\seedstd{46.0} & 25.0\seedstd{43.3} & 27.8\seedstd{48.1} \\
          GRU-TD-JEPA & 0.0\seedstd{0.0} & 0.0\seedstd{0.0} & 3.5\seedstd{6.0} \\
          MetaBFM & 33.3\seedstd{57.7} & 33.3\seedstd{57.7} & 33.3\seedstd{57.7} \\
          AdaBFM & 0.0\seedstd{0.0} & 0.0\seedstd{0.0} & 0.0\seedstd{0.0} \\
          $\mathrm{AdaBFM}_{{-\mathrm{LCL}}}$ & \textbf{37.2\seedstd{44.1}} & \textbf{47.6\seedstd{45.4}} & \textbf{46.5\seedstd{46.3}} \\
    \addlinespace[2pt]
    \multicolumn{4}{@{}l}{\textit{Friction $2\times$}} \\
          TD-JEPA & 71.2\seedstd{38.8} & 78.1\seedstd{25.0} & 67.4\seedstd{37.7} \\
          GRU-TD-JEPA & 1.0\seedstd{1.8} & 7.3\seedstd{10.0} & 2.1\seedstd{2.8} \\
          MetaBFM & 38.5\seedstd{53.8} & 39.2\seedstd{53.4} & 37.8\seedstd{54.3} \\
          AdaBFM & 71.5\seedstd{22.0} & 71.5\seedstd{31.7} & 81.2\seedstd{28.1} \\
          $\mathrm{AdaBFM}_{{-\mathrm{LCL}}}$ & \textbf{92.4\seedstd{10.5}} & \textbf{94.8\seedstd{8.1}} & \textbf{93.1\seedstd{10.2}} \\
    \bottomrule
    \end{tabular}
    \end{minipage}
    \hfill
    \begin{minipage}[t]{0.49\textwidth}
    \centering
    \textbf{(b) Wind (3)}\par\smallskip
    \scriptsize
    \setlength{\tabcolsep}{2pt}
    \renewcommand{\arraystretch}{1.05}
    \begin{tabular}{@{}lrrr@{}}
    \toprule
    Method & ZS & RF CT (2,000) & RF CT (5,000) \\
    \midrule
    \multicolumn{4}{@{}l}{\textit{Headwind $0.01\,\mathrm{BW}$}} \\
          TD-JEPA & 0.3\seedstd{0.6} & 0.0\seedstd{0.0} & 0.0\seedstd{0.0} \\
          GRU-TD-JEPA & 30.9\seedstd{53.5} & 19.1\seedstd{33.1} & 19.4\seedstd{33.7} \\
          MetaBFM & 34.4\seedstd{56.9} & 36.1\seedstd{55.5} & 38.2\seedstd{54.0} \\
          AdaBFM & 4.5\seedstd{6.9} & 5.6\seedstd{9.6} & 5.6\seedstd{9.6} \\
          $\mathrm{AdaBFM}_{{-\mathrm{LCL}}}$ & \textbf{83.3\seedstd{28.9}} & \textbf{99.7\seedstd{0.6}} & \textbf{100.0\seedstd{0.0}} \\
    \addlinespace[2pt]
    \multicolumn{4}{@{}l}{\textit{Crosswind $0.02\,\mathrm{BW}$}} \\
          TD-JEPA & 37.2\seedstd{54.4} & 36.5\seedstd{55.1} & 36.8\seedstd{54.9} \\
          GRU-TD-JEPA & 42.7\seedstd{38.0} & 35.8\seedstd{35.0} & 21.5\seedstd{16.9} \\
          MetaBFM & 32.6\seedstd{55.6} & 33.7\seedstd{56.5} & 33.0\seedstd{53.6} \\
          AdaBFM & 6.2\seedstd{10.8} & 14.6\seedstd{25.3} & 33.3\seedstd{56.8} \\
          $\mathrm{AdaBFM}_{{-\mathrm{LCL}}}$ & \textbf{83.7\seedstd{25.6}} & \textbf{81.6\seedstd{30.1}} & \textbf{97.6\seedstd{4.2}} \\
    \addlinespace[2pt]
    \multicolumn{4}{@{}l}{\textit{Crosswind $+90^\circ$ $0.04\,\mathrm{BW}$}} \\
          TD-JEPA & \textbf{33.7\seedstd{57.4}} & \textbf{33.3\seedstd{57.7}} & \textbf{33.7\seedstd{57.4}} \\
          GRU-TD-JEPA & 9.7\seedstd{16.8} & 21.9\seedstd{37.0} & 24.3\seedstd{41.2} \\
          MetaBFM & 4.5\seedstd{7.8} & 5.2\seedstd{7.3} & 2.8\seedstd{3.2} \\
          AdaBFM & 2.4\seedstd{4.2} & 26.7\seedstd{46.3} & 26.7\seedstd{46.3} \\
          $\mathrm{AdaBFM}_{{-\mathrm{LCL}}}$ & 20.5\seedstd{35.5} & 21.5\seedstd{37.3} & 20.5\seedstd{35.5} \\
    \bottomrule
    \end{tabular}
    \end{minipage}
    \caption{\small\color{black}\textbf{Reward-free humanoid adaptation under friction and wind shifts.}
    Tracking success (\%). RF CT uses only online transitions, evaluated after 2,000 and 5,000 learner updates.}
    \label{tab:humanoid-friction-wind}
    \end{table*}
    
    \begin{table*}[t]
      \centering
      \color{black}
    \providecommand{\seedstd}[1]{}
    \renewcommand{\seedstd}[1]{{\tiny$\pm$#1}}
    \begin{minipage}[t]{0.49\textwidth}
    \centering
    \textbf{(a) Slopes (4)}\par\smallskip
    \scriptsize
    \setlength{\tabcolsep}{2pt}
    \renewcommand{\arraystretch}{1.05}
    \begin{tabular}{@{}lrrr@{}}
    \toprule
    Method & ZS & RF CT (2,000) & RF CT (5,000) \\
    \midrule
    \multicolumn{4}{@{}l}{\textit{Configured slope $1^\circ$}} \\
          TD-JEPA & 47.9\seedstd{40.9} & 43.7\seedstd{47.0} & 41.0\seedstd{45.0} \\
          GRU-TD-JEPA & 32.6\seedstd{56.5} & 32.6\seedstd{56.5} & 33.3\seedstd{57.7} \\
          MetaBFM & 39.6\seedstd{53.2} & 38.2\seedstd{54.0} & 41.7\seedstd{52.0} \\
          AdaBFM & 45.8\seedstd{39.1} & 40.6\seedstd{49.7} & 54.2\seedstd{36.0} \\
          $\mathrm{AdaBFM}_{{-\mathrm{LCL}}}$ & \textbf{95.1\seedstd{8.4}} & \textbf{93.1\seedstd{12.0}} & \textbf{93.1\seedstd{12.0}} \\
    \addlinespace[2pt]
    \multicolumn{4}{@{}l}{\textit{Configured slope $2^\circ$}} \\
          TD-JEPA & 41.3\seedstd{49.3} & 35.1\seedstd{50.2} & 37.8\seedstd{51.0} \\
          GRU-TD-JEPA & 29.9\seedstd{51.7} & 31.2\seedstd{54.1} & 30.2\seedstd{52.3} \\
          MetaBFM & 42.7\seedstd{51.6} & 42.4\seedstd{51.7} & 43.4\seedstd{51.3} \\
          AdaBFM & 30.9\seedstd{44.6} & 34.4\seedstd{47.8} & 39.6\seedstd{42.7} \\
          $\mathrm{AdaBFM}_{{-\mathrm{LCL}}}$ & \textbf{88.5\seedstd{11.8}} & \textbf{86.8\seedstd{13.0}} & \textbf{84.7\seedstd{18.7}} \\
    \addlinespace[2pt]
    \multicolumn{4}{@{}l}{\textit{Configured slope $3^\circ$}} \\
          TD-JEPA & 33.0\seedstd{33.3} & 20.5\seedstd{25.4} & 25.0\seedstd{22.8} \\
          GRU-TD-JEPA & 12.8\seedstd{22.3} & 11.8\seedstd{20.4} & 7.3\seedstd{12.6} \\
          MetaBFM & 44.4\seedstd{50.9} & 40.6\seedstd{47.4} & 42.4\seedstd{51.0} \\
          AdaBFM & 12.8\seedstd{22.3} & 13.2\seedstd{22.9} & 13.9\seedstd{20.6} \\
          $\mathrm{AdaBFM}_{{-\mathrm{LCL}}}$ & \textbf{45.5\seedstd{35.4}} & \textbf{49.3\seedstd{41.7}} & \textbf{45.5\seedstd{40.3}} \\
    \addlinespace[2pt]
    \multicolumn{4}{@{}l}{\textit{Configured slope $5^\circ$}} \\
          TD-JEPA & 2.8\seedstd{2.6} & 2.4\seedstd{3.3} & 2.1\seedstd{3.6} \\
          GRU-TD-JEPA & 0.0\seedstd{0.0} & 0.0\seedstd{0.0} & 0.0\seedstd{0.0} \\
          MetaBFM & 2.8\seedstd{2.6} & 2.4\seedstd{2.2} & 3.8\seedstd{4.2} \\
          AdaBFM & 1.4\seedstd{2.4} & 1.4\seedstd{2.4} & 3.5\seedstd{6.0} \\
          $\mathrm{AdaBFM}_{{-\mathrm{LCL}}}$ & \textbf{8.0\seedstd{10.4}} & \textbf{15.6\seedstd{19.5}} & \textbf{11.5\seedstd{16.4}} \\
    \bottomrule
    \end{tabular}
    \end{minipage}
    \hfill
    \begin{minipage}[t]{0.49\textwidth}
    \centering
    \textbf{(b) Roughness (2)}\par\smallskip
    \scriptsize
    \setlength{\tabcolsep}{2pt}
    \renewcommand{\arraystretch}{1.05}
    \begin{tabular}{@{}lrrr@{}}
    \toprule
    Method & ZS & RF CT (2,000) & RF CT (5,000) \\
    \midrule
    \multicolumn{4}{@{}l}{\textit{Roughness 5 mm}} \\
          TD-JEPA & 54.2\seedstd{46.5} & 49.7\seedstd{42.6} & 48.3\seedstd{45.4} \\
          GRU-TD-JEPA & 32.6\seedstd{56.5} & 32.6\seedstd{56.5} & 31.6\seedstd{54.7} \\
          MetaBFM & 34.7\seedstd{56.6} & 36.5\seedstd{55.2} & 35.1\seedstd{56.3} \\
          AdaBFM & 27.8\seedstd{22.7} & 24.3\seedstd{12.2} & 15.3\seedstd{22.1} \\
          $\mathrm{AdaBFM}_{{-\mathrm{LCL}}}$ & \textbf{87.2\seedstd{20.5}} & \textbf{87.2\seedstd{21.4}} & \textbf{85.8\seedstd{21.2}} \\
    \addlinespace[2pt]
    \multicolumn{4}{@{}l}{\textit{Roughness 10 mm}} \\
          TD-JEPA & 64.6\seedstd{49.9} & 69.4\seedstd{48.4} & 64.2\seedstd{53.1} \\
          GRU-TD-JEPA & 33.3\seedstd{57.7} & 33.3\seedstd{57.7} & 33.3\seedstd{57.7} \\
          MetaBFM & 36.1\seedstd{55.5} & 34.7\seedstd{56.6} & 36.5\seedstd{55.2} \\
          AdaBFM & 50.0\seedstd{33.1} & 47.9\seedstd{24.6} & 63.2\seedstd{19.3} \\
          $\mathrm{AdaBFM}_{{-\mathrm{LCL}}}$ & \textbf{96.9\seedstd{5.4}} & \textbf{96.2\seedstd{6.6}} & \textbf{96.2\seedstd{6.6}} \\
    \bottomrule
    \end{tabular}
    \end{minipage}
    \caption{\small\color{black}\textbf{Reward-free humanoid adaptation on terrain shifts.}
    Tracking success (\%). RF CT uses only online transitions, evaluated after 2,000 and 5,000 gradient updates.}
    \label{tab:humanoid-terrain}
    \end{table*}

{\color{black}
Tables~\ref{tab:humanoid-overall},
\ref{tab:humanoid-friction-wind}, and~\ref{tab:humanoid-terrain}
report zero-shot tracking success and reward-free continual
training after 2,000 and 5,000 gradient updates.
$\mathrm{AdaBFM}_{{-\mathrm{LCL}}}$ maintains the highest
aggregate success throughout, increasing from $71.9\%$
zero-shot to $74.4\%$ and $74.5\%$, respectively.
It achieves the highest mean on 13 of the 14 configurations
both before and after continual training.

\textbf{Adaptation under difficult dynamics shifts.}
Under $0.25\times$ friction,
$\mathrm{AdaBFM}_{{-\mathrm{LCL}}}$ improves from $37.2\%$
zero-shot to $47.6\%$ after 2,000 iterations and $46.5\%$
after 5,000.
On the configured $5^\circ$ slope, success increases from
$8.0\%$ to $15.6\%$ after 2,000 iterations and $11.5\%$
after 5,000.
Recovery remains partial and need not improve with further updates.
This may reflect pretraining exclusively under nominal dynamics
and the absence of online rewards or tracking-error supervision
during adaptation.
Qualitatively, backward steps may help maintain balance while
increasing deviation from the reference motion, reducing tracking
success despite avoiding a fall.

\textbf{Continual training in contextual methods.}
Full AdaBFM's aggregate success increases from $24.0\%$ to $29.7\%$
after 5,000 iterations, with gains under $0.02\,\mathrm{BW}$
lateral wind from $6.2\%$ to $33.3\%$ and under $2\times$
friction from $71.5\%$ to $81.2\%$.
MetaBFM's aggregate success remains approximately unchanged
at $32.2\%$ zero-shot and $32.4\%$ after adaptation.
Despite sharing the same context-learning module, the methods
therefore exhibit different adaptation gains, suggesting that
AdaBFM's benefits extend beyond explicit context conditioning.}

\subsection{Pretraining Results on OGBench}

To benchmark AdaBFM's baseline pretraining performance, we evaluate offline pretraining and zero-shot task inference on OGBench~\citep{park2025ogbench} under nominal dynamics (i.e., without online adaptation or explicit dynamics shifts). We benchmark AdaBFM across 10 training seeds against the zero-shot \gls{bfm} and representation learning baselines established in TD-JEPA~\citep{bagatella2025td}: Laplacian~\citep{wu2018laplacian}, ICVF$^\star$~\citep{ghosh2023reinforcement}, HILP~\citep{park2024foundation}, FB~\citep{touati2021learning}, RLDP~\citep{jajoo2026regularized}, BYOL$^\star$~\citep{grill2020bootstrap}, and BYOL-$\gamma^\star$~\citep{lawson2026selfpredictive}.\footnote{Baseline performance numbers and evaluation protocols are extended directly from Table 1 of \citet{bagatella2025td}.}

As reported in Table~\ref{tab:ogbench-adabfm-comparison}, the AdaBFM variants retain competitive zero-shot performance on OGBench, with AdaBFM$_{-\mathrm{LCL}}$ achieving higher aggregate success than TD-JEPA. Removing LCL yields higher mean success in three of the five suites, including both \textit{Stitch} environments, while full AdaBFM achieves higher means on \textit{Medium-Navigate} and \textit{Scene}. These results indicate that the benefit of explicit context learning varies across suites. Both variants remain history-dependent through recursive successor-belief updates, with network parameters fixed during zero-shot evaluation.
\begin{table*}[t]
  \centering
  \scriptsize
  \providecommand{\seedstd}[1]{}
  \renewcommand{\seedstd}[1]{{\tiny$\pm$#1}}
  \setlength{\tabcolsep}{3pt}
  \renewcommand{\arraystretch}{0.91}
  \resizebox{\textwidth}{!}{%
  \begin{tabular}{@{}lrrrrrrrrrr@{}}
    \toprule
    Environment & Laplacian & ICVF* & HILP & FB & RLDP & BYOL* & BYOL-$\gamma$* & TD-JEPA & $\mathrm{AdaBFM}_{{-\mathrm{LCL}}}$ & AdaBFM \\
    \midrule
    Medium-Navigate & 50.00\seedstd{4.94} & 79.80\seedstd{2.62} & \textbf{83.60\seedstd{2.63}} & 73.00\seedstd{2.72} & 74.60\seedstd{4.15} & 58.40\seedstd{2.00} & 51.40\seedstd{1.55} & 70.40\seedstd{3.72} & 77.7\seedstd{4.5} & 79.1\seedstd{8.7} \\
    Large-Navigate & 21.60\seedstd{3.90} & 58.40\seedstd{1.90} & 52.60\seedstd{3.86} & 36.80\seedstd{4.28} & 36.40\seedstd{4.66} & 26.60\seedstd{3.03} & 21.80\seedstd{3.57} & 57.20\seedstd{4.25} & \textbf{68.9\seedstd{8.2}} & 54.6\seedstd{7.5} \\
    Medium-Stitch & 21.40\seedstd{4.32} & 39.00\seedstd{3.30} & 50.60\seedstd{2.46} & \textbf{70.40\seedstd{3.95}} & 58.40\seedstd{3.29} & 60.60\seedstd{5.07} & 45.60\seedstd{2.84} & 61.56\seedstd{4.53} & 63.2\seedstd{5.3} & 51.2\seedstd{9.1} \\
    Large-Stitch & 11.80\seedstd{1.47} & 13.20\seedstd{1.64} & 12.20\seedstd{1.75} & \textbf{49.80\seedstd{5.64}} & 19.60\seedstd{2.73} & 25.80\seedstd{4.28} & 20.20\seedstd{1.80} & 40.60\seedstd{2.51} & 38.2\seedstd{8.7} & 22.5\seedstd{4.6} \\
    Scene & 7.80\seedstd{1.28} & 45.40\seedstd{2.29} & 43.80\seedstd{1.90} & 12.80\seedstd{1.61} & 11.60\seedstd{1.57} & 15.40\seedstd{1.37} & 14.40\seedstd{2.32} & 38.44\seedstd{1.37} & 40.2\seedstd{4.7} & \textbf{46.5\seedstd{4.9}} \\
    \midrule
$\mathrm{OGBench}_{\mathrm{avg}}$
  & 22.52\seedstd{1.58}
  & 47.16\seedstd{1.08}
  & 48.56\seedstd{1.18}
  & 48.56\seedstd{1.74}
  & 40.12\seedstd{1.55}
  & 37.36\seedstd{1.54}
  & 30.68\seedstd{1.13}
  & 53.64\seedstd{1.56}
  & \textbf{57.64\seedstd{2.92}}
  & 50.78\seedstd{3.22} \\
      \bottomrule
  \end{tabular}%
  }
  \caption{State-based OGBench zero-shot success (\%).}
  \label{tab:ogbench-adabfm-comparison}
\end{table*}

\subsection{Comparison with Meta-RL}
Memory-based meta-\gls{rl} uses interaction histories to maintain implicit beliefs about the current environment and guide adaptation~\citep{duan2016rl,wang2016learning,ni2022recurrent,beck2025tutorial}. MetaBFM~\citep{grigsby2026metareinforcement} extends this perspective to \glspl{bfm} via memory-based pretraining and intrinsic exploration driven by latent-context prediction errors, balancing exploration and exploitation at test time across novel settings, through in-context learning.

Related Bayesian meta-\gls{rl} approaches explicitly model exploration under task uncertainty. HyperX~\citep{zintgraf2021exploration} combines hyper-state novelty with prediction-error bonuses to learn informative adaptation strategies. BOReL~\citep{dorfman2021offline} learns belief-conditioned exploration from offline data and characterizes \emph{MDP ambiguity}, where observed transitions fail to separate competing underlying environments. This highlights the need to collect targeted evidence that resolves representation ambiguity. AdaBFM brings this belief-aware perspective to reward-free \glspl{bfm}. Rather than meta-learning an exploration policy across predefined tasks, it leverages successor-belief entropy reduction to select task-compatible exploratory behaviors at deployment while performing budgeted updates to the context encoder, successor ensemble, and policy.

\section{Reward-based online adaptation}
\label{sec:reward_based_adaptation}
Tables~\ref{tab:ant-tta} and~\ref{tab:halfcheetah-tta} show that reward-free continual training can recover \gls{bfm} performance under unseen dynamics. When rewards are available, we consider two approaches. (i) Initialize the policy and critic through offline task inference (Figure~\ref{fig:method_overview}), then apply online \gls{rl} to directly optimize the reward, following \citet{kim2025unsupervisedtoonline}. (ii) Extend LOLA~\citep{sikchifast} by alternating between reward-based search in latent $z$-space and continual training of the policy and successor features, holding the selected $z$ fixed during each training phase. For the latter, we use online rewards to guide gradient-based search within the feasible set defined in \eqref{eq:method_feasible_set}.

Figure~\ref{fig:combined_policy_latent} compares these two approaches along with our reward-free \gls{tta}. Despite access to dense rewards, direct online optimization exhibits an early performance collapse from which it does not recover within the interaction budget. This collapse coincides with a sharp decrease in the cosine similarity between the initial task coordinate and the reward-derived coordinate during adaptation, indicating that the selected behavior moves away from the pretrained zero-shot policy. Similar instability from updating pretrained policies with limited online data has been associated with unlearning~\citep{zhou2025efficient,sikchifast}.

AdaBFM instead keeps the inferred task coordinate $z^*$ fixed. Exploratory coordinates $z_i^E$ are used only to select behaviors from the pretrained policy family, and the feasible set $\mathcal{Z}_\epsilon$ excludes candidates with low predicted value under $z^*$. The collected transitions then update the dynamics and control components without changing the task specification. Thus, the latent search acts as a task-conditioned regularizer during reward-free continual training.

\begin{figure*}[t]
  \centering
  \includegraphics[width=\textwidth]{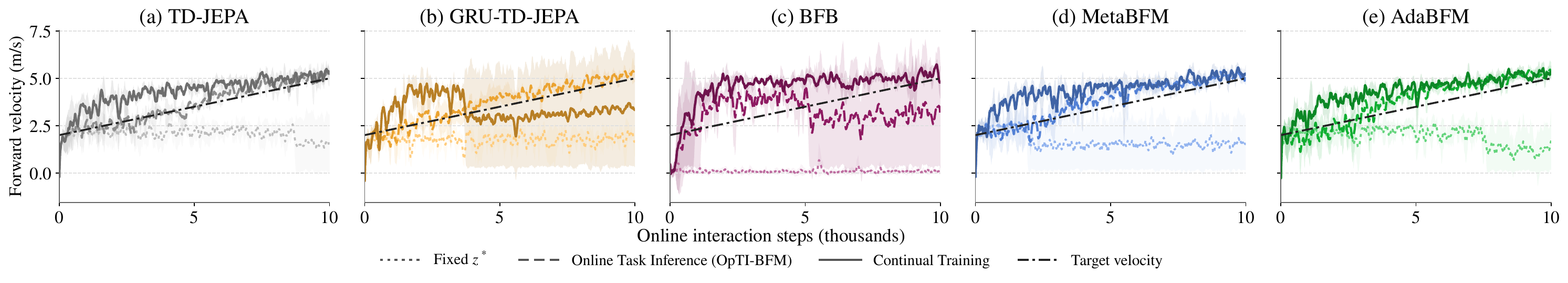}
  \caption{\color{black}\textbf{Adaptation to non-stationary rewards.}
  \texttt{HalfCheetah} velocity tracking as the target increases from
  2 to 5 m/s over 10k interactions under nominal dynamics.
  We compare a fixed initial $z^*$, online task inference using
  OpTI-BFM, and online inference combined with reward-based continual
  training.}
  \label{fig:nonstationary-velocity-tracking}
\end{figure*}

{\color{black}
\subsection{Non-stationary rewards}
\label{sec:nonstationary_rewards}
We additionally evaluate adaptation to changing reward objectives under
nominal dynamics (see Table~\ref{tab:velocity-tracking} and Figure~\ref{fig:nonstationary-velocity-tracking}). In \texttt{HalfCheetah}, the target velocity increases
from 2 to 5 m/s over 10k steps. We initialize the task coordinate
through offline inference, then update it from observed rewards using
online reward inference~\citep{rupf2025optimistic}. We compare
retaining the initial task coordinate, online task inference with frozen
network weights, and online inference combined with reward-based
continual training. 

Note that this task is Markovian and under nominal dynamics; thus, TD-JEPA~\citep{bagatella2025td} combined with online task inference~\citep{rupf2025optimistic} performs strongly. AdaBFM is also competitive here.
}

\begin{table}[b]
  \centering
  \small
  {\color{black}
  \begin{tabular}{lrrr}
    \toprule
    Method & Fixed initial $z$ & Online inference & Inference + CT \\
    \midrule
    TD-JEPA
      & \textbf{1.59 $\pm$ 0.41}
      & \textbf{0.71 $\pm$ 0.08}
      & \textbf{1.09 $\pm$ 0.03} \\
    GRU-TD-JEPA
      & 1.83 $\pm$ 0.30 & 0.74 $\pm$ 0.11 & 1.81 $\pm$ 1.14 \\
    BFB
      & 3.41 $\pm$ 0.12 & 1.79 $\pm$ 0.98 & 1.42 $\pm$ 0.16 \\
    MetaBFM
      & 2.09 $\pm$ 1.04 & 0.84 $\pm$ 0.05 & 1.17 $\pm$ 0.03 \\
    AdaBFM
      & 1.77 $\pm$ 0.04 & 0.83 $\pm$ 0.17 & 1.10 $\pm$ 0.01 \\
    \bottomrule
  \end{tabular}
  }
  \caption{\textcolor{black}{\textbf{Adaptation to changing target velocities.}
  Mean absolute tracking error (m/s, lower is better). The target rises
  from 2 to 5 m/s over 10k interactions.}}
  \label{tab:velocity-tracking}
\end{table}

\begin{figure}[t]
  \centering
  \begin{subfigure}[t]{0.495\linewidth}
    \centering
    \includegraphics[width=\linewidth]{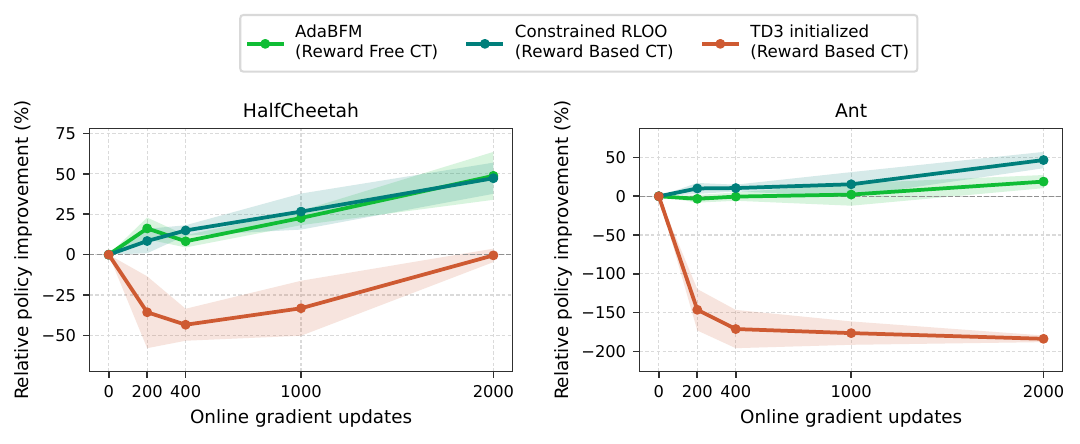}
    \caption{Relative policy improvement during \gls{tta}}
    \label{fig:relative_policy}
  \end{subfigure}\hfill
  \begin{subfigure}[t]{0.495\linewidth}
    \centering
    \includegraphics[width=\linewidth]{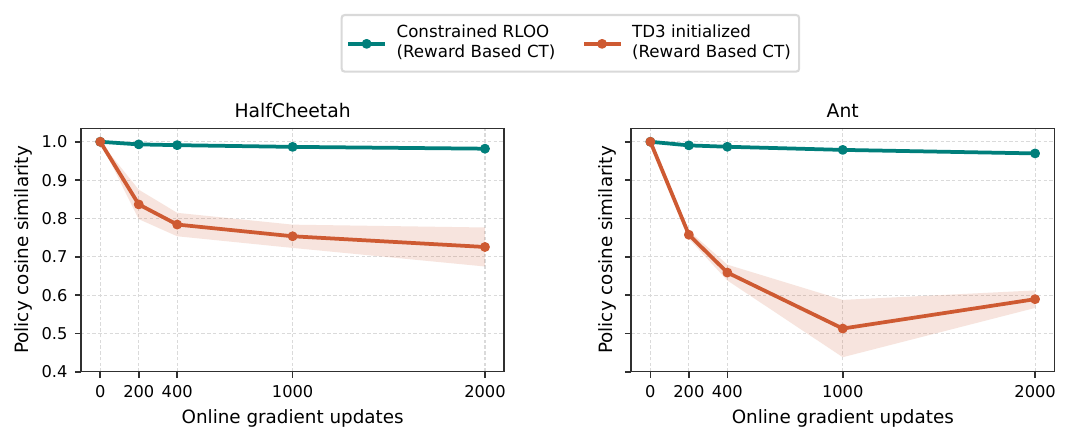}
    \caption{Cosine similarity of $z$ to its zero-shot value}    
    \label{fig:relative_z}
  \end{subfigure}
\caption{\small\textbf{Policy drift vs.\ performance improvement.} Relative performance improvement over the zero-shot policy and the corresponding change in cosine similarity of $z$ to its initial zero-shot value. Curves represent averages over six distinct dynamics tasks for both Ant and HalfCheetah.}  \label{fig:combined_policy_latent}
\end{figure}

\section{Implementation Details}
\label{sec:impl_details}

\subsection{Latent Context Learning}
\label{sec:appx_lcl}

Given an interaction history $H_t$, the LCL encoder~\citep{grigsby2026metareinforcement} produces a causal context $c_t$. The context $c_t$ represents the dynamics currently inferred from that history. LCL is trained from reward-free transitions using three self-supervised prediction heads: the latent-dynamics head $D_\omega(h_t,a_t,c_t)$ predicts the next history state, the inverse-dynamics head $I_\omega(h_t,h_{t+1},c_t,c_{t+1})$ predicts the action, and the forward-dynamics head $G_\omega(s_t,a_t,c_t)$ predicts the state increment. Its objective is $\mathcal{L}_{\mathrm{LCL}}=\mathcal{L}_{\mathrm{LDM}}+\mathcal{L}_{\mathrm{IDM}}+\mathcal{L}_{\mathrm{FDM}}$, where
\begin{align}
\mathcal{L}_{\mathrm{LDM}}
&=
1-\cos\!\left(
D_\omega(h_t,a_t,c_t),
\operatorname{sg}\!\left[h_{t+1}\right]
\right),
\label{eq:method_ldm}\\
\mathcal{L}_{\mathrm{IDM}}
&=
\left\|
I_\omega\!\left(
h_t,\operatorname{sg}\!\left[h_{t+1}\right],c_t,c_{t+1}
\right)-a_t
\right\|_2^2,
\label{eq:method_idm}\\
\mathcal{L}_{\mathrm{FDM}}
&=
\left\|
s_t
+
G_\omega\!\left(
s_t,a_t,\operatorname{sg}\!\left[c_t\right]
\right)
-
s_{t+1}
\right\|_2^2.
\label{eq:method_fdm}
\end{align}
Here, $\operatorname{sg}[\cdot]$ denotes stop-gradient. LDM and IDM train the history and context encoders to retain action-dependent dynamics information. FDM trains $G_\omega$ to predict the observed state change; because $c_t$ is detached, it evaluates whether the inferred context explains physical dynamics without updating the context encoder through state reconstruction.

The LCL objective remains separate from the \gls{bfm} objectives. The policy and successor predictor are conditioned on $(h_t,c_t)$, but their gradients are stopped at these representations. Thus, the LCL encoder is updated through its self-supervised dynamics losses, while the policy and successor predictor are updated through their respective \gls{bfm} losses.

\subsection{Policy Regularization}
  Following TD-JEPA~\citep{bagatella2025td} and Flow Q-learning~\citep{park2025flow}, we regularize the belief-conditioned
  policy using a flow-based behavioral cloning (BC) model. The BC flow conditions on the state and context $\bar c_t$, without
  the task coordinate $z$. For a replay action $a_t$, noise $\xi\sim\mathcal N(0,I)$, and $\tau\sim\mathcal U[0,1]$, let
  $x_\tau=(1-\tau)\xi+\tau a_t$. The flow-matching objective is
  \begin{equation}
    \mathcal L_{\mathrm{Flow-BC}}(\omega)
    =
    \mathbb E_{\gD,\,\xi,\,\tau}
    \left[
      \left\|
        v_\omega(s_t,\bar c_t,x_\tau,\tau)
        -(a_t-\xi)
      \right\|_2^2
    \right].
  \end{equation}
  Sampling from this flow policy requires iterative integration. We therefore distill it into a one-step generative actor,
  $a_t^\pi=f_\theta(s_t,\bar c_t,b_t,z,\xi)$,
  which additionally conditions on the belief $b_t$ and task coordinate $z$.
  The belief-weighted policy objective is applied to this actor:
  \begin{equation}
    \mathcal L_\pi(\theta)
    =
    -\mathbb E\left[Q_b(\phi_t,c_t,a_t^\pi,z)\right],
  \end{equation}
  where $Q_b$ denotes the belief-weighted critic in~\eqref{eq:method_belief_critic}.
  The regularized actor objective is
  \begin{equation}
    \mathcal L_\pi^{\mathrm{reg}}(\theta)
    =
    \mathcal L_\pi(\theta)
    +
    \lambda_{\mathrm{BC}}\,
    \mathbb E\left[
      \left\|
        a_t^\pi-
        {\xi-\int_0^1
          v_\omega(s_t,\bar c_t,\tilde x_\tau,\tau)\,d\tau}
      \right\|_2^2
    \right],
    \label{eqn:flow_reg}
  \end{equation}
  where $\tilde x_0=\xi$ (Gaussian noise) and
  $d\tilde x_\tau/d\tau=v_\omega(s_t,\bar c_t,\tilde x_\tau,\tau)$
  define the sampled flow trajectory.
  The actor and flow policy use the same noise sample for distillation.
  We use the same BC hyperparameters as TD-JEPA.

\subsection{Architectures and Hyperparameters}

Table~\ref{tab:appx-lcl-hparams} reports the LCL configuration. LCL is trained jointly with the \gls{bfm}, while its encoder is updated only through the self-supervised dynamics losses described in Section~\ref{sec:appx_lcl}.

\begin{table*}[t]
    \centering
    \small
    \setlength{\tabcolsep}{5pt}
    \renewcommand{\arraystretch}{1.05}
    \begin{tabular}{lccccc}
      \toprule
      LCL hyperparameter & PointMaze & AntMaze & Locomotion & Adroit Pen & OGBench \\
      \midrule
      Local feature dimension $\dim h$ & 64 & 64 & 64 & 64 & 64 \\
      Context dimension $\dim c$ & 64 & 128 & 64 & 64 & 64 \\
      Context window & 64 & 64 / 128 & 128 & 128 & 128 \\
      Transformer (width, layers, heads)
        & $(128,2,4)$ & $(256,3,8)$ & $(128,2,4)$ & $(128,2,4)$ & $(128,2,4)$ \\
      LCL learning rate
        & $10^{-4}$ & $10^{-4}$ & $10^{-4}$ & $10^{-4}$ & $10^{-4}$ \\
      $(\lambda_{\mathrm{LDM}},\lambda_{\mathrm{IDM}},\lambda_{\mathrm{FDM}})$
        & $(1,1,1)$ & $(1,1,1)$ & $(1,1,1)$ & $(1,1,1)$ & $(1,1,1)$ \\
      LCL target-network rate
        & $0.005$ & $0.005$ & $0.005$ & $0.005$ & $0.005$ \\
      \bottomrule
    \end{tabular}
    \caption{\textbf{LCL hyperparameters.}
    AntMaze windows correspond to medium and large mazes, respectively.}
    \label{tab:appx-lcl-hparams}
  \end{table*}

AdaBFM builds on TD-JEPA~\citep{bagatella2025td} and retains its shared encoder and successor-predictor architecture across baselines. Table~\ref{tab:appx-tdjepa-hparams} summarizes the resulting hyperparameters. AdaBFM mainly differs through its LCL module and the number of successor ensemble memebers (Sections~\ref{sec:method_lcl} and~\ref{sec:method_ape}).

\begin{table*}[t]
    \centering
    \small
    \setlength{\tabcolsep}{5pt}
    \renewcommand{\arraystretch}{1.05}
    \begin{tabular}{lccccc}
      \toprule
      Hyperparameter & PointMaze & AntMaze & Locomotion & Adroit Pen & OGBench \\
      \midrule
      $\phi$-encoder output dimension & 256 & 256 & 256 & 256 & 256 \\
      $\psi$-encoder output dimension & 50 & 50 & 50 & 50 & 50 \\
      Encoder/predictor hidden width & 512 & 512 & 512 & 512 & 512 \\
      Successor-feature discount $\gamma$
        & 0.99 & 0.999 & 0.99 & 0.99 & 0.99 \\
      Belief update rate $\eta$ & 0.1 & 0.1 & 0.1 & 0.1 & 0.1 \\
      Successor-ensemble size $K$ & 30 & 10 & 5 & 5 & 10 \\
      \bottomrule
    \end{tabular}
    \caption{\textbf{AdaBFM hyperparameters.}}
    \label{tab:appx-tdjepa-hparams}
\end{table*}

\subsection{Computation Costs}
\label{sec:computation}

Our implementation uses PyTorch, with preprocessed datasets loaded into GPU memory to reduce data-loading overhead. Computation consists of two stages: \textit{offline pretraining} and \textit{test-time adaptation}. Pretraining is performed once per seed, and the resulting checkpoint is reused across downstream tasks and dynamics shifts.

Table~\ref{tab:compute-cost} summarizes approximate runtimes on an NVIDIA L40S GPU. Pretraining takes hours, whereas adaptation takes minutes under our fixed interaction and update budgets. The causal Transformer adds computational overhead to both MetaBFM and AdaBFM. The simpler GRU-based context encoder is generally faster. AdaBFM additionally evaluates an ensemble of successor predictors during belief updates and exploration. These computations are batched on the GPU and require no additional environment interactions.

On \texttt{PM-rand30}, pretraining for one million updates per seed took approximately 12 hours for both $K=5$ and $K=10$, while $K=30$ took about 14 hours with four seeds running concurrently on a single NVIDIA L40S.

  \begin{table}[t]
    \centering
    \small
    \setlength{\tabcolsep}{5pt}
    \begin{tabular}{lrrrr}
      \toprule
      & \multicolumn{2}{c}{Pretraining (hours)}
      & \multicolumn{2}{c}{TTA (minutes)} \\
      \cmidrule(lr){2-3}\cmidrule(lr){4-5}
      Method & PointMaze & Locomotion & PointMaze & Locomotion \\
      \midrule
      TD-JEPA     & 3  & 4  & 1.3 & 7  \\
      BFB         & 18 & 19 & 2.1 & 9  \\
      GRU-TD-JEPA & 5  & 4  & 2.2 & 8  \\
      MetaBFM     & 9  & 9  & 2.8 & 12 \\
      AdaBFM      & 12-15 & 12-15 & 3 & 12 \\
      \bottomrule
    \end{tabular}
    \caption{\textbf{Approximate computational costs.}
    Estimated pretraining time per seed for one million gradient updates,
    and TTA time per deployment using 2,000 PointMaze or 10,000 locomotion
    transitions.}
    \label{tab:compute-cost}
  \end{table}

\newcommand{\alllayoutspage}[1]{%
\begin{figure*}[p]
  \ifnum#1>1\ContinuedFloat\fi
  \centering
  \includegraphics[
    page=#1,
    width=\textwidth,
    height=0.89\textheight,
    keepaspectratio
  ]{figs_appx/all30_overview.pdf}
  \ifnum#1=1
    \caption{\textcolor{black}{
    \textbf{Successor geometry across all 30 training layouts.}
    Each row shows one layout, with the same 50 uniformly sampled
    offline trajectories shared across methods. Colors indicate the
    cosine similarity between the successor prediction and the goal
    feature, the red star denotes the goal.}}
    \label{fig:succ-measure-all30}
  \else
    \caption[]{\textcolor{black}{
    \textbf{Successor geometry across all 30 training layouts}
    (continued).}}
  \fi
\end{figure*}%
}

\alllayoutspage{1}
\alllayoutspage{2}
\alllayoutspage{3}
\alllayoutspage{4}
\alllayoutspage{5}

\newcommand{\alltestlayoutspage}[1]{%
  \begin{figure*}[p]
    \ifnum#1>1\ContinuedFloat\fi
    \centering
    \includegraphics[
      page=#1,
      width=\textwidth,
      height=0.89\textheight,
      keepaspectratio
    ]{figs_appx/all20_test_heatmaps.pdf}
    \ifnum#1=1
      \caption{\textcolor{black}{
        \textbf{Zero-shot successor geometry across all 20 test layouts.}
        Each row shows one held-out layout. Colors indicate the cosine
        similarity between the successor prediction and the goal feature.
        The red star denotes the goal.}}
         \label{fig:succ-measure-all20}
    \else
      \caption[]{\textcolor{black}{
        \textbf{Zero-shot successor geometry across all 20 test layouts}
        (continued).}}
    \fi
  \end{figure*}%
}

\alltestlayoutspage{1}
\alltestlayoutspage{2}
\alltestlayoutspage{3}
\alltestlayoutspage{4}

\newcommand{\selectedbeliefpage}[1]{%
  \begin{figure*}[p]
    \ifnum#1>1\ContinuedFloat\fi
    \centering
    \includegraphics[
      page=#1,
      width=\columnwidth,
      height=0.95\textheight,
      keepaspectratio
    ]{figs_appx/selected_trajectory_belief_entropy.pdf}
    \ifnum#1=1
      \caption{\textcolor{black}{
        \textbf{Belief evolution during continual adaptation.}
        Each figure shows AdaBFM performance on a PointMaze task, with route-blocking
        gates alternating every 1,000 interactions. Top panels show
        trajectories within each interval. We show the belief evolution overtime and active posterior members.}}
      \label{fig:continual-belief-evolution}
    \else
      \caption[]{\textcolor{black}{
        \textbf{Belief evolution during continual adaptation}
        (continued).}}
    \fi
  \end{figure*}%
}

\selectedbeliefpage{1}
\selectedbeliefpage{2}
\selectedbeliefpage{3}
\selectedbeliefpage{4}

\end{document}